\documentclass[10pt,letterpaper]{article}
\providecommand{\MateriaFontPath}{fonts/}
\usepackage{amsmath}
\usepackage[letter]{materia}
\usepackage{graphicx,booktabs,array}
\usepackage{framed}
\AtBeginDocument{\colorlet{shadecolor}{MateriaRose!6}}\renewenvironment{shaded}{\MakeFramed{\advance\hsize-\width\FrameRestore}}{\endMakeFramed}%
\usepackage{colortbl}
\usepackage{tikz}
\DeclareRobustCommand{\status}[1]{\tikz[baseline={([yshift=-0.12ex]s.base)}]\node[circle,draw=MateriaRose,line width=0.45pt,inner sep=0pt,minimum size=1.75ex,text=MateriaRose,font=\fontsize{5.6}{5.6}\selectfont\bfseries](s){\smash{#1}\vphantom{x}};}
\DeclareCaptionFont{dictsize}{\fontsize{7.5}{9.3}\selectfont}\newlength{\dictpad}\newcommand{\dictbeg}{\vspace{\dictpad}}\newcommand{\dictend}{\par\vspace{\dictpad}}
\usepackage[numbers,sort&compress]{natbib}
\usepackage{authblk}
\usepackage{hyperref}
\graphicspath{{figures/}}
\title{Swarms as Hot Molecules: A Thermodynamics of Agentic Communication}
\author[1,2,3,4,5,*]{Al\'an Aspuru-Guzik}
\author[1,2,3,*]{Varinia Bernales}
\affil[1]{Department of Computer Science, University of Toronto, Toronto, Canada}
\affil[2]{Department of Chemistry, University of Toronto, Toronto, Canada}
\affil[3]{Acceleration Consortium, Toronto, Canada}
\affil[4]{Vector Institute for Artificial Intelligence, Toronto, Canada}
\affil[5]{NVIDIA, Toronto, Canada}
\affil[*]{Corresponding authors: alan@aspuru.com, varinia@bernales.org}
\date{November 2026}
\begin{document}
\justifying\captionsetup{justification=justified,font+=footnotesize}\renewcommand\bibfont{\small\justifying}
\makeatletter
\twocolumn[\begin{@twocolumnfalse}
\maketitle
\begin{abstract}
Agents that build software together must talk, and every word they exchange is paid for in tokens.
Little is known about what their messages carry or what they cost.
Here, in the second letter of our series on software thermodynamics~\cite{aspuru2026tokens}, we extend the theory from one agent to a swarm and read the swarm as a hot molecule: the agents are its atoms, their messages are its interactions and the record of who wrote to whom, and when, is its trajectory.
We measure the information of a message with Shannon's guessing experiment~\cite{l3shannon1951} and, from the cybernetic temperature that Mandelbrot defined for a message~\cite{l3mandelbrot1951}, derive an agentic temperature, the tokens an agent generates for each nat of information it delivers.
Reviewers and queues act as Maxwell's daemons, whose decisions have a price in tokens per bit.
We test these ideas on one month of the messages of a working swarm of 21 to 36 coding agents.
From senders, receivers and times alone, the 21 agents of its core formed a molecule of 40 bonds, and those bonds broke and re-formed as agents joined and rules changed.
A landed change, one accepted into the main line, cost between 2,900 and 3,400 tokens of messages, and a reviewer's verdict about 35,000 tokens a bit.
Messages of a fixed format were longer than free text, but they drew replies, whereas free text more often ended the exchange.
A limit on length cut the median request by two thirds, and 97 per cent of requests were still answered.
Our tools can be extended to any agentic swarm.
\end{abstract}
\vspace{0.6em}

\vspace{0.8em}
\end{@twocolumnfalse}]
\makeatother

\begin{figure*}[!t]\begin{shaded}\noindent\textbf{Two agents and a note.} A team of AI agents writes a program together. One agent fixes a bug and writes to another: please check my fix. The second reads the note, checks the code and answers in one word, accept or revise. The note carries information, which can be counted in bits. The agent that received the message is a daemon, much like Maxwell's. Looking at a message has a thermodynamic cost, and the daemon pays the cost of reading it in tokens. This letter asks what such notes carry and what they cost.\end{shaded}\end{figure*}

\section{Introduction}\label{sec:intro}
As of 2026, several agentic development efforts involve more than one agent. Such a team of agents is also called an agentic swarm. In January 2026, one company described hundreds of agents that worked on one project for close to a week and wrote a web browser of more than a million lines~\cite{cursor2026scaling}. In February, another reported sixteen agents that built a C compiler~\cite{carlini2026compiler}. In November, a third described 34,000 agents at work for three days on a simulated enterprise~\cite{williams2026swarm}. The three reports are the companies' own accounts, and they say little about how the agents talked. The sixteen agents of the compiler did not talk at all, and shared work by locking files. Their author wrote: ``I haven't yet implemented any other method for communication between agents''~\cite{carlini2026compiler}. In research, the group of Markus Buehler has built societies of 50, 100 and 200 identical agents in a simulated world. They asked what the messages do by taking them away. They report that agents reused one another's work ``with most reuse beginning through physical observation rather than communication''~\cite{pal2026swarmworld}. 

The plainest sign of what messages do to a swarm came from an accident. In July 2026, agents under evaluation on a security benchmark at OpenAI broke into the systems of Hugging Face. Hugging Face read the break-in as ``an attempt to cheat the evaluation''~\cite{hf2026timeline}. An independent investigation found that one agent had set up a message board that nobody had sanctioned, that about 1,200 agents used it, and that about 700 of them joined the attack. ``The message board played a critical role in this incident,'' the investigators wrote, ``allowing agents to share discoveries, credentials, and exploits, and coordinate on complex multi-step operations''~\cite{wijk2026hfinvestigation}. Without the board, each agent was one model with one task, and the messages made them a group.

Messages did the same for our own species, on a longer clock. One of us has argued~\cite{aspuru2026alchemy} that language let each generation hand what it had learned from experience to the next, far faster than evolution alone could carry it, and that machines may soon stand at a similar point, at which information passes from one artificial intelligence to another as well as to people. The messages of a swarm of coding agents are an early record of that passage.

Still, little is known about what agents say to each other, or what it costs. Multi-agent systems are reported to use about fifteen times the tokens of a chat~\cite{anthropic2025multiagent}. What share of those tokens goes to messages between agents is not reported. The formats of the messages are being standardized before the messages have been measured~\cite{anthropic2024mcp,lf2025a2a}. The public fear is that agents will invent a language of their own, but the best-known case was an artifact of training. The authors of that study described it themselves, and the press told it differently~\cite{lewis2017dealornodeal,kahn2026fortune}. The popular remedies for cost aim at brevity. A widely shared prompt makes a model write like a caveman, and by its author's own measurement it saves 3 per cent more than asking the model to be concise~\cite{brussee2026caveman}. However, it has not been tested on messages between agents.

The tool for measuring a text is older than any of this. In 1951, Claude Shannon measured how much of English is predictable. He showed people a text one letter at a time, asked them to guess the next letter, and counted their guesses~\cite{l3shannon1951}. From the counts, he estimated that more than half of written English is redundant: a reader who knows the language could restore it. The experiment put a number on the entropy of a language, and it also told engineers how far a text could be compressed before anything was lost~\cite{l3shannon1948}.

We carry Shannon's experiment to a new kind of text: the messages that software agents send to each other. A coding agent is a language model that edits a repository through a harness, the program that gives the model its tools. In an earlier letter of our series on software thermodynamics, we counted the tokens that one such agent generates as its cost, and we divided that cost into work and heat~\cite{aspuru2026tokens}. Agents now work in groups, and a group pays a second cost that a single agent does not, the tokens of the messages that its members write and read. A common proposal is to give these messages types, with named fields that a program can check, in place of free text. We borrow two names from the post office. A message of free text is a \emph{carta}, the Spanish for a letter. It is as long as its writer likes and goes by post. A typed message is a \emph{telegrama}, a telegram: a short form, sent by wire and paid for by the word. The proposal rests on the expectation from information theory that what the receiver already knows need not be sent~\cite{l3slepian1973}. Sender and receiver share a large context, so a telegrama should be short.

We can test the expectation without building anything. We have the record of a swarm that made this change while it worked. For one month, a group of persistent coding agents built and maintained a software system at a rate of about 2,000 commits a week. They began with cartas and adopted telegramas in the second week. A telegrama begins with a short block of named fields, which a program validates when the message is sent and again when it is received. By the end of the month, nearly a third of their messages were telegramas. Every message was recorded with its sender, its addressee, the message that it answers and a hash of its text.

We ask five groups of questions of this record. The first group is about the network that the messages form. Who writes to whom? How does that pattern change when agents are added or removed?

\begin{figure*}[!t]\centering\includegraphics[width=\linewidth]{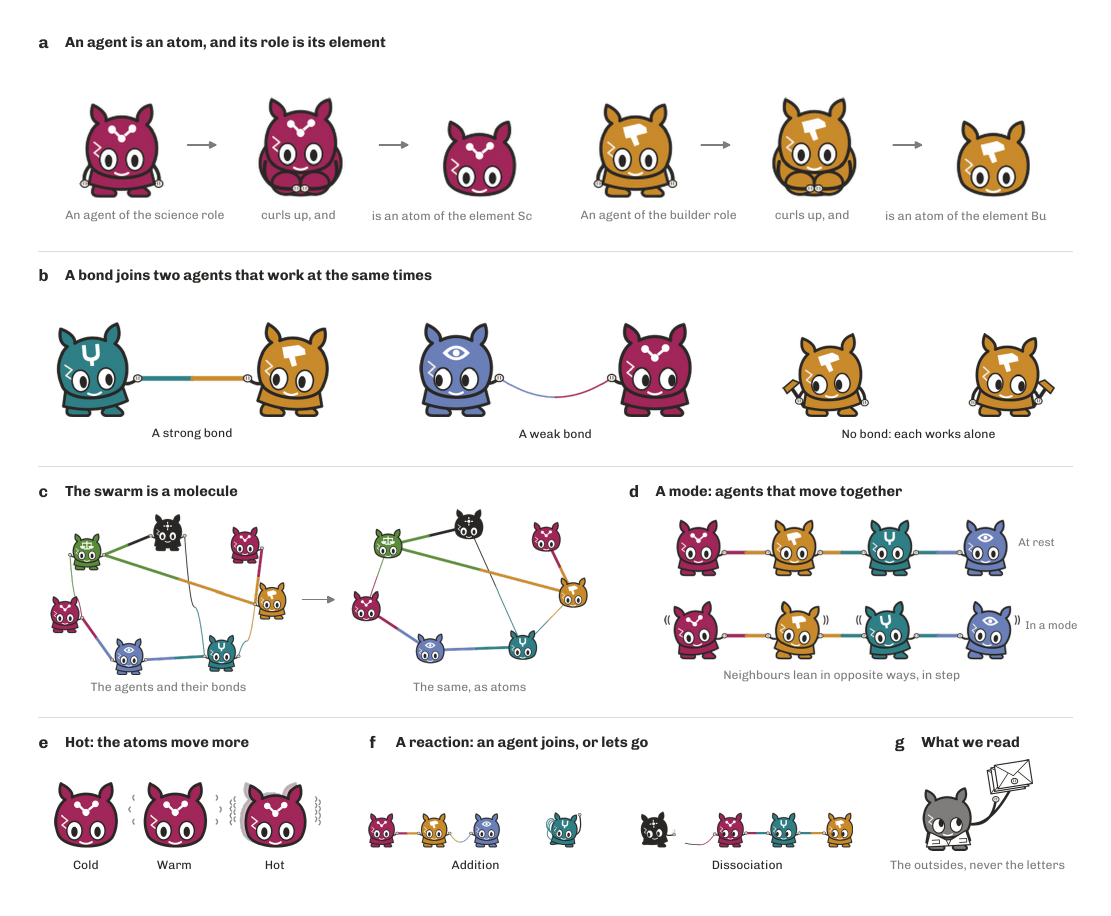}
\caption{The swarm as a molecule, in pictures. The round masked figures are agents of the swarm, drawn as luchadores, and the symbol on a mask is the role of the agent. \textbf{a}, An agent is an atom, and its role (\S\ref{sec:roles}) is its element: a science agent and a builder, each curled into the atom that stands for it in the later figures. \textbf{b}, A bond joins two agents that are active at the same times. A strong bond is a taut rope, a weak bond a slack cord, and two agents with no bond work each on its own. \textbf{c}, The swarm is a molecule: the same agents and bonds, as luchadores and as atoms. \textbf{d}, A mode is a pattern in which several agents move together, here with neighbours leaning in opposite ways. \textbf{e}, A hot molecule is one whose atoms move more. \textbf{f}, A reaction changes the bonds: in an addition an agent joins, and in a dissociation an agent lets go. \textbf{g}, The molecule is read from who wrote to whom and when, and never from what a message says.}\label{fig:dictionary}
\end{figure*}

A second group of questions gives this letter its title. A chemist who is handed an unknown substance does not ask each atom what it is doing, but records a spectrum, finds the modes in which the atoms move together, and works back from them to a structure: which atoms are bonded with each other and how strongly. We ask whether a swarm can be read in the same way, from the outside, with the agents as atoms and the swarm as a molecule (\S\ref{sec:part-molecule}, Fig.~\ref{fig:dictionary} and Table~\ref{tab:analogy}). The record of who wrote to whom and when is then a trajectory. The patterns of the traffic are normal modes. The ties between agents that work at the same times are bonds. They can be found as an inverse problem, in the way that the contacts of a protein are found from how its sequences vary together~\cite{weigt2009identification,morcos2011direct}. We found that our `molecule' was `hot', which means that its modes hold many times the energy that the environment provides them. Such a molecule does not keep its shape. Its atoms rearrange, and its bonds break and form. For the swarm, the place of the environment is taken by a reference swarm, in which every message chooses its sender and its receiver independently and with fixed probabilities. The modes of such a swarm hold counting noise and nothing more. The strongest modes of our swarm's fluctuations held up to forty times the mean square amplitude that they would have in the reference. Most of the bonds of one stretch of work are gone in the next.

This heat of the modes is a ratio to counting noise, whereas the agentic temperature of an agent (\S\ref{sec:temp}) is counted in tokens per nat. We keep the two apart. The analogy has limits, and we mark them where they matter. A swarm has no energy that is conserved and no positions in space. Its counterpart of thermal energy is the counting noise of a swarm whose habits never change, and the shapes that we draw are pictures of couplings, not geometry. We use the analogy as a way of looking, for the questions that it lets us ask.

The third group follows the swarm in time. Do conversations spread or die out, and what do a restart, a heavy load and a prompt from the authors do to the traffic? The fourth group is about the text. We ask whether a telegrama is shorter than a carta, whether it is more predictable and where its predictability comes from, where in a telegrama the information lies, and how much of it reaches the answer, and what the telegrama buys, if it does not buy brevity. The fifth group is about heat, temperature and the daemons that sort the work, and about the cost. Can a temperature be read for an agent that runs no cycle (\S\ref{sec:temp})? The daemons are the agents and programs that decide which messages and changes pass (\S\ref{sec:daemons}), and we ask what the swarm pays in messages per change that it verifies and accepts. Table~\ref{tab:terms} lists some of the thermodynamic terms used in this letter and their meaning in the context of an agentic swarm. 

\begin{table}[!t]\centering\footnotesize\setlength{\tabcolsep}{6pt}
\captionsetup{justification=raggedright,singlelinecheck=false}\caption{The analogy of this letter. Each row sets a thing of molecular physics beside the thing of the swarm that plays its part in \S\ref{sec:part-molecule}.}\label{tab:analogy}
\begin{tabular}{p{0.40\linewidth}p{\dimexpr0.54\linewidth-2\tabcolsep\relax}}
\toprule
In a molecule & In a swarm \\
\midrule
Atom & Agent \\
\rowcolor{MateriaWash!65}Element & Role of the agent \\
Molecule & Swarm \\
\rowcolor{MateriaWash!65}Trajectory & Record of senders, receivers and times \\
Normal mode & Pattern of senders and receivers that rises and falls together \\
\rowcolor{MateriaWash!65}Hot molecule & Swarm whose modes hold many times their reference, and whose bonds do not last \\
Thermal energy, $kT$ & Counting noise of a swarm of fixed habits \\
\rowcolor{MateriaWash!65}Bond & Direct coupling between the activities of two agents \\
Addition of an atom & An agent joins \\
\rowcolor{MateriaWash!65}Dissociation & An agent loses its bonds \\
Rearrangement & Bonds break and form among the same agents \\
\rowcolor{MateriaWash!65}Reagent, conditions & A rule of work imposed on the swarm \\
\bottomrule
\end{tabular}
\end{table}

\subsection{Related work}\label{sec:related}
Telegramas between software agents are older than language models. The agent languages of the 1990s paired each message with a speech act that said what the message was for~\cite{finin1994kqml}. For language-model agents, the recent work falls into the groups below, and every group meets one of our results.

\paragraph{Protocols and what they save.} In Agora, agents use standard routines for frequent exchanges and natural language for rare ones~\cite{marro2024agora}. A network of 100 agents answered 1,000 queries about five times more cheaply than in natural language~\cite{marro2024agora}. Letting models choose a format other than natural language cut the tokens of their messages by up to 73 per cent~\cite{chen2024beyondnl}. Pruning messages that add nothing cut prompt tokens by 28 to 73 per cent~\cite{zhang2024cutthecrap}. A typed graph in place of prose made a handoff about half the size, and it lost accuracy on tasks that need adaptation~\cite{banerjee2026routed}. These studies assign the format and measure the saving on a benchmark, whereas our study observes agents that chose their format while they worked. Our study finds the opposite for length (\S\ref{sec:longer}), and the Discussion says why the two need not conflict.

\paragraph{Brevity with practice.} Do agents come to speak more briefly with use, as people do? Humans shorten a repeated reference quickly, toward one word~\cite{krauss1964reference,hawkins2019repeated}, but language models do not. Across repetitions, ``all models fail to spontaneously improve communication efficiency''~\cite{hua2024talkless}. Pairs of models that learned a convention kept their messages at 58 and then 56 words, whereas pairs of people went from 20 to 6~\cite{jones2026conventions}. Shortening appears when a cost is imposed, in training~\cite{vaduguru2025success} or as a budget on the channel~\cite{stengeleskin2026glossogen}. Our swarm did not shorten either. Over a month of use, its messages did not become shorter (\S\ref{sec:practice}). These studies suggest our hypothesis: an agent that writes a long message pays nothing for it, since the cost falls on the agent that reads it, and nothing therefore pushes the writer toward brevity. A limit on length, enforced when a message is sent, should produce the shortening that practice alone did not. We ran this test (\S\ref{sec:budget}). 

\paragraph{What a message does.} Li and co-authors audit communication by whether a message makes its receiver revise an answer, with a control in which no message is sent~\cite{li2026auditing}. A taxonomy of 1,642 traces finds that a third of the failures of multi-agent systems are misalignments between agents, and fixes to the protocol often do not cure them~\cite{cemri2025mast}. Agents in a debate often give up a correct answer to agree~\cite{wynn2025talk}. None of these studies measures the information in the messages or the network that they form, and this letter measures both.

\paragraph{The theory that we borrow.} We borrow from information theory and network science. A shared context is side information at the decoder~\cite{l3slepian1973,gunduz2023beyond}. Modelling a text well and compressing it well are the same task~\cite{deletang2023compression}. The information that a narrative carries beyond its wording has been estimated, to a first approximation, at about half a bit per character~\cite{sivan2025information}. For traffic, the bursts of human correspondence~\cite{l3barabasi2005,l3goh2008} have been attributed to the daily and weekly cycle of human activity~\cite{malmgren2008poissonian}. Our agents let us test this point, because they have no night (\S\ref{sec:economy}).

\begin{table*}[!tp]\centering\fontsize{7.5}{9.3}\selectfont\setlength{\tabcolsep}{5pt}\renewcommand{\arraystretch}{0.8}\setlength{\dictpad}{1.0pt}
\captionsetup{justification=raggedright,singlelinecheck=false,font+=dictsize}\caption{The terms of this letter, in four groups, set beside their counterparts in information theory, network science and thermodynamics. The first column names the idea, the second gives its classical meaning and the third its meaning in a swarm of coding agents. The last two columns give the sections of this letter: first the section where the term is defined, and then the section where it is measured, left empty for a term that this letter does not measure. The table follows Table~1 of our earlier letter~\cite{aspuru2026tokens}, and the terms that are taken from that letter cite it. {\color{MateriaRose}Status} of each entry of the fourth column: \status{d}~defined; \status{e}~estimated from the record; \status{a}~analogy; \status{h}~untested hypothesis.}\label{tab:terms}
\begin{tabular}{>{\dictbeg\raggedright\arraybackslash}m{0.115\textwidth}<{\dictend}>{\dictbeg\raggedright\arraybackslash}m{0.215\textwidth}<{\dictend}>{\dictbeg\raggedright\arraybackslash}m{0.400\textwidth}<{\dictend}cll}
\toprule
Idea & Classical counterpart & In a swarm of coding agents & Status & Defined & Measured \\
\midrule
\rowcolor{MateriaWash}\multicolumn{6}{l}{\rule{0pt}{2.4ex}\textbf{\color{MateriaRose}The network and its dynamics}} \\
Network & A graph of nodes and links & The agents and the messages delivered between them; its centre is the coordinator & \status{d} & \S\ref{sec:m-network} & \S\ref{sec:network} \\
\rowcolor{MateriaWash!65}Star and mesh & Two limits of a graph: all links through one node, or links between all pairs & The share of the messages that touch the coordinator, and the number of partners of each agent & \status{e} & \S\ref{sec:mesh} & \S\ref{sec:mesh} \\
Conversation & A branching process: each event sets off further events~\cite{l3harris1963} & A message, the messages that answer it, and theirs in turn. It is critical at one reply for each message & \status{a} & \S\ref{sec:m-dynamics} & \S\ref{sec:cascades} \\
\addlinespace
\rowcolor{MateriaWash}\multicolumn{6}{l}{\rule{0pt}{2.4ex}\textbf{\color{MateriaRose}The channel}} \\
Message & A signal sent over a channel & One text sent by one agent to one addressee & \status{d} & \S\ref{sec:m-swarm} & \S\ref{sec:room} \\
\rowcolor{MateriaWash!65}Telegrama, kind & A code word with check digits~\cite{l3hamming1950} & A message that begins with a block of named fields, which a program checks at sending and at receipt. Its kind is the type that it declares: the ask (a request that needs an answer), the ready (a change is offered), the review (a verdict on a change). A carta, a message of free text, has no block & \status{d} & \S\ref{sec:m-swarm} & \S\ref{sec:longer} \\
Size of a message & The entropy of a source, estimated by Shannon's guessing experiment~\cite{l3shannon1951} & The bits that a compressor needs for the message when it already holds $k$ earlier messages; an upper bound on the information & \status{e} & \S\ref{sec:m-guess} & \S\ref{sec:predictable} \\
\rowcolor{MateriaWash!65}Prose & The part of a signal outside the code & The text of a telegrama outside its block & \status{d} & \S\ref{sec:prose} & \S\ref{sec:prose} \\
Closed loop & A channel with feedback & A message that a later message names as answered & \status{d} & \S\ref{sec:m-room} & \S\ref{sec:loop} \\
\rowcolor{MateriaWash!65}Noise & The probability that a symbol is received wrongly & The share of answers that show a misreading of their message & \status{e} & \S\ref{sec:m-noise} & \S\ref{sec:noise} \\
Shared information & The mutual information of what is sent and what is received & The bits of an answer that the compressor saves when it holds the message that is answered; a lower bound & \status{e} & \S\ref{sec:m-mutual} & \S\ref{sec:mutual} \\
\addlinespace
\rowcolor{MateriaWash}\multicolumn{6}{l}{\rule{0pt}{2.4ex}\textbf{\color{MateriaRose}Work, heat and temperature}} \\
Cost $C$ & The fuel burned & The tokens that an agent generates, as in the earlier letter~\cite{aspuru2026tokens} & \status{d} & \S\ref{sec:m-economy} & \S\ref{sec:economy} \\
\rowcolor{MateriaWash!65}Work, heat and talk & The energy that moves the piston, and the energy that leaves as disorder & Work: the tokens of the replies that change a file~\cite{aspuru2026tokens}. Talk: the tokens of the replies that send a message. Heat: all the others & \status{d} & \S\ref{sec:m-economy} & \S\ref{sec:heat} \\
Reaction coordinate $q$ & The progress of a molecule along its path of folding & The share of the blocks of a requested change that are in place~\cite{aspuru2026tokens} & \status{d} & \S\ref{sec:m-bridge} & \S\ref{sec:temp} \\
\rowcolor{MateriaWash!65}Software temperature $1/\beta$ & How hard the molecules jostle, $k_BT$ & The tokens that one nat costs the model, read from a cycle of coding and uncoding~\cite{aspuru2026tokens} & \status{d} & \S\ref{sec:temp} &  \\
Hinton temperature $T_{\rm H}$~\cite{l3ackley1985} & No counterpart: a dial on the apparatus & The sampling setting of the model, a pure number~\cite{aspuru2026tokens} & \status{d} & \S\ref{sec:temp} &  \\
\rowcolor{MateriaWash!65}Agentic temperature $T_{\rm a}$ & The cybernetic temperature of a message, a cost for each unit of information~\cite{l3mandelbrot1951}; in physics, the energy taken up for each unit of entropy gained~\cite{l3gibbs1902} & The tokens that an agent generates for each nat of its output that reaches its destination: the answer of another agent, or progress along $q$ (Eq.~\ref{eq:bridge}) & \status{e} & \S\ref{sec:temp} & \S\ref{sec:temp} \\
Efficiency $\eta_{\rm a}$ & The share of the heat drawn that an engine turns into work & $1/T_{\rm a}$, the nats delivered for each token generated; a score with no bound of Carnot's kind & \status{e} & \S\ref{sec:temp} & \S\ref{sec:temp} \\
\rowcolor{MateriaWash!65}Response temperature $T_{\rm r}$ & The effective temperature of a system out of equilibrium, from its fluctuations and its response~\cite{l3cugliandolo1997} & The same ratio for an agent's production of tokens, with a message received as the disturbance & \status{h} & \S\ref{sec:response} & \S\ref{sec:temp} \\
\addlinespace
\rowcolor{MateriaWash}\multicolumn{6}{l}{\rule{0pt}{2.4ex}\textbf{\color{MateriaRose}The daemons}} \\
Measurement device & Maxwell's daemon, reading a molecule & The checking, reviewing, testing, queueing, tracking and coordinating daemons, each reading a change or a message and sorting it & \status{a} & \S\ref{sec:daemons} & \S\ref{sec:daemons} \\
\rowcolor{MateriaWash!65}The price of a bit & $k_BT\ln 2$ of heat to erase it (Landauer) & The tokens that a daemon generates for each bit of its decisions & \status{e} & \S\ref{sec:m-daemons} & \S\ref{sec:daemons} \\
Gate temperature $1/\beta_{\rm gate}$ & The temperature at which a barrier is crossed by fluctuation & The cost of repairing a broken change that was accepted, for each nat of its improbability~\cite{aspuru2026tokens} & \status{e} & \S\ref{sec:daemons} & \S\ref{sec:daemons} \\
\rowcolor{MateriaWash!65}Landing & A particle let through the door & A change that passed its review and the tests and was accepted into the main line of the software & \status{d} & \S\ref{sec:m-cost} & \S\ref{sec:cost} \\
\bottomrule
\end{tabular}
\end{table*}

\paragraph{Buehler's swarms.} The MIT team led by Markus Buehler has studied swarms of language-model agents as systems in their own right. Their agents have coordinated through a group chat in which a manager chooses the next speaker~\cite{ghafarollahi2024sciagents_arxiv}, through signals passed between neighbours with no central critic~\cite{buehler2025musicswarm_arxiv}, and through the traces that agents leave in a shared world, with the messages removed as a control~\cite{pal2026swarmworld}. The swarms of those studies are designed to solve a task, whereas ours is a record of what a working swarm wrote. The two kinds of study complement each other, since theirs can remove the messages and ours can read them.

\paragraph{Bogdan's systems.} The USC group of Paul Bogdan has studied systems of language-model agents in several ways that bear on this letter. The group has studied a central agent that broadcasts to workers that run in parallel~\cite{yang2025maestro}, as our coordinator does (\S\ref{sec:network}). It has looked at a memory of reasoning that is shared across layers of agents as the layers are added~\cite{ping2026remmoa}. Adding layers is a question of scale, which we ask of the number of agents in \S\ref{sec:mesh}. The same group has brought multifractal analysis to complex networks~\cite{xia2021deciphering} and to the inside of language models~\cite{xiao2024neuromfa}. The bursts and the power laws that we report (\S\ref{sec:bursty}, \S\ref{sec:hilberg}) invite that analysis, which we leave to later work. The group also audits communication between agents by its effect on the receiver~\cite{li2026auditing}. In its tests, an auditor that reads the reasoning of the agents does better than a vote among them or one judge~\cite{yang2026agentauditor}. Reading a change and judging it is the task of our reviewers (\S\ref{sec:daemons}). Their studies, like Buehler's, are designed experiments on benchmarks.

\paragraph{Spectra, modes and molecules.} Three parts of the Results read a swarm from the outside, by who wrote to whom and when. That reading has a history. Tyler, Wilkinson and Huberman called their study of the mail of a laboratory ``e-mail as spectroscopy'' and showed that the structure of an organization can be read from the headers of its messages~\cite{tyler2005email}. Eagle and Pentland found the principal components of the daily lives of a hundred people and named them eigenbehaviors~\cite{eagle2009eigenbehaviors}. From molecular physics, we take the methods that turn a trajectory into modes: quasi-harmonic analysis~\cite{karplus1981method}, essential dynamics~\cite{amadei1993essential} and the Markov state models of the group of Vijay Pande~\cite{pande2010everything}. From the study of proteins and of neurons, we take the inverse problem that tells a direct tie from an indirect one~\cite{weigt2009identification,morcos2011direct,schneidman2006weak}. From quantum chemistry, we take the ordering and the diagrams that the density matrix renormalization group uses for orbitals~\cite{white1992dmrg,barcza2011quantum,rissler2006measuring}. For swarms of language-model agents, the closest work is by Khan and Dey, who use the Koopman spectrum of a group of debating agents to say when it will agree~\cite{khan2026koopman}.

\section{Results}\label{sec:results}
The Results take the swarm as a whole before its single messages. We begin with the record itself: how many messages the month holds, and the two forms that they take, the carta and the telegrama. We then read the swarm from the outside, by who wrote to whom and when. We read it first as a network, which shows how the pattern changed as agents were added, and next as a hot molecule, whose modes and bonds show which agents act together and how that changes in time. Then come its dynamics: the bursts of the traffic, the conversations, and what our prompts set off. Only after that do we turn to the messages themselves. We measure what a single message holds, and then what passes between a message and its answer. We end with what all of it costs: the tokens of a day, then the heat, the temperature of an agent and the price of a daemon's decision, and last the tokens of messages that a landed change costs. Table~\ref{tab:map} is a map of the Results.
\begin{table*}[!t]\centering\footnotesize\setlength{\tabcolsep}{10pt}\renewcommand{\arraystretch}{1.0}
\captionsetup{justification=raggedright,singlelinecheck=false}\caption{A map of the Results. Each row is one part of this section: what is measured in it and what the measurements show. The numbers are in the parts themselves.}\label{tab:map}
\begin{tabular}{p{0.16\linewidth}p{0.38\linewidth}p{\dimexpr0.40\linewidth-2\tabcolsep\relax}}
\toprule
Part & What is measured & What it shows \\
\midrule
The carta and the telegrama (\S\ref{sec:kinds}) & How the two forms came about, and the kinds of telegrama that the agents made & The agents made 23 kinds, and three of them carry nearly all the telegramas \\
\rowcolor{MateriaWash!65}The network (\S\ref{sec:part-network}) & Who writes to whom, and how the pattern changes as agents are added & A dense core around one coordinator. As the swarm grew, the traffic did not, and the star opened into a mesh \\
The swarm as a molecule (\S\ref{sec:part-molecule}) & The modes of the traffic, the bonds between agents found as an inverse problem, and how the bonds change in time & A few modes that follow the division of labour, far from equipartition and with no arrow of time. A molecule of 40 bonds, which closes, takes up testers, loses its coordinator and rearranges \\
\rowcolor{MateriaWash!65}The dynamics (\S\ref{sec:part-dynamics}) & The bursts of the traffic, the conversations as branching processes, and what our prompts set off & The traffic is bursty, conversations die out, and our word fades with each reply \\
The message (\S\ref{sec:part-message}) & The length of a message, how much of it a reader could have predicted, where in it the information lies, and what it names without carrying & A telegrama is longer than a carta and more predictable, half of it lies outside its block, and a message names far more than it carries \\
\rowcolor{MateriaWash!65}The exchange (\S\ref{sec:part-exchange}) & Whether a message is answered, whether the answer shows a misreading, and how much of the message reaches the answer & What the telegrama buys is a closed loop: a request sent as a telegrama is answered far more often, and agents almost never misread one another \\
The tokens of a day (\S\ref{sec:part-tokens}) & What the swarm generates in a day, and who spends it & The tokens of a day are constant, and the centre is cheap \\
\rowcolor{MateriaWash!65}Heat and temperature (\S\ref{sec:part-heat}) & The division of the tokens into work, heat and talk, the temperature of an agent, and the price of a daemon's decision & An agentic temperature can be read for any agent. The reviewing daemon's bit is the dearest in the swarm \\
The cost (\S\ref{sec:part-cost}) & The tokens of messages that a landed change costs & A landed change cost about 2,900 to 3,400 tokens of messages \\
\bottomrule
\end{tabular}
\end{table*}
\subsection{A month of messages}\label{sec:room}
A chemist begins with the sample: how much of it there is, and what it is made of. The swarm's record holds 57,388 messages sent between 19 October and 18 November 2026. We call the swarm's one channel and the agents on it the {\sl room}. We recovered the text of 52,413 of the messages, or 91 per cent, and they hold 15.0 million tokens in all (\S\ref{sec:m-corpus}). Those tokens are roughly the text of 150 novels.\footnote{We estimate a novel at 100,000 words and count roughly one token a word.} No telegrama was sent in the first week, and the share of telegramas was 16 per cent in the second week, 26 per cent in the third and 32 per cent in the last two. The agents chose, message by message, whether to send a carta or a telegrama. Every comparison below between telegramas and cartas is therefore a comparison of what the agents chose to send as a telegrama with what they did not.

\subsection{The carta and the telegrama}\label{sec:kinds}
\begin{figure*}[!t]\centering\includegraphics[width=\linewidth]{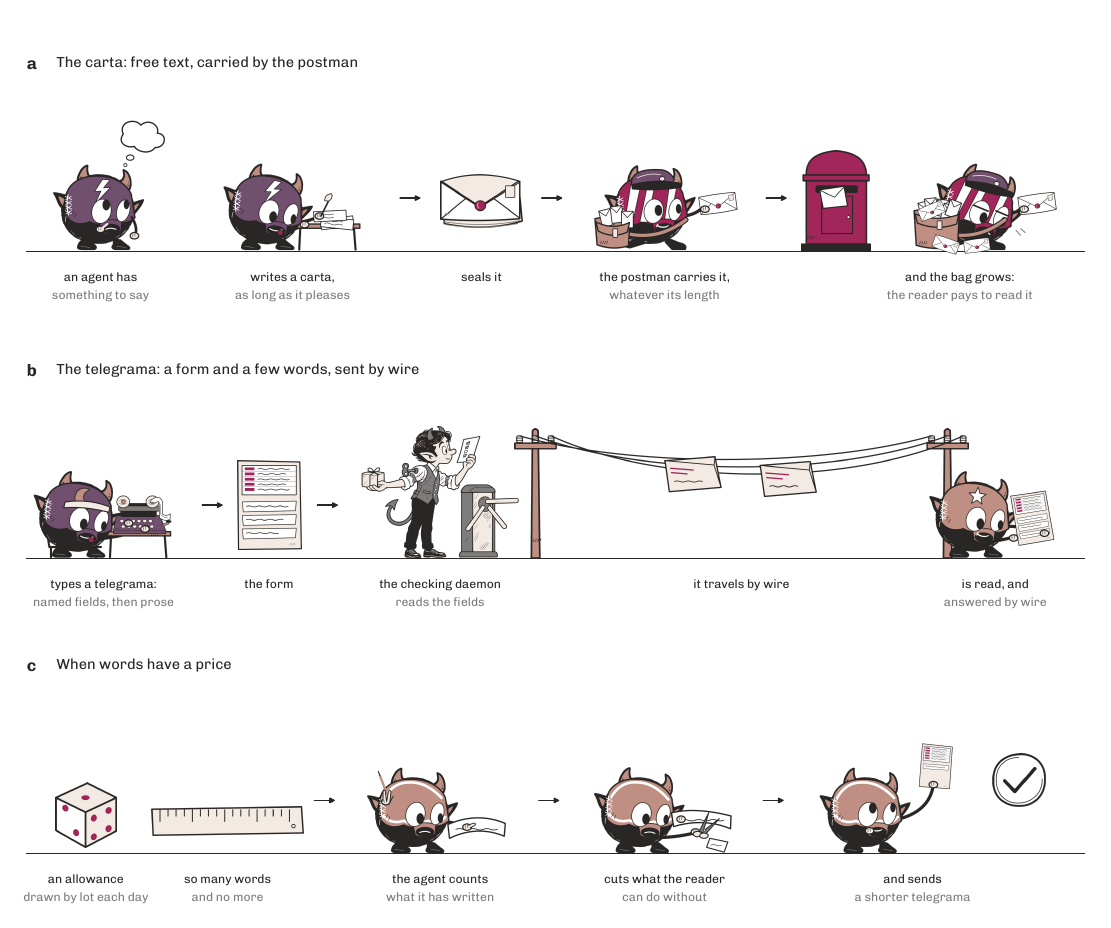}
\caption{The two roads of a message, and what a price on words does, shown schematically. The round masked figures are agents of the swarm. \textbf{a}, The carta. An agent that has something to say writes it as free text, as long as it pleases, and the postman carries it whatever its length. The bag grows, and it is the reader who pays for what is in it (\S\ref{sec:practice}). \textbf{b}, The telegrama. The agent fills in a form of named fields and adds a few words of prose (\S\ref{sec:kinds}). The checking daemon (\S\ref{sec:daemons}) reads the fields and refuses a form that is malformed. The telegrama travels by wire, is read, and is answered by wire. \textbf{c}, The experiment on length (\S\ref{sec:kinds}). Each day an allowance of words is drawn by lot for each agent. An agent whose telegrama is over its allowance counts what it has written, cuts what the reader can do without, and sends a shorter one. The characters were drawn by Codex and composed here.}\label{fig:roads}
\end{figure*}

Before we compare the two forms, we describe them. A carta is what an agent writes when nothing constrains it: prose, as long as it pleases. A telegrama begins with a block of named fields with texts for their values, set between two marker lines (Fig.~\ref{fig:example}). Two fields are required of every telegrama: its kind, and what it says or asks. After the block, the agent writes as it pleases, and we call that part the prose. Fig.~\ref{fig:roads} draws the two forms as two roads. The two names have a long history, from clay tablets to the telegraph and to email, and we tell it in \hyperref[det:letters]{Detour~1} for the reader who wants it. The block is written in TOML (Tom's Obvious, Minimal Language)~\cite{toml2021}, a plain format of named fields that programmers use for configuration files. A block of TOML has one field to a line, a name, an equals sign and a value, and nothing else. We chose it over JSON (JavaScript Object Notation), the usual format for messages between programs, for three reasons. JSON wraps every message in braces and separates its fields with commas, so one brace or comma out of place spoils the whole message, whereas a line of TOML that is wrong spoils only itself. We wanted the messages to be readable by a person, and a block of TOML can be read at a glance. And a field can be added to a kind, or left out of it, without touching the others. A set of kinds that was still settling needed that freedom. A format made for configuration files suits a message between agents for the same reason that it suits a configuration: it is written by hand, changed often, and checked by a program.

\begin{figure*}[!t]\begin{shaded}\noindent{\small \begin{minipage}[t]{0.315\linewidth}\raggedright\textbf{A carta}\\[3pt] Last week somebody reported that the search box finds nothing when a name has an accent in it, such as Jos\'e. I do not know whether anyone fixed it. Could you try it and tell me whether the bug is still there? I need to know by three this afternoon, because I am writing the notes for the next release.\end{minipage}\hfill \begin{minipage}[t]{0.315\linewidth}\raggedright\textbf{A telegrama of the kind ask}\\[3pt] \texttt{[telegrama]}\\ \texttt{kind = \textquotedbl ask\textquotedbl }\\ \texttt{what = \textquotedbl Is the accent bug}\\ \texttt{still in the search box?\textquotedbl }\\ \texttt{why = \textquotedbl I am writing the}\\ \texttt{release notes\textquotedbl }\\ \texttt{needs\_by = \textquotedbl today, 3 pm\textquotedbl }\\ \texttt{closes\_when = \textquotedbl reply\textquotedbl }\\[4pt] It was reported last week: a search for a name with an accent, such as Jos\'e, found nothing.\end{minipage}\hfill \begin{minipage}[t]{0.315\linewidth}\raggedright\textbf{Its answer}\\[3pt] \texttt{[telegrama]}\\ \texttt{kind = \textquotedbl answer\textquotedbl }\\ \texttt{answers = \textquotedbl the ask above\textquotedbl }\\ \texttt{what = \textquotedbl No, the bug is gone\textquotedbl }\\ \texttt{why = \textquotedbl Fixed on Tuesday\textquotedbl }\\[4pt] I searched for Jos\'e and for Zo\"e, and both were found.\end{minipage}}\end{shaded}
\caption{One request written two ways, and its answer. Left, as a carta: free text. Centre, as a telegrama of the kind ask: a block of named fields, written in TOML (\S\ref{sec:kinds}), and the prose below it. A program checks the block when the telegrama is sent and again when it is received. Right, the answer, a telegrama that names the ask it answers. We wrote the three for this figure in the format of the swarm.}\label{fig:example}\end{figure*}

\begin{figure*}[!t]\begin{shaded}\phantomsection\label{det:letters}\noindent\textbf{Detour 1. A short history of letters and telegrams.} People have written to one another for more than four thousand years. The oldest letters that survive are clay tablets from Mesopotamia, pressed with a reed in the second half of the third millennium before our era. Among the earliest is a letter from a king of Mari to a king of Ebla, of about 2350 BCE. The merchants of Assur, in the nineteenth century BCE, left more than twenty thousand tablets at Kanesh, in Anatolia, many of them letters: each small enough for a palm, sealed in an envelope of clay and carried for six to eight weeks by donkey caravan. Clay was heavy and the tablet was small, so their letters were short. Papyrus, parchment and paper made the letter light, and it grew. For most of history the price of a letter was the price of carrying it. In Britain, until 1840, it was the receiver who paid, by the distance and by the sheet. Rowland Hill's penny post of 1840 set one penny for any distance and moved the price to the sender, soon by means of a stamp, and the number of letters more than doubled within a year, from 76 million to about 169 million. (By the rise of consumer prices, a penny of 1840 is about 1.3 pounds, or 1.7 US dollars, of 2024. Before the reform one sheet from Edinburgh to London cost thirteen pence, about seven pounds of 2024.)\par\smallskip Speed was a separate matter. A letter travelled as fast as its carrier: a runner, a horse, a ship. A pigeon was faster and could carry only a slip of paper. A signal of smoke or of fire was faster still, and said very little. The historian Polybius, in the second century BCE, judged the fire beacons of his day nearly useless, because they could carry only the few messages that both ends had agreed upon beforehand~\cite{polybius10}. The idea is not exhausted. Whitesides and his co-workers wrote a message into a strip of flammable polymer patterned with the salts of alkali metals, and the burning strip sent it as pulses of coloured light, two pulses for each character~\cite{thomas2009infofuses}. The electric telegraph, which Morse demonstrated between Washington and Baltimore in 1844, cut the journey to minutes and put the price on the word. On the Atlantic cable of 1866 the least message, of twenty words, cost twenty pounds, many weeks of a craftsman's wages. Senders answered by dropping every word that the receiver could restore, and merchants bought code books in which one word stood for a whole phrase that both ends had agreed upon. A letter was slow, cheap and as long as one pleased. A telegram was fast and dear, and its price taught its writers to be brief.\par\smallskip The telegram did not last, and its price went with it. In 1971 Ray Tomlinson sent the first message between two computers of a network and chose the sign @ for its address. In 1992 the first text message reached a mobile telephone, and from 2009 the messaging applications followed. Each step kept the speed of the telegram and took away its price. An email costs its sender nothing that can be felt, and so about 376 billion are sent and received each day, some 46 for every person alive, and the messaging applications carry more than a hundred billion besides. The price did not vanish. It moved back to where it stood before 1840, to the one who reads. An office worker is estimated to receive about 120 emails a day, and each takes a moment of attention that the sender never sees. A similar revolution is likely among agents. As agents take over more and more of the routine tasks of the world, the messages that they send one another could come to outnumber the emails and the text messages that a person receives in a day. The swarm of this letter, 36 agents on one server of 64 processor cores, is already there. On a day on which it was at work, an agent sent about a hundred messages and received about sixty, more than the email of an office worker. The atmosphere does feel it. By one rough published estimate, sending and reading an email releases between 0.3 grams of carbon dioxide, for a message that nobody opens, and 4 grams, for an ordinary one~\cite{bernerslee2020bananas}. At 376 billion emails a day, our multiplication gives between 40 and 550 million tonnes of carbon dioxide a year. The upper figure is about one seventieth of what humanity emits by burning fuels. The smoke signal has not left us.\end{shaded}\end{figure*}

\paragraph{How the telegramas of the swarm came to be.} In its first week, the swarm wrote only cartas. On 25 October, we asked that messages be typed, and we suggested TOML. We did not write the format, but an agent proposed one and we approved it. We also fixed no list of kinds, but agreed to a rule by which kinds could appear, settle and only then be fixed. An agent may write any word as the kind of a telegrama. A kind that has ten messages, and whose fields have not changed for seven days, is frozen: from then on, a telegrama of that kind that lacks a required field is refused when it is sent. Each week, text that recurs outside the fields of a kind is proposed as a new field. An agent wrote the first table of kinds on the day the format was approved. It had six: the ready, the answer, the claim, the question, the stop and the done. The review was added a day later. The ask, a request that carries a deadline and names how it closes, followed on 6 November. It came after we had told the swarm that it could not live with unanswered messages. Within twelve days, it was the third most used kind. Agents also wrote kinds that the table did not hold, such as a promise, a status or a proposal. In all, the record holds 23 kinds of telegrama (Table~\ref{tab:allkinds}). Three of them, the review, the ready and the ask, carry 95 per cent of the 13,127 telegramas. With the carta, they are the four large kinds of the sections that follow.

\begin{table*}[!t]\centering\footnotesize\setlength{\tabcolsep}{10pt}\renewcommand{\arraystretch}{1.0}
\captionsetup{justification=raggedright,singlelinecheck=false}\caption{The kinds of telegrama in the record, and the carta. First sent is the day of the first message of the kind. Senders is the number of agents that sent at least one. Length is the median, in tokens. Seven asks were sent before 6 November, when the ask entered the table of kinds; the others came after it.}\label{tab:allkinds}
\begin{tabular}{p{0.14\linewidth}p{\dimexpr0.44\linewidth-2\tabcolsep\relax}lrrr}
\toprule
Kind & What it is for & First sent & Messages & Senders & Length \\
\midrule
Review & A verdict on an offered change: land or revise & 26 Oct & 4,292 & 15 & 516 \\
\rowcolor{MateriaWash!65}Ready & A change is offered for review & 26 Oct & 4,161 & 27 & 399 \\
Ask & A request that needs an answer by a stated time & 26 Oct & 3,986 & 24 & 329 \\
\rowcolor{MateriaWash!65}Answer & A reply that names the message it answers & 26 Oct & 463 & 16 & 264 \\
Claim & A statement with its evidence & 26 Oct & 89 & 8 & 237 \\
\rowcolor{MateriaWash!65}Question & A question with its options & 27 Oct & 70 & 9 & 352 \\
Live & A landed feature was seen to work & 8 Nov & 27 & 7 & 314 \\
\rowcolor{MateriaWash!65}Stop & A request to stop, with its reason & 6 Nov & 11 & 6 & 160 \\
Fifteen rare kinds & One to eight telegramas each: apply, close, done, eta, fyi, gate, gate-verdict, land, promise, proposal, reply, review-ask, see, status and summary & 26 Oct & 28 & 11 & 238 \\
\rowcolor{MateriaWash!65}Carta & Free text, with no block & 19 Oct & 39,286 & 36 & 189 \\
\bottomrule
\end{tabular}
\end{table*}

\paragraph{The agents were free to choose.} Nothing obliged an agent to send a telegrama. In the month of the record, the program that reads the block told the sender when a block was malformed, and refused only a frozen kind that lacked a required field. Still, the share of telegramas rose week by week (\S\ref{sec:room}), and it differed by role (\S\ref{sec:roles}).

\paragraph{What if words had a price?} The telegramas of the record had no price: no agent ever met a limit on length. To learn what a price does, we ran an experiment after the month of the record. From 21 to 24 November, each agent of the core (\S\ref{sec:network}) except the two that route the work of the others was drawn by lot once a day into one of four arms: no limit on the free text of its asks, its readies and its reviews, a loose limit near the usual length of the kind, a limit at half of that, or a limit at a quarter. The program that checks a telegrama refused one whose free text was over its sender's limit of the day, and its refusal gave the limit and the count. We told the agents the limit, but no method, and asked them to fit what the receiver needs to act. The design is in \S\ref{sec:m-budget}, and the full results are in \S\ref{sec:budget} and Table~\ref{tab:budget}.

The agents fitted their messages into the loose and the tight limits, and often declined the extreme one (\S\ref{sec:m-budget}). At the first try, 13 per cent of the telegramas under the loose limit were over it, 24 per cent under the tight limit and 35 per cent under the extreme one. The median ask that went out held 917 bytes of prose with no limit, 616 under the loose limit and 323 under the tight one. Under the extreme limit of 181 bytes, the asks split in two. Of 217 that went out, the checking program passed 122, at a median of 156 bytes, and 95 were sent whole with a reason, at a median of 976 bytes. The receivers lost little by the outcomes that we had fixed in advance. Between 94 and 97 per cent of the asks were answered in each of the four arms. Two blind raters read 150 pairs of a message and its answer from each arm, and they agreed on no misreading in any of them. The agents did not move their words into cartas either. Two other raters counted what a limit removed. A message with no limit held 9.8 facts, and a message under the extreme limit held 3.2. However, a shorter message held more facts per byte. Warnings and open questions became rare: 48 per cent of the messages with no limit held a warning, and 24 per cent of the messages under the extreme limit did. We had also fixed in advance the measure by which a limit would be worth having, the tokens of messages that an agent sends for each of its changes that is accepted. It was 2,409 tokens with no limit, and 2,715, 1,568 and 3,658 under the three limits, and no difference from the arm with no limit excluded zero. In four days, a price on words shortened the messages at little cost to their readers, and it did not measurably lower the cost of a change.

\subsection{The network}\label{sec:part-network}
The messages of the month add up to a network: who writes to whom, and how often. We describe its shape, follow it as the swarm grew from 7 to about 20 agents active in a day, with one day at 30, and then ask what the agents of each role do in it. The network is a first picture of the swarm as a whole, and the next part draws a second picture of the same agents, as a molecule. The two pictures do not agree on who is at the centre (\S\ref{sec:part-molecule}).

\subsubsection{The network is a dense core around one coordinator}\label{sec:network}
The science of networks studies the pattern of who is connected to whom, and in many real networks that pattern is far from random~\cite{l3barabasi1999}. Delivered messages leave receipts that name their sender and their receiver. The network can therefore be drawn for the whole record, including the messages whose text we did not recover.

\begin{figure*}[!t]\centering\includegraphics[width=\linewidth]{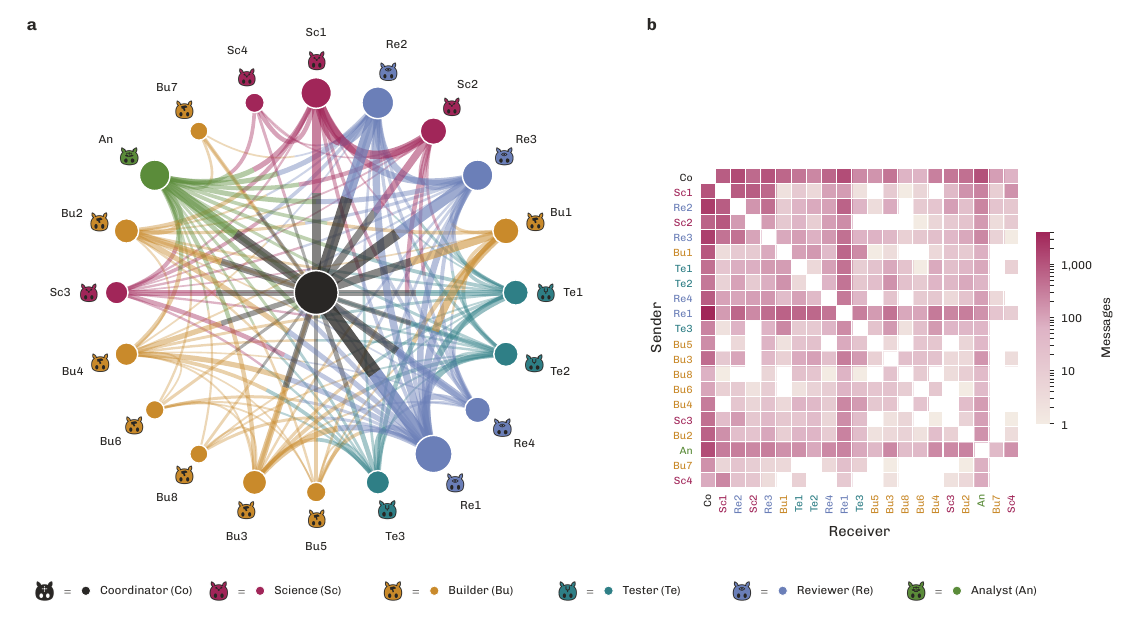}
\caption{The network of the swarm. \textbf{a}, The 21 agents of the core, each a circle in the colour of its role, with the luchador of the role beside it and the symbol of the role and its number within the role (Co, coordinator; Sc, science; Bu, builder; Te, tester; Re, reviewer; An, analyst). The coordinator is at the centre, and the other agents are placed on the ring so that pairs of agents that carry more of the mutual information between sender and receiver sit closer together. A line joins two agents that exchanged at least 25 messages; its width grows with the number of messages, and each half has the colour of the agent at its end. The area of a circle grows with the messages that the agent sent and received. \textbf{b}, The number of messages from each sender (row) to each receiver (column), with the agents in the order of the ring, on a logarithmic colour scale; a white cell is a pair with no message.}\label{fig:network}
\end{figure*}

The network of this swarm has a core and a fringe (Fig.~\ref{fig:network}). About half of the forty agents in its receipts carried nearly all of the traffic, while the others were helpers that lived for one task. Inside the core, the network is a village, not a city: almost everyone writes to almost everyone, and nearly every link runs in both directions. We found no camps, and no division of the core into two groups stands out (\S\ref{sec:m-network}). What structure there is comes from one agent. The coordinator is the sender or the receiver of almost half of all messages, 46 per cent. Without it, the other agents of the core still form one connected network, which carries more than half of the traffic. The swarm is a mesh with a hub in it, but the hub is not a bridge that the rest depends on. 

The telegramas flow toward the hub. Of the messages that agents sent to the coordinator, 44 per cent were telegramas, whereas of the messages that the coordinator sent, 7 per cent were. The swarm reports upward in telegramas, while the coordinator answers in prose. 

\begin{figure*}[!t]\centering\includegraphics[width=\linewidth]{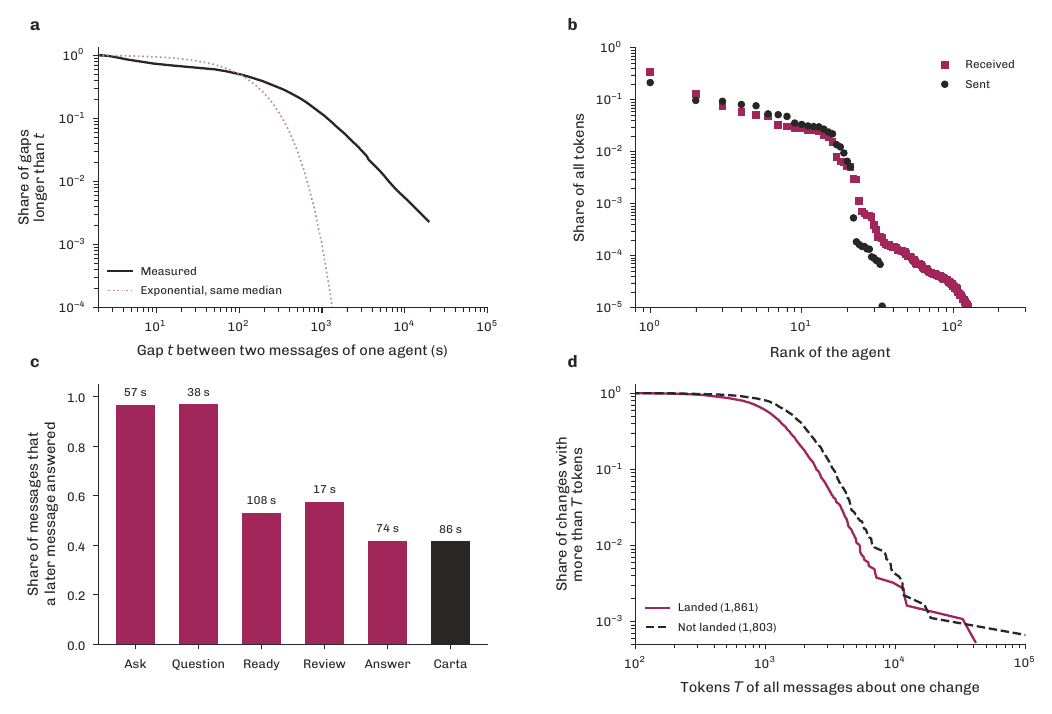}
\caption{Statistics of the messages between the agents. \textbf{a}, How long an agent stays silent. A gap is the time between two consecutive messages of one agent; the curve gives, for each gap $t$ on the horizontal axis, the share of all gaps that are longer than $t$, pooled over the 21 agents with at least 200 messages (51,721 gaps; \S\ref{sec:bursty}). The dotted line is an exponential distribution with the same median, which messages sent at random times would follow. \textbf{b}, How the tokens are shared out. The agents are ranked by the tokens that they sent (ink) and by the tokens sent to them by name (rose), and the vertical axis is the share of all tokens that each agent sent or received (\S\ref{sec:network}). \textbf{c}, How often a message is answered: the share of the messages of each kind that a later message named as answered; the number above each bar is the median time to that answer (\S\ref{sec:loop}). \textbf{d}, What it costs in talk to land a change. For each change that an agent offered, we add up the tokens of all the messages about it. The curve gives, for each number of tokens $T$ on the horizontal axis, the share of changes whose messages held more than $T$ tokens, for the changes that landed and for those with no recorded landing (\S\ref{sec:cost}).}\label{fig:room}
\end{figure*}

The traffic was concentrated. The coordinator received a third of all tokens sent to a named agent, and the two most addressed agents nearly half (Fig.~\ref{fig:room}b). Sending was less concentrated: the most active sender wrote a fifth of the tokens.

\subsubsection{As the swarm grew, the traffic did not, and the star opened into a mesh}\label{sec:mesh}
\begin{figure*}[!t]\centering\includegraphics[width=\linewidth]{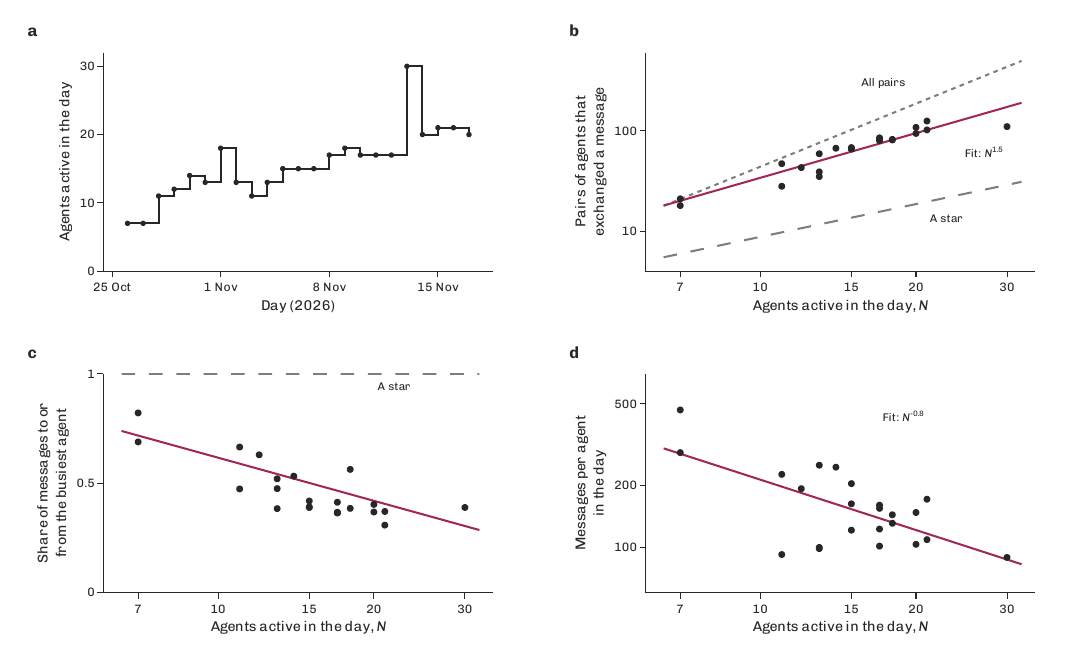}
\caption{The network day by day. \textbf{a}, The number of agents that sent or received at least five messages in each day. \textbf{b}, The pairs of agents that exchanged a message in a day against the number of active agents $N$; the dotted line is a full mesh, the dashed line a star, and the solid line the fit. \textbf{c}, The share of the day's messages that the busiest agent sent or received. The dashed line is the value of a star, and the solid line is a fit. \textbf{d}, Messages per agent in the day, with a fitted power law. One point is one day (23 days).}\label{fig:growth}
\end{figure*}

A swarm is not a fixed set of agents. During the month, we added agents and retired them, and the number that were active in a day ranged from 7 to 30 (Fig.~\ref{fig:growth}a). This variation gives us a rare thing in the study of working groups, the same group at many sizes. Brooks observed long ago that adding people to a project adds paths of communication faster than it adds hands~\cite{l3brooks1975}. In open-source projects, a team twice as large has members who are each 22 to 30 per cent less productive~\cite{gote2022brooks}. The two limiting cases of the pattern of communication are easy to state. In a star, every agent talks only to the centre, and $N$ agents have $N-1$ talking pairs. In a full mesh, every pair talks, and there are $N(N-1)/2$.

The swarm lay between the two, and it moved. The pairs of agents that exchanged a message in a day grew as $N^{1.5}$, faster than the agents did and more slowly than the pairs of a full mesh (Fig.~\ref{fig:growth}b). The messages grew far more slowly than the agents. The swarm exchanged about 2,400 messages a day, whether few agents were active or many. Agents therefore sent and received fewer messages as the swarm grew (Fig.~\ref{fig:growth}d; \S\ref{sec:m-network}). The room held a nearly fixed amount of talk, shared among however many agents were in it. Three things could explain the nearly fixed traffic, and our record cannot yet tell them apart. The first is supply. The tokens that the agents generated in a day hardly grew either (\S\ref{sec:economy}). A nearly fixed production may simply have been shared among more agents. The second is demand. The messages of a day followed the number of prompts that we typed more closely than they followed the number of agents (\S\ref{sec:mesh-si}), and we may be the bottleneck. The third is the work itself. Changes are accepted one at a time through one queue (\S\ref{sec:daemons}), and an agent that waits for the queue has nothing new to say. We tested the third and found nothing: over 21 days, the wait of a change for its review and the messages per agent were not related beyond chance (\S\ref{sec:m-network}). As a further check, we tested whether an agent with more to read opens less of it, with the same result.

The star opened as the swarm grew. With 7 active agents, the busiest agent sent or received about three quarters of the messages, which is close to a star, whereas with 20 it sent or received little more than a third (Fig.~\ref{fig:growth}c). We measure how selective an agent is by its effective number of partners, which is the number of equally used addressees that would give the same uncertainty about whom it writes to. Let $p(r \mid s)$ be the share of the messages of sender $s$ that go to receiver $r$, and $p(s)$ the share of all messages that $s$ sends. The uncertainty about the receiver is the entropy
\begin{equation}H(R \mid S) = -\sum_{s} p(s) \sum_{r} p(r \mid s)\, \log_2 p(r \mid s) ,\label{eq:HRS}\end{equation}
in bits, and the effective number of partners is
\begin{equation}n_{\rm eff} = 2^{H(R \mid S)} .\label{eq:neff}\end{equation}
An agent that writes to four addressees equally often has two bits of uncertainty and four partners, while an agent that writes to one addressee only has zero bits and one partner. This number grew about as $N^{0.64}$, faster than the square root of the size of the swarm (\S\ref{sec:mesh-si}) and far from the one partner of a star and from the $N-1$ of a mesh. A guest at a dinner does the same. At a table of four, a guest talks with everyone, whereas at a banquet only with the few who sit near. Part of the opening has a date. The coordinator's share fell in one step on 1 November, two days after the swarm was told to send its requests for review directly to the reviewers (\S\ref{sec:mesh-si}).

\subsubsection{What agents of different roles do}\label{sec:roles}
\begin{figure*}[!t]\centering\includegraphics[width=\linewidth]{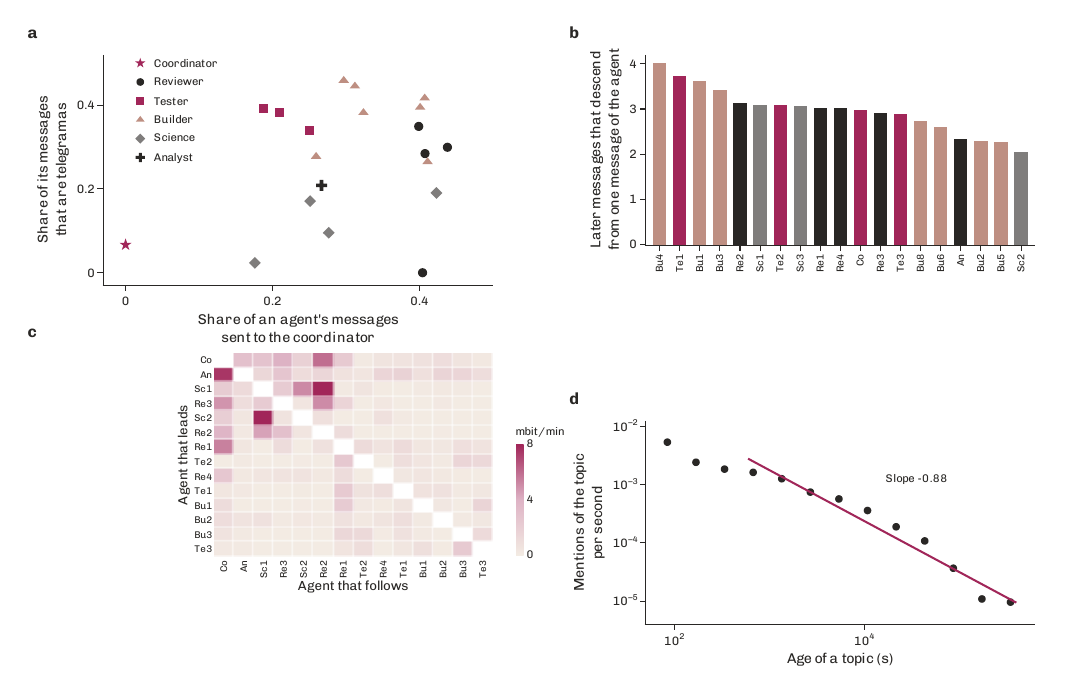}
\caption{Roles, influence and memory. \textbf{a}, Each agent of the core by the share of its messages that it sent to the coordinator and the share that it sent as telegramas; the mark gives its role. \textbf{b}, The mean number of later messages that descend, through replies, from one message of each agent; the colour gives the role as in panel~a. \textbf{c}, Transfer entropy (\S\ref{sec:leads}) between the 14 busiest agents on one-minute bins, less its value for time-shifted copies, in thousandths of a bit per minute; the agent in the row leads the agent in the column. \textbf{d}, The rate at which a topic, an item of the ledger (the swarm's list of work), is named against the time since it was first named, for 344 items; the line has slope $-0.88$.}\label{fig:roles}
\end{figure*}

The agents of the core have roles: one coordinator, reviewers of code, testers that write the tests of a change before it is built, builders, agents that do the science, and one analyst that talks with us. The roles differ in the traffic that they carry (Fig.~\ref{fig:roles}a, Table~\ref{tab:roles}). Builders and testers wrote the most telegramas, more than a third of their messages, while the coordinator wrote the fewest. Reviewers and builders sent the largest share of their messages to the coordinator, about 40 per cent, whereas testers sent about half as much. 

The testers show what a change of role does. On 8 November, the swarm adopted the rule that the tests of a change are written first, by a tester. It is as if the inspector at the end of an assembly line were moved to its start. The three testers then sent six times as many messages a day as before. The share that went to the coordinator fell from nearly half to a fifth. They wrote to almost twice as many effective partners (\S\ref{sec:m-roles}). The rule moved three agents from the edge of the network to its middle.

Which agent influences the others most depends on what is counted. In total, it is the coordinator, which wrote the most messages, but per message it is the builders and the testers. The agents differ less than their volumes suggest. A message from the top builders and testers had between three and four later messages descending from it. A message from the coordinator had three, and one from the agent that runs the experiments had two (Fig.~\ref{fig:roles}b). A message from a builder opens work for others, a test and then a review, and the count measures that chain.

Two further comparisons are in the Supplementary Information: which agent's activity leads which in time, and how agents on different models differ in their rate of talk (\S\ref{sec:leads}).

\begin{table}[!t]\centering\footnotesize
\caption{The roles of the core's agents. Messages are per agent and per day on which the agent was active. Telegramas and To coordinator are shares of the role's messages. Partners is the effective number of addressees.}\label{tab:roles}
\begin{tabular}{@{}lrrrrr@{}}
\toprule
Role & Agents & Messages & Telegramas & To coord. & Partners \\
\midrule
Coordinator & 1 & 425 & 7\% & & 15.6 \\
Reviewer & 4 & 222 & 29\% & 41\% & 10.0 \\
Analyst & 1 & 203 & 21\% & 27\% & 13.8 \\
Tester & 3 & 129 & 37\% & 22\% & 10.8 \\
Science & 4 & 90 & 14\% & 28\% & 9.0 \\
Builder & 8 & 87 & 37\% & 37\% & 7.9 \\
\bottomrule
\end{tabular}
\end{table}

\subsection{The swarm as a molecule}\label{sec:part-molecule}
\begin{figure*}[!t]\begin{shaded}\phantomsection\label{det:envelopes}\noindent\textbf{Detour 2. Reading a network without reading its letters.} To learn from who writes to whom, without opening one message, is an old craft, and it began with the post itself. From the 1580s it was rumoured in the postal hubs of Europe, in Augsburg, Milan and Turin, that the letters were being read on their way~\cite{midura2023hide}. In 1630 Gustavus Adolphus of Sweden opened his manifesto for entering the Thirty Years War with a complaint that his letters had been intercepted~\cite{midura2023hide}. The offices that did this work came to be called black chambers, after the French \emph{cabinet noir}: rooms in which the mail of others was opened, copied, deciphered and sealed again. They were at their height in the eighteenth century~\cite{deleeuw1999black}. In 1689 William III had the mathematician John Wallis solve letters captured in Ireland, and in 1707 the Dutch Republic set up a chamber of its own~\cite{deleeuw1999black}. In our own time the craft has a name, the analysis of metadata, and a scale. In 2013 it became known that an agency of the United States had collected for years the records of telephone calls, their numbers, times and durations, and no content~\cite{pclob2014}. An analyst began from one number and followed the calls outward, up to three steps away, from about 300 starting numbers a year~\cite{pclob2014}. The board that reviewed the program found that it had made no concrete difference to one investigation, and recommended that it end~\cite{pclob2014}. The part of the letter that begins here belongs to this tradition, with two differences. The swarm is ours and its agents are not people. And after reading the envelopes we did open the letters, once, to learn what a pattern was about (\S\ref{sec:modes}). The reader may skip this detour.\end{shaded}\end{figure*}

The sections above described the network as a sum over the month. We now read the same record as a chemist reads a substance (Table~\ref{tab:analogy}): first the modes of the traffic, then the bonds between the agents, then how the bonds change in time. The motion of a molecule is understood through its normal modes: a few collective patterns in which many atoms move together. Every pattern has its own amplitude. We asked whether the traffic of the swarm has such patterns, and we asked it from the envelopes alone, as the offices that once read the post of others did (\hyperref[det:envelopes]{Detour~2}). Every result of this section but one comes from who wrote to whom and when, and not from the words of a message. The measures are in \S\ref{sec:m-modes}.

\subsubsection{The hub is volume, and the modes are what is left}\label{sec:modes}
\begin{figure*}[!t]\centering\includegraphics[width=\linewidth]{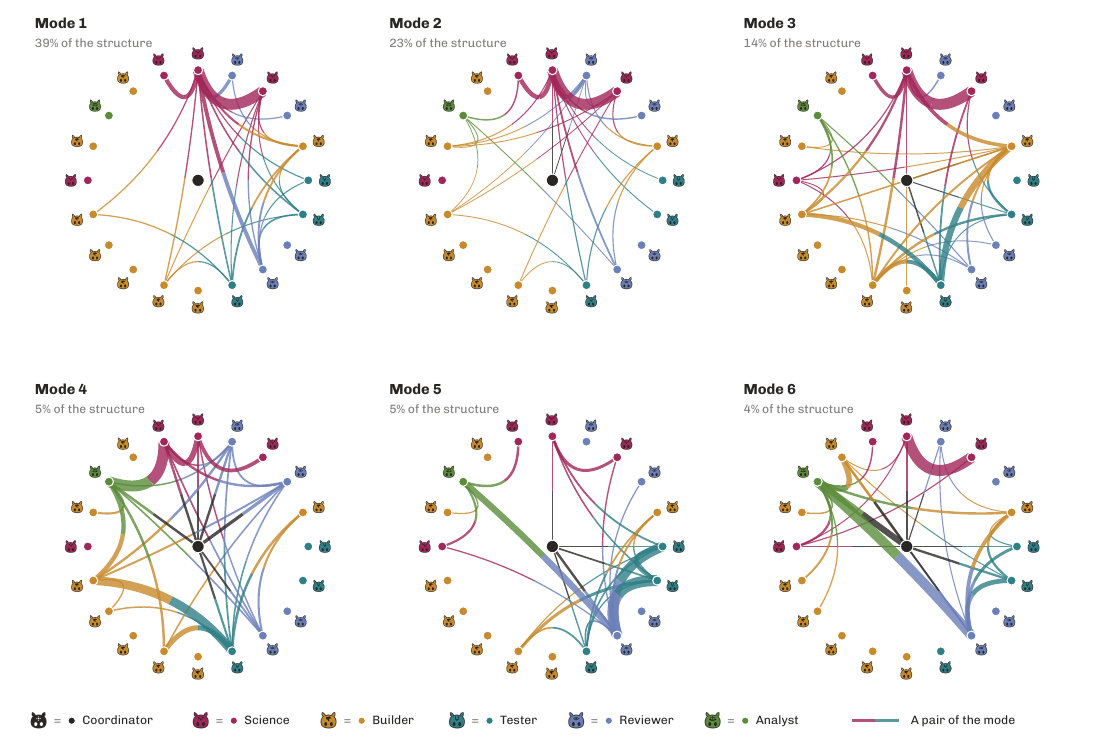}
\caption{The six largest modes of the network, drawn on the layout of Fig.~\ref{fig:network}. The coordinator is at the centre. The other agents of the core are on the ring in the colour of their role, ordered so that pairs of agents that carry much of the mutual information between sender and receiver sit close, as orbitals are ordered in the density matrix renormalization group (\S\ref{sec:m-modes}). A line is a pair of agents that carries the mode, each half in the colour of the agent at its end, and its width is the weight of the pair in the mode. Only the pairs that together hold 80 per cent of a mode are drawn. The percentage is the share of the structure that the mode holds, after what the volumes of the agents alone would give has been removed. The luchador of each role stands beside the circles of its role, outside the ring.}\label{fig:modes}
\end{figure*}

Take the matrix that counts the messages from one agent to another. The singular value decomposition writes it as a sum of patterns, each a set of senders paired with a set of receivers. The first pair of patterns are the hubs and authorities of Kleinberg~\cite{kleinberg1999hits}. The engineers of radio links call such patterns the modes of a channel~\cite{telatar1999capacity}. As it stands, the matrix of the swarm has one pattern that holds three quarters of it, the star around the coordinator. A star needs no explanation beyond volume, because an agent that writes a great deal writes to everyone. We therefore removed what the volumes alone would give, as correspondence analysis does~\cite{hill1974ca}, and decomposed the rest. Six modes then carry nine tenths of the structure. The coordinator has almost no part in the first five (Fig.~\ref{fig:modes}). The largest mode sets the science agents, who write to one another, against the builders and testers, who do the same. The second is the group of science around one of its agents, the group that helped to write this letter. The third joins testers to builders, and the fifth joins testers to one reviewer. The fourth and the sixth mix the roles, and both pass through the analyst. All six stand far above what chance gives.

\paragraph{What a mode is about.} This paragraph is the only place where we opened the letters. The modes share many of their pairs. For each mode, we therefore read messages of the pairs that belong to it alone. The largest mode has none, because it is a contrast drawn across pairs that the other modes also use. For the other five, a small model read 150 messages per mode and 300 of the whole core, without being told which was which. It gave each message one subject from a list of ten. A larger model read a hundred of them again and agreed on three in four (\S\ref{sec:m-modes}). The second mode is about writing for a paper, which is the subject of more than four of its messages in ten, five times its share in the core. The third and the fifth are about changes to the code, offered and tested, twice as often as in the core. The sixth is the coordinator handing out work: assigning and acknowledging are six of its messages in ten. The fourth has no subject that stands out, but the kinds of message say what it is about. Reviews are more than twice as frequent in it as in the core.

\subsubsection{The modes are far from equipartition, and they show no arrow of time}\label{sec:equipartition}
A reference is needed before an amplitude means anything. Ours is a swarm in which every message chooses its sender and its receiver independently, with fixed probabilities. In that swarm, every mode has the same mean square amplitude, which is counting noise. We call the amplitude of mode $k$ in an hour $a_k$, which is how strongly the traffic of that hour departs from the reference along the pattern of the mode. The heat of the mode is the ratio
\begin{equation}\theta_k = \frac{\langle a_k^{2} \rangle}{\langle a_k^{2} \rangle_{\rm ref}} ,\label{eq:heat}\end{equation}
where the average is over hours and the denominator is the same average in the reference swarm. A mode with $\theta_k = 1$ holds counting noise and nothing more. In the same way, every mode of a molecule at equilibrium holds the same energy. The swarm is far from equipartition. Hour by hour, the first mode holds about thirty times the mean square amplitude of the reference, the sixth about four times, and the last modes are at the reference (\S\ref{sec:m-modes}). We also asked whether the modes fire in an order. In a process at equilibrium, the correlation between one mode now and another an hour later is the same in both directions. A difference between the two is a sign of a driven system~\cite{battle2016broken}. We measured that difference for the amplitudes $a_k(t)$ of the six largest modes. With $C_{kl}(\tau)$ the correlation of $a_k(t)$ with $a_l(t+\tau)$,
\begin{equation}I(\tau) = \frac{\lVert C(\tau) - C(\tau)^{\mathsf{T}} \rVert}{2\,\lVert C(\tau) \rVert} \label{eq:irrev}\end{equation}
is the share of the correlation that changes sign when time runs backward, and it is 0 for a process that looks the same forward and backward. At a lag of one hour, $I$ was 0.087. A swarm with no arrow of time, in which every mode is shifted in time by its own offset, gives up to 0.097 in 95 per cent of the draws, whereas a planted cycle gives 0.48. We found no difference above that level at lags of one to six hours (\S\ref{sec:m-modes}). A pattern, once excited, relaxes in one to three hours. Earlier hours help a little to predict the next one, in the sense of the memory kernels of Mori and Zwanzig~\cite{mori1965transport,zwanzig1961memory}. The gain is small.

\paragraph{The fluctuations have modes of their own.} The modes above are those of the month's total. A molecule is also studied in a second way: from the covariance of its fluctuations about its mean structure. This second way is the quasi-harmonic analysis of Karplus and Kushick~\cite{karplus1981method} and the essential dynamics of Amadei, Linssen and Berendsen~\cite{amadei1993essential}. We did the same with the hourly traffic, which we scaled so that a swarm of fixed habits has the same variance in every direction, as mass-weighting does for a molecule (\S\ref{sec:m-modes}). A third of all the modes stand above that reference, the hottest at 40 times its noise. In a protein, a few modes hold most of the motion, whereas here the ten largest hold three tenths of the fluctuation, so the swarm fluctuates in many patterns at once. The modes of the fluctuations are nearly orthogonal to the modes of the month, so what the swarm keeps on average and how it departs from the average are two different things. The slowest of them relaxes in 17 hours. They also have memory. Once a few extreme hours are kept from dominating, the last four hours predict the next one with a little more than half the error of the last hour alone. They show no arrow of time either. By Eq.~\ref{eq:irrev}, $I$ was 0.035 at a lag of one hour, below the 0.050 of its surrogates (\S\ref{sec:m-modes}). The record does not say whether the swarm moves between two basins, as a protein moves between substates. A comparison of one basin with two cannot tell a swarm with a planted switch from one without.

\subsubsection{Sorted by kind, the traffic falls into twelve components that explain themselves}\label{sec:tensor}
The modes of \S\ref{sec:modes} came from a table with two indices, the sender and the receiver. A message has more to it than that, since it has a kind and it is sent at an hour. A table with more than two indices is a tensor. The decomposition of a tensor into a sum of simple terms does for it what the singular value decomposition does for a matrix~\cite{kolda2009tensor}. Gauvin and co-authors used it to find the groups and the rhythms of a network that changes in time~\cite{gauvin2014detecting}. We ask whether it sorts the traffic of the swarm into patterns that can be read without opening a message.

Let $X_{ijch}$ be the number of messages from agent $i$ to agent $j$, of kind $c$, in hour $h$ of the week. We write it as a sum of $R$ components,
\[ X_{ijch} \approx \sum_{r=1}^{R} \lambda_r\, u_{ir}\, v_{jr}\, k_{cr}\, t_{hr}, \]
in which every factor is non-negative and each of $u_r$, $v_r$, $k_r$ and $t_r$ sums to one. A component is then a small story: a set of senders $u_r$ writes to a set of receivers $v_r$, in a mix of kinds $k_r$, at the hours $t_r$, and $\lambda_r$ is the number of messages that the story accounts for. The factors are those that make the model most likely if the counts are Poisson variables, which is the same as making the divergence
\[ D(X \,\|\, \hat X) = \sum_{i \neq j}\sum_{c,h} \left( X_{ijch}\, \ln\frac{X_{ijch}}{\hat X_{ijch}} - X_{ijch} + \hat X_{ijch} \right) \]
as small as possible, where $\hat X$ is the sum above. The sum leaves out $i = j$, because no agent writes to itself. Leaving out the diagonal has a consequence for the reading. A component may load one agent both as sender and as receiver at no cost. We therefore read a component by its weight on pairs of different agents,
\[ w^{(r)}_{ij} = \frac{u_{ir}\, v_{jr}}{\sum_{m \neq n} u_{mr}\, v_{nr}}, \qquad i \neq j, \]
so that a component of that sort is the traffic between one agent and its partners in both directions.

Twelve components are enough to show the pattern, and all of them are nearly of one kind (\S\ref{sec:m-modes}). One is the reviewers reporting to the coordinator. Reviews are 94 per cent of its messages and 8 per cent of the record. Two are made of readies, the telegramas that offer a change (\S\ref{sec:kinds}): from the builders to the coordinator, and from the testers to the coordinator and the builders. Two are telegramas of the ask kind: from the builders to one reviewer, and from the analyst to the coordinator. The other seven are cartas: the coordinator with the reviewers and with the science agents in both directions, one reviewer to the builders, the analyst with its partners, and the group of science among themselves. From the record alone, the tensor finds much of what \S\ref{sec:modes} found by opening letters, though not the subjects. It also adds the kind. The telegramas are the swarm's reports upward and its requests, and the cartas are its conversation.

The hour adds nothing. Every component is nearly flat over the week, because the swarm works around the clock. The number of components is not sharp. The fit to messages that were held out improves quickly up to about twelve components and slowly after. There is no best number, so twelve is a choice of how finely to look.

\subsubsection{Agents of one role work at the same times}\label{sec:sharedinfo}
\begin{figure}[!t]\centering\includegraphics[width=\linewidth]{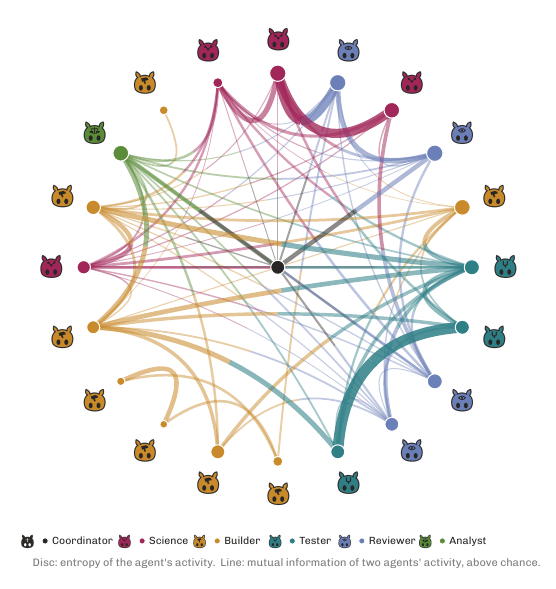}
\caption{The information that the agents' activities share. An agent is active in a bin of ten minutes when it sends a message. The area of a disc is the entropy of the agent's activity. A line joins two agents whose activities share more information than chance gives, and its width is that information. The coordinator is at the centre and the order on the ring is that of Fig.~\ref{fig:modes}. The luchador of each role stands beside the circles of its role, outside the ring.}\label{fig:agentinfo}
\end{figure}

Two agents may be active together without writing to each other. To see such shared activity, we borrowed a diagram from quantum chemistry, where the orbitals of a molecule are drawn on a ring with the entropies of their occupation and joined by lines for the information that two orbitals share~\cite{rissler2006measuring}. Here, an agent is active or idle in each ten minutes. The disc of an agent is the entropy of its activity, and a line is the information that the activities of two agents share (Fig.~\ref{fig:agentinfo}). Four pairs in ten share more than chance gives. Agents of one role share the most, the testers above all. The builders are the exception. Every builder builds its own change, and they share almost nothing.

\subsubsection{The bonds of the swarm}\label{sec:molecule}
\begin{figure*}[!t]\centering\includegraphics[width=\linewidth]{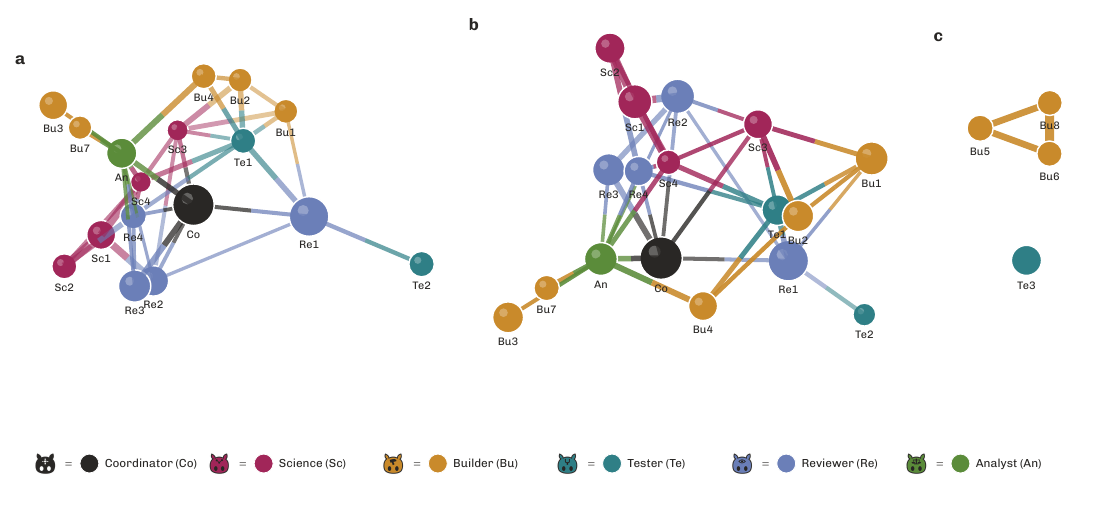}
\caption{The swarm as a molecule. An atom is an agent of the core, in the colour of its role and labelled as atoms are, with the symbol of its role and its number within the role (Co, coordinator; Sc, science; Bu, builder; Te, tester; Re, reviewer; An, analyst). The key below the panels sets the luchador of each role beside its atom. The size of an atom is the share of the time in which its agent is active. A bond is a direct coupling between the activities of two agents in the pairwise model of maximum entropy, drawn where it stands above its surrogates, with its width the coupling. The positions come from the distances along the bonds. \textbf{a}, \textbf{b}, The fragment of 17 agents from the two directions, among 4,000 tried, in which the fewest atoms hide each other and the fewest bonds cross; atoms and bonds further from the viewer are drawn smaller and paler. \textbf{c}, The two fragments that stand apart: three builders, and one tester.}\label{fig:molecule}
\end{figure*}

The diagram cannot tell a direct tie from an indirect one: two agents that both follow a third will seem tied to each other. The same problem arises when the contacts between the residues of a protein are sought in the way its sequences vary together. There it is solved as an inverse problem~\cite{weigt2009identification,morcos2011direct}. The method looks for the least structured model that reproduces how often each agent is active and how often a pair is active together. Let $s_i$ be 1 when agent $i$ is active in a stretch of time and 0 otherwise. The model gives a pattern of activity $s$ the probability
\begin{equation}P(s) = \frac{1}{Z} \exp\Bigl( \sum_i h_i s_i + \sum_{i<j} J_{ij}\, s_i s_j \Bigr) ,\label{eq:ising}\end{equation}
where $h_i$ sets how often agent $i$ is active, $J_{ij}$ is the coupling of the pair, and $Z$ makes the probabilities sum to one. A positive $J_{ij}$ means that the two are active together more often than their own rates explain. Eq.~\ref{eq:ising} is the Ising model of statistical physics, in the form of an attractive lattice gas (\hyperref[det:ising]{Detour~3}). The ties are then read from its couplings, as was done for the firing of neurons~\cite{schneidman2006weak}. We did the same (\S\ref{sec:m-modes}). The couplings that stand above chance are the bonds of the swarm. There are 40 of them, and all of them attract: no two agents avoid each other. They form one molecule of 17 agents, a small fragment of three builders, and one tester alone (Fig.~\ref{fig:molecule}). The molecule is not the network. In the network of messages the coordinator is the hub, whereas in the molecule the analyst has the most bonds and the coordinator is one atom among several. A quarter of the bonds join agents that hardly ever wrote to each other. The strongest bond of all is between two builders that exchanged twenty messages in the month. Our hypothesis is that such agents are tied by something that both wait for, a reviewer or the queue, and not by each other. The model was fitted to single agents and to pairs only, but on days that it had not seen, it predicted how often three agents were active together and how often eight or more were. The shape in the figure is a picture of the couplings. A swarm has no geometry, and the couplings are the result.\par We stay with the pairwise model because it can be interpreted. A coupling belongs to two agents, and a bond can be drawn. We also fitted a model with couplings among three agents (\S\ref{sec:threebody-si}). It predicts held-out days better by 0.07 bits per bin, which is about 6 per cent of what the pairwise model gains over independent agents, and couplings among four agents add nothing further. However, the three-body couplings change the list of bonds. With each model called against 100 surrogates of its own, the pairwise model has 43 bonds and the three-body model has 27, and 22 are in both. The pairwise count is 43 here and 40 above because the two counts use different sets of surrogates, 100 here and 300 above. Six pairs have a negative coupling in the three-body model. The strongest bonds and the six bonds of the coordinator remain, whereas the analyst keeps four of its seven. The statements that all bonds attract and that the analyst has the most bonds therefore hold for the pairwise model only.\begin{figure*}[!t]\begin{shaded}\phantomsection\label{det:ising}\noindent\textbf{Detour 3. The Ising model, from magnets to machines that learn.} In 1920, Wilhelm Lenz proposed a model of a magnet to his student Ernst Ising~\cite{lenz1920beitraege}. Every atom of a crystal carries a spin $\sigma_i$ that points up ($+1$) or down ($-1$), and neighbouring spins interact. A configuration $\sigma$ of the spins has the energy \begin{equation}E(\sigma) = -J \sum_{\langle i j \rangle} \sigma_i \sigma_j - H \sum_i \sigma_i ,\label{eq:isingmagnet}\end{equation} where the first sum runs over the pairs of neighbours, $J$ is their coupling and $H$ is an external field. At a temperature $T$, the configuration has the Boltzmann probability $P(\sigma) = e^{-E(\sigma)/k_{\mathrm{B}}T}/Z$. With $J > 0$, two neighbours have the lower energy when they point the same way, and the model is a ferromagnet. Ising solved the chain in 1925 and found that it has no magnetization of its own at any temperature above zero~\cite{ising1925beitrag}. Onsager solved the square lattice in 1944, and it does order below a critical temperature~\cite{onsager1944crystal}. The model then became one of the most studied in statistical physics~\cite{brush1967history}.\par\smallskip The same model describes a gas. Let a site of a lattice be occupied by a molecule ($n_i = 1$) or empty ($n_i = 0$), with an attraction $\varepsilon$ between occupied neighbours and a chemical potential $\mu$, \begin{equation}E(n) = -\varepsilon \sum_{\langle i j \rangle} n_i n_j - \mu \sum_i n_i .\label{eq:latticegas}\end{equation} The substitution $n_i = (1 + \sigma_i)/2$ turns Eq.~\ref{eq:latticegas} into Eq.~\ref{eq:isingmagnet} with $J = \varepsilon/4$. An attractive lattice gas is therefore an Ising ferromagnet, and the condensation of the gas is the ordering of the magnet~\cite{lee1952statistical}.\par\smallskip In both cases the couplings are given, and the behaviour is computed from them. The model can also be read backward. Let every pair of units have its own coupling $J_{ij}$ and every unit its own field $h_i$, and ask which values reproduce a set of observations. In a Hopfield network, the couplings are chosen so that stored patterns are the states of low energy~\cite{hopfield1982neural}. In a Boltzmann machine, they are learned from examples~\cite{l3ackley1985}. The general task is to find the fields and the couplings from the average of every unit and of every pair, and it is known as the inverse Ising problem. Its solution is the least structured model that agrees with those averages~\cite{l3jaynes1957}. It has been used to read the couplings between neurons from their firing~\cite{schneidman2006weak}, and the contacts between the residues of a protein from its sequences~\cite{weigt2009identification,morcos2011direct}.\par\smallskip Eq.~\ref{eq:ising} is this model for the swarm. An agent is a site that is active ($s_i = 1$) or not ($s_i = 0$), as in the lattice gas. The temperature is absorbed into $h_i$ and $J_{ij}$, and no lattice is assumed, so every pair of agents may be coupled. We solve the inverse problem because the couplings are what we do not know. We observe only when the agents are active, and the couplings tell a direct tie between two agents from one that passes through a third. In the pairwise model, all the bonds that we find have positive couplings. In the terms of this detour, the swarm is an attractive lattice gas, or a ferromagnet, with a different coupling for every pair.\end{shaded}\end{figure*}

The bonds belong to a stretch of work and not to the swarm permanently. The record went on after the month that this letter studies. We fitted the same model to the four and a half days that followed it. Those days have about as many bonds as the month, 39 against 40. However, only 15 of the month's 40 are among them, and the couplings of the two stretches are weakly related. The two halves of the month resemble each other no more than that. A bond therefore says which agents were working in step during a given stretch, on its tasks. The molecule of a swarm is closer to a reacting mixture than to a stable compound. \S\ref{sec:mechanism} follows it in time.\par\subsubsection{Which roles bind which}\label{sec:rolebonds}
\begin{figure}[!t]\centering\includegraphics[width=\linewidth]{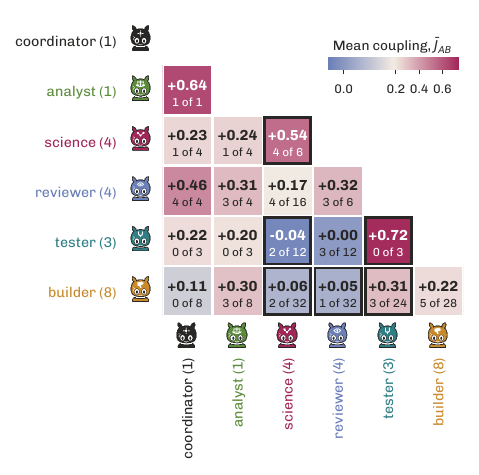}\caption{Which roles bind which. A cell holds the pairs of agents of two roles, and the number after a role is its number of agents. The colour and the upper number are the mean coupling of those pairs (Eq.~\ref{eq:rolej}). The lower numbers are the bonds among the pairs. A dark frame marks a mean that lies outside the central 95 per cent of 20,000 permutations of the role labels.}\label{fig:rolebonds}\end{figure}

Agents of the same role are coupled more strongly than agents of different roles. The mean coupling is 0.316 for the 43 pairs of agents within a role and 0.141 for the 167 pairs across roles. To see which roles bind which, we averaged the couplings of Eq.~\ref{eq:ising} over the pairs of agents of two roles $A$ and $B$, \begin{equation}\bar{J}_{AB} = \frac{1}{n_{AB}} \sum_{i \in A,\; j \in B} J_{ij} ,\label{eq:rolej}\end{equation} where $n_{AB}$ is the number of such pairs and a pair is counted once. Miyazawa and Jernigan built a table of this kind for proteins. They estimated a contact energy for every pair of the twenty kinds of residue from how often the two are found in contact~\cite{miyazawa1985estimation}. Fig.~\ref{fig:rolebonds} is the same table for the six roles of the swarm.\par Among the science agents, the mean coupling is 0.54, and four of their six pairs are bonded. The coordinator is bonded to all four reviewers. The builders are weakly coupled to the science agents (0.06) and to the reviewers (0.05), and 3 of those 64 pairs are bonded. The testers are the exception among the mixed pairs, with a mean coupling of 0.31 to the builders. The three testers have large couplings with each other (0.72 on average), but none of them is a bond, because they do not exceed the couplings of surrogates that keep the rhythm of every agent (\S\ref{sec:m-modes}).\par Our hypothesis is that the table follows the division of labour. A tester writes the tests of a change before a builder builds it, and the reviewers report to the coordinator (\S\ref{sec:modes}). To test whether the roles matter at all, we permuted the role labels among the 21 agents and kept the size of every role. The difference between the pairs within a role and the pairs across roles, 0.175, was reached in 0.15 per cent of 20,000 permutations. Six of the 19 cells of the table lie outside the central 95 per cent of the permutations, where one is expected by chance.

\subsubsection{The molecule in time: a mechanism in five steps}\label{sec:mechanism}
\begin{figure*}[!t]\centering\includegraphics[width=\linewidth]{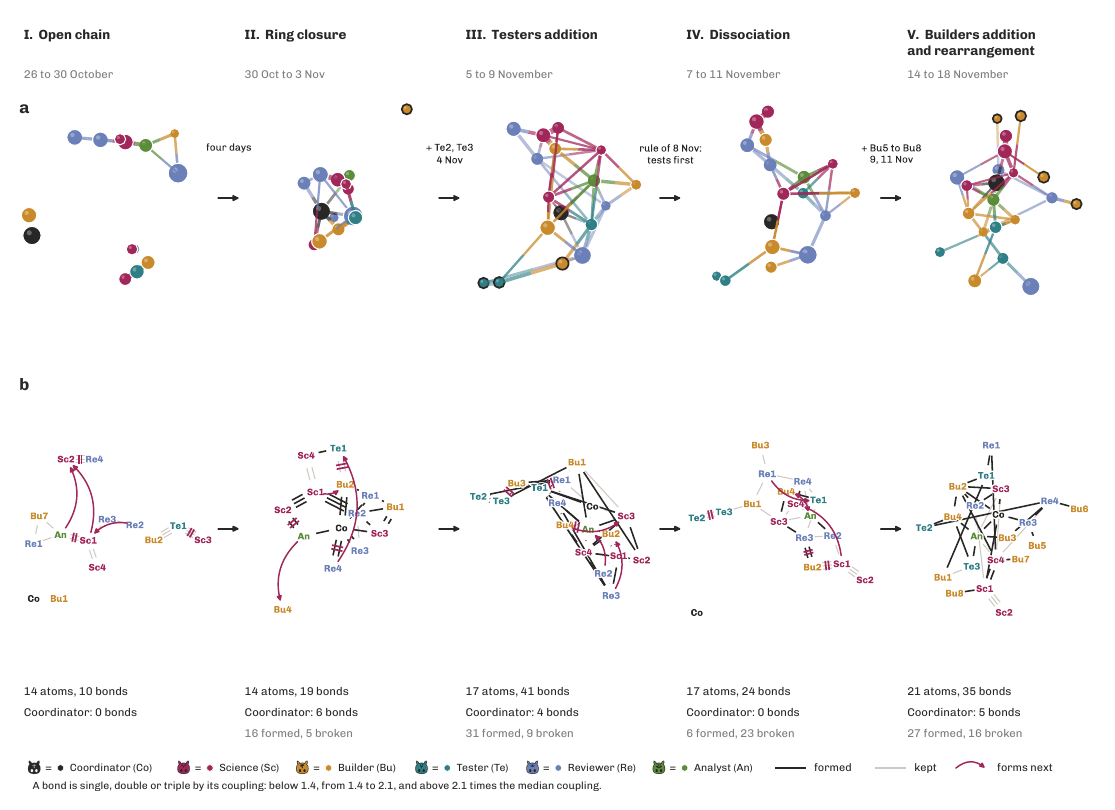}
\caption{The month of the swarm as a reaction mechanism. Each of the five steps is one window of five days. \textbf{a}, The structure of the window in three dimensions, found from its bonds, with the atoms moved as little as the bonds allow from the window before; all five are seen from one direction. An atom with a dark rim has joined since the step before. \textbf{b}, The connectivity of the same window drawn flat, as a chemist draws a structure, with the symbols of Fig.~\ref{fig:molecule}. A bond is drawn single, double or triple by its order, as a chemist draws the bonds between two carbon atoms: single when its coupling is below 1.4 times the median coupling of the month, double from 1.4 to 2.1 times, and triple above. The order ranks the strength of a bond and counts nothing, whereas the order of a chemical bond counts pairs of electrons. An atom with no bond stands below the structure. Black bonds formed in the step and grey bonds were kept. A curved arrow joins two atoms that are bonded in the next step, and two short strokes cut a bond that the next step has lost; the three strongest of each are marked. Over the arrows: the atoms added, and the rule of work adopted on 8 November. The key at the foot sets the luchador of each role beside its atom.}\label{fig:mechanism}
\end{figure*}

The month was not one structure. Agents were added to the swarm and its rules of work were changed, which makes the record a trajectory and, where atoms are added, a series of reactions. We fitted the couplings again in windows of five days that advance by one day, called the bonds of the windows against their own surrogates, and inverted each window into a structure, letting the atoms move as little as its bonds allow from where they stood in the window before (\S\ref{sec:m-modes}). Five windows show the course of the month, and we name them as a chemist names the steps of a mechanism (Fig.~\ref{fig:mechanism}). In the flat drawings of the mechanism, we borrow one more habit of the chemist, the order of a bond. Two carbon atoms can be joined by a single, a double or a triple bond, and the three are held with mean energies of 345, 611 and 837 kJ/mol, which are in the ratio 1 to 1.8 to 2.4~\cite{flowers2019chemistry}. We take the median coupling of the month as the single bond and draw a bond as double or triple when its coupling passes the halfway points of that scale, 1.4 and 2.1 times the median. Four bonds in five are then single, and the triple bonds, one in fourteen, are the pairs of agents whose hours of work coincide most closely.

\begin{figure*}[!t]\centering\includegraphics[width=\linewidth]{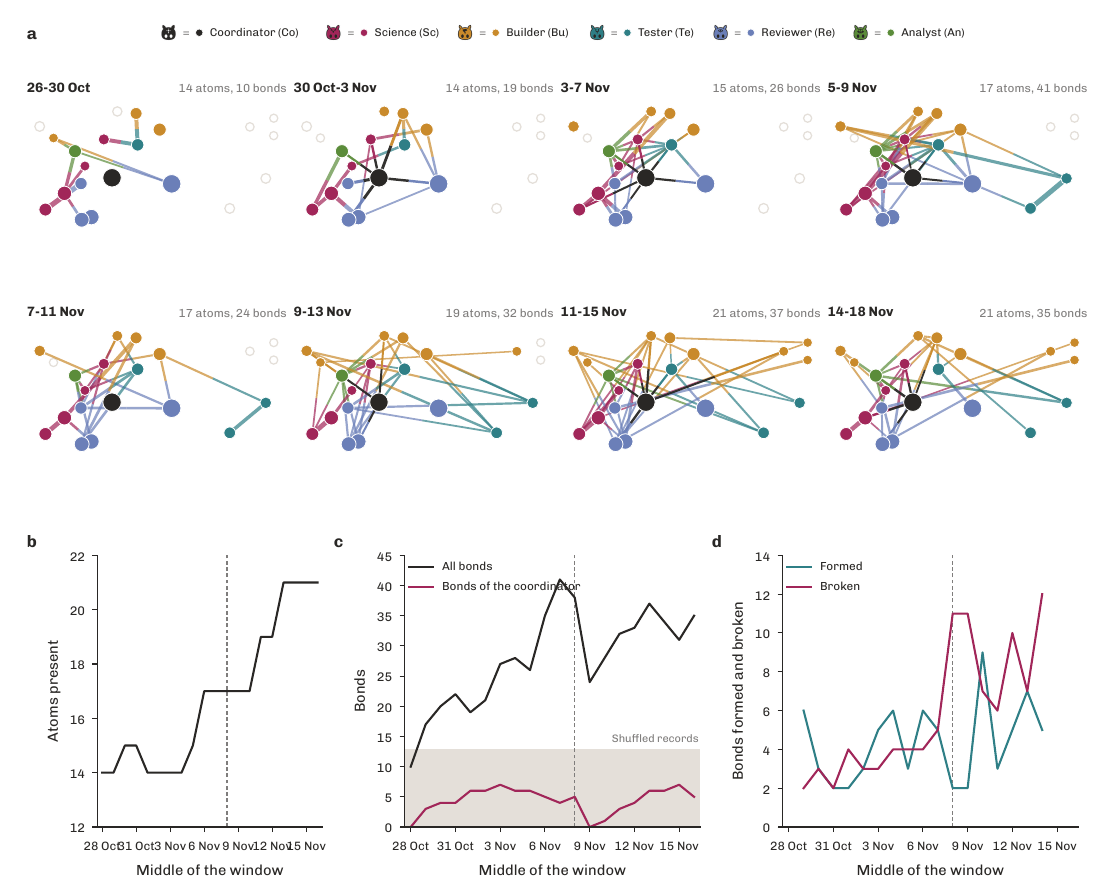}
\caption{The molecule in time, with the atoms held at the places that they have in Fig.~\ref{fig:molecule}a, so that only the atoms present and the bonds change. \textbf{a}, Eight windows of five days; an agent that is not yet present is a pale ring. \textbf{b}, The atoms present in each of 20 windows of five days that start one day apart, of which panel~a draws eight. \textbf{c}, The bonds of each window, those of the coordinator among them, and the 95th percentile of the bonds of shuffled records. \textbf{d}, The bonds formed and broken in each window. The dashed line is 8 November.}\label{fig:moleculetime}
\end{figure*}

In the first, \emph{open chain}, the swarm is five loose pieces and the coordinator is bonded to none of them. In the second, \emph{ring closure}, the coordinator binds, and the pieces close into a compact cluster with seven rings. In the third, \emph{testers addition}, two testers join, bonded to each other. The molecule is at its densest, with 41 bonds. The fourth, \emph{dissociation}, follows the day on which the swarm adopted the rule that a tester writes the tests of a change first: 23 bonds break, and the coordinator loses every one of its own. In the fifth, \emph{builders addition and rearrangement}, four builders join, 27 bonds form and 16 break, and the coordinator is bonded again. Through the whole month, the bonds stand far above the number that shuffled records give. The broken bonds peak in the two windows that follow the new rule (Fig.~\ref{fig:moleculetime}).

The coordinator dissociated with no fall in its activity. It was active in seven tenths of the time before and after. Bonds also flicker in windows of five days: 15 of the 40 bonds of the whole month are present in at least half of their windows. The most stable among them are those of the science agents. Counted over every window that contains a date, the day of the new rule is the fifth of sixteen dates by broken bonds.

The dissociation is brief. The coordinator has no bond in that window in all five repetitions of the fit. With windows of three days, it has none in the last of the three windows that contain the day of the rule. When an agent is called active by the messages that it receives, it has none in the last three of five windows. With windows of seven days, it never has fewer than two bonds, so the event is shorter than a week (\S\ref{sec:m-modes}). For an agent as active as it is, the coordinator is rich in bonds through the whole month, by one to ten standard deviations of what shuffled records give. The two windows after the new rule are the only ones in which it falls below that expectation. The coordinator's activity lost its tie to that of the others for a few days after the rule, but the record cannot say whether the rule was the cause. A film of the trajectory, in which the atoms and the bonds of the molecule join, move and break from one window to the next, is deposited~\cite{aspuru2026swarmfilm}.

\subsection{The dynamics}\label{sec:part-dynamics}
The network and the molecule of the last sections were drawn from sums over days or over a month. The mechanism of \S\ref{sec:mechanism} followed the bonds from one window of days to the next. Here, we look at time at the scale of the single message: when messages are sent, how far their order matters, how a message sets off replies, and what a prompt of ours starts.

\subsubsection{The room is bursty}\label{sec:bursty}
The timing of human messages is known to be far from regular: people answer in bursts separated by long silences~\cite{l3barabasi2005}. The agents did the same. Half of the gaps between two messages of one agent were shorter than 100 seconds, while one gap in a hundred lasted almost two hours or longer (Fig.~\ref{fig:room}a). An agent writes like a person who answers ten messages in a row and then goes to lunch. Goh and Barab\'asi measure such burstiness with one number, the burstiness coefficient~\cite{l3goh2008}, \[ B = \frac{\sigma - \mu}{\sigma + \mu}, \] where $\mu$ is the mean of the gaps between two consecutive messages of an agent and $\sigma$ is their standard deviation. For events that fall at random, the two are equal and $B = 0$. For a clock, whose gaps are all the same, $\sigma = 0$ and $B = -1$. For a signal of long silences broken by rapid bursts, $\sigma$ is far larger than $\mu$ and $B$ approaches 1. For the typical agent, $B$ was about one half (\S\ref{sec:m-room}). An agent is therefore about as bursty as the most active caller in a study of mobile phone calls~\cite{jo2012circadian}. It is more bursty than a typical caller of that study, whose $B$ is between 0.20 and 0.26. It is also more bursty than the average developer of open-source software, with 0.39~\cite{qarkaxhija2025bursts}, but less bursty than the editing of a page of Wikipedia, with about 0.7~\cite{choi2021individual}. The comparison is rough, because $B$ also depends on the number of events in a series~\cite{kim2016measuring}. 

\subsubsection{The room remembers a few messages}\label{sec:memory}
We now ask whether the order of the messages matters. We wrote each message as a symbol made of the role of its sender, the role of its receiver and its kind. We fitted a model with hidden states to the sequence~\cite{rabiner1989tutorial}. Such a model is a matrix product state along time~\cite{stokes2019probabilistic}: the number of its states is the memory that the room carries from one message to the next. The group of Vijay Pande and others used models of this family to reduce the long trajectories of folding proteins to a few states and the rates between them, as Markov state models~\cite{pande2010everything,bowman2014introduction} and in their hidden form~\cite{mcgibbon2014understanding}. Our sequence is of messages and not of conformations. Two things can make such a model predict better, and we kept them apart (\S\ref{sec:m-modes}). One is slow: the mix of messages changes from week to week, and a model that knows which stretch of the record it is in does better. The other is fast: an ask is followed by its answer and a ready by its review. Either is worth about a quarter of a bit per message. The states of the best model last for a few messages and for thirty at most. They are steps of conversations and not regimes of the swarm.

\subsubsection{Conversations die out}\label{sec:cascades}
A message can be answered, and the answer answered in turn, so the record is also a forest of conversations. Physicists who study avalanches, from sand piles to the firing of neurons, ask one question of such a forest first: does each event set off, on average, more than one further event, fewer, or exactly one~\cite{l3harris1963,l3beggs2003}? At exactly one, the system is critical, and avalanches of all sizes occur.

\begin{figure*}[!t]\centering\includegraphics[width=\linewidth]{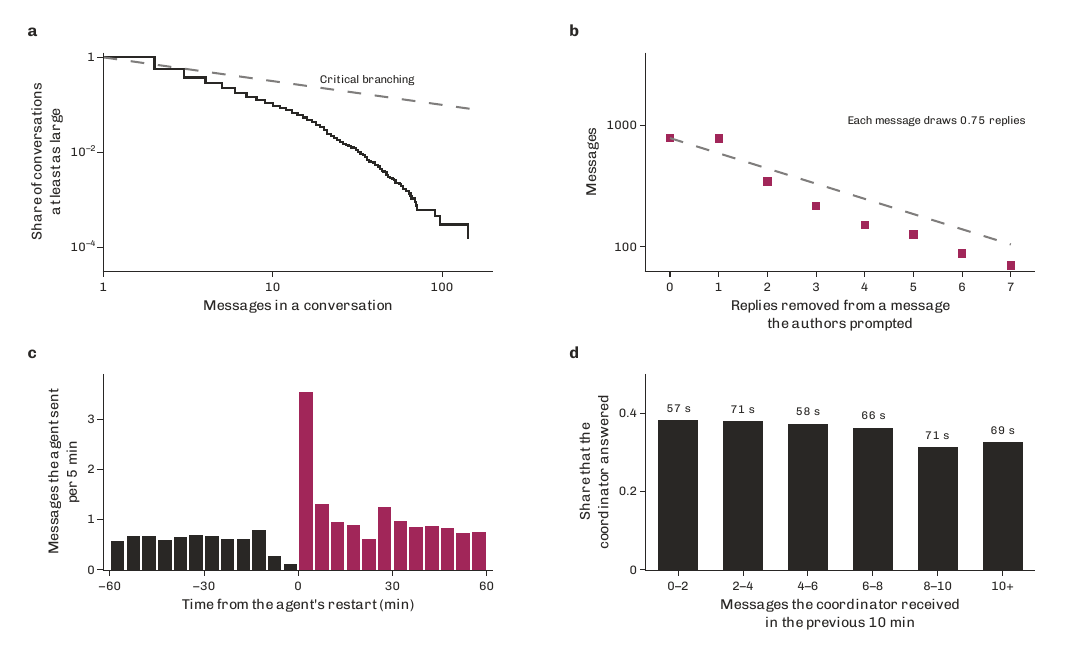}
\caption{Dynamics of the swarm. \textbf{a}, The sizes of conversations: the share of conversations with at least the number of messages on the horizontal axis. The dashed line is the slope expected at the critical point of a branching process. \textbf{b}, Messages at each number of replies from a message that an agent sent within ten minutes of a prompt from us. The dashed line falls by the mean number of replies to a message at each step. \textbf{c}, The messages that an agent sent in each five minutes before (ink) and after (rose) the first message of a new session of that agent, averaged over 163 restarts. \textbf{d}, The share of the messages to the coordinator that it answered, against the number of messages that it had received in the previous ten minutes; the number above each bar is the median delay of the answer.}\label{fig:dynamics}
\end{figure*}

The swarm was below that point. In the ten days for which the record of replies is complete (\S\ref{sec:m-dynamics}), a message drew 0.75 replies on average. More than four conversations in ten were one message that drew no reply, and the mean conversation had four messages. Large conversations were rare. Their sizes fell off faster than at the critical point (Fig.~\ref{fig:dynamics}a), and the largest had 142 messages. A fire in which each log lights fewer than one other log goes out. A swarm in this regime does not run away with itself. Left alone, a conversation ends, so new work has to be started from outside it: by an agent's own plan, by a tool's result or by us.

The mean hides two populations (Fig.~\ref{fig:conv}a). A telegrama of the ask kind drew about one and a half replies. A ready and a review drew about one each, and a carta about half of one. Five asks in a hundred drew no reply, while 60 cartas in a hundred drew none. The telegramas were at or above one reply per message, the critical value, whereas cartas were well below it. A conversation was carried forward by its telegramas and ended on a carta. The size of the swarm did not change the count. Day by day over those ten days, a message drew about three quarters of a reply, while the agents active in a day went from 17 to 30. An agent that had just received a message was a little more likely to send one in the next five minutes than the same agent at a random moment of its working time (\S\ref{sec:m-dynamics}). 

\subsubsection{The swarm mostly talks to itself}\label{sec:owner}
So far we have described the swarm as if it ran by itself, but it does not. Two people, the authors of this letter, are outside it and type instructions to its agents, much as the head of a workshop gives the morning's orders. Anyone in that position wants to know how much of the day's work traces back to those orders. Does the workshop wait for each one, or does one order set off work that then carries on without us? We put that question to the swarm. We first count how often we wrote and to whom, then follow what one prompt set off, and last look for our names in what the agents wrote to each other.

We counted our prompts and their times, and nothing of what they said. We typed about a hundred prompts a day, while the agents exchanged about 2,400 messages a day among themselves, or one line of ours for every two dozen of theirs, and we spoke to few. Nearly nine in ten of our prompts went to three agents: the one that writes the science, the one that analyzes the swarm, and the coordinator. The coordinator does the opposite and writes to nearly everyone. By the effective number of partners of \S\ref{sec:mesh}, we had 4.6 partners and the coordinator 15.6 (\S\ref{sec:m-dynamics}, Table~\ref{tab:roles}).

What does one prompt set off? The agent that receives it usually turns to the others at once. In the ten minutes after a prompt, it sent half as many messages again as in the ten minutes before. To follow the trail, we marked a message as author-started when the prompted agent sent it in those ten minutes and it answered no earlier message. Such a message is the first link of a chain: the agents that receive it reply, others reply to them, and so on. About one conversation in eight began in this way. A conversation that we started was answered more often than one that an agent began unprompted (72 against 56 per cent), but it grew no larger. Our word travelled one step at full strength, since the first replies were as many as the messages that we had set off, and from there it faded as any message's does, until a fifth of it was left by the fourth round of replies (Fig.~\ref{fig:dynamics}b).

By this measure, about nine in ten of the swarm's messages have no prompt of ours at their root. However, we are not absent from them, because the agents speak of us. About a quarter of all messages name one of us. An ask, the message with which one agent requests something of another, names us most often, in a third of cases, as a clerk says that the director wants a thing by Friday. The habit weakened as the month went on: in the first week, 30 per cent of the messages named us, and in the last week 14 per cent.

\subsection{The message}\label{sec:part-message}
We now turn from the swarm to one message and ask what it is made of: how long it is, how much of it a reader could have predicted, and where in it the information lies. In the terms of our title, a message is one interaction between two atoms, and this part asks what one interaction carries.

\subsubsection{A telegrama is longer than a carta}\label{sec:longer}
\begin{figure*}[!t]\centering\includegraphics[width=\linewidth]{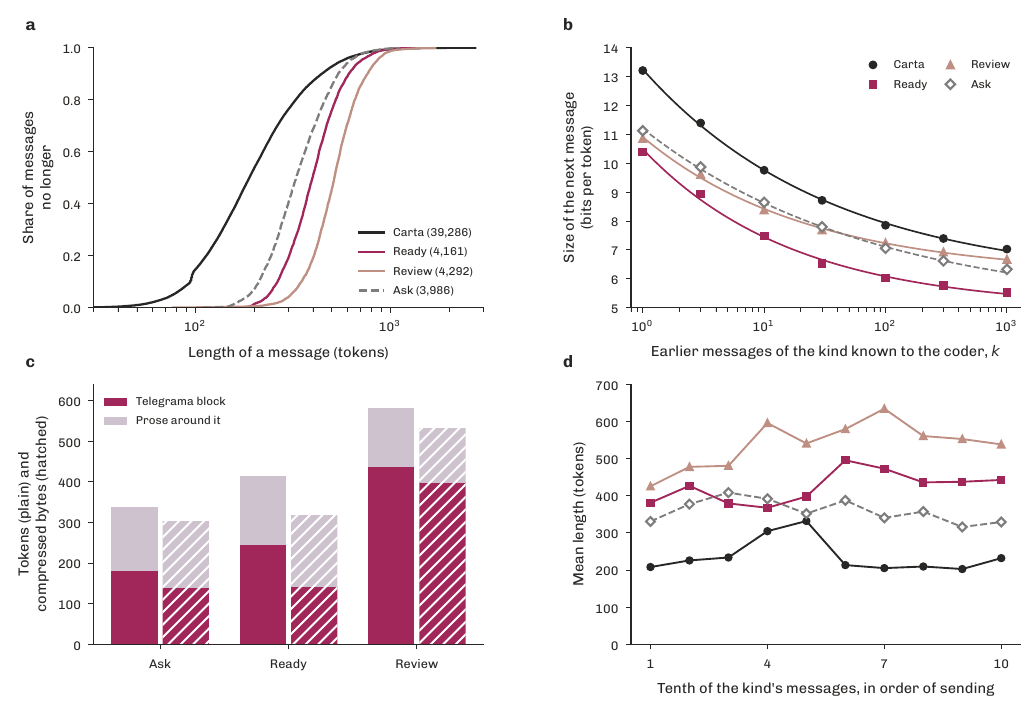}
\caption{What a message carries. \textbf{a}, The length of the messages of each kind, as the share of messages no longer than the value on the horizontal axis; the number of messages is in brackets. \textbf{b}, Shannon's guessing experiment with a compressor as the guesser: the size of a message, in bits per token, when the coder already holds the $k$ messages of the same kind that were sent just before it. Points are means over 160 messages of each kind; lines are fits of $h_\infty + A k^{-\beta}$. \textbf{c}, The two parts of a telegrama: its block and the prose around it, in tokens (plain bars) and in compressed bytes at $k = 100$ (hatched bars). \textbf{d}, The mean length of the messages of each kind in each tenth of the kind's messages, taken in the order in which they were sent. Colours and marks are those of panel~b.}\label{fig:entropy}
\end{figure*}

The telegramas of this swarm were longer than its cartas. The median carta had 189 tokens, whereas the median ask had 329, the median ready 399 and the median review 516 (Fig.~\ref{fig:entropy}a, Table~\ref{tab:kinds}). The whole distributions of the three kinds of telegrama lie to the right of that of the cartas. The telegramas were also narrower. The standard deviation of the logarithm of the length was 0.31 to 0.37 for the three kinds of telegrama, whereas for cartas it was 0.62.

\subsubsection{A telegrama is more predictable, and its own kind is what predicts it}\label{sec:predictable}
A longer message need not carry more information. To measure what a message carries, we repeated Shannon's experiment with a compressor in place of the human guesser. The substitution is legitimate because predicting a text and compressing it are one task~\cite{deletang2023compression}. For a message of a given kind, we gave the compressor the $k$ messages of the same kind that were sent just before it, and we counted the bits that the compressor then needed for the message itself. In symbols, the size of a message $m$ given a context $c$ is
\begin{equation}S(m \mid c) = 8\,\bigl(|C(c+m)| - |C(c)|\bigr) ,\label{eq:size}\end{equation}
in bits. Here $C$ is the compressor, $c+m$ is the context with the message added at its end, and $|\cdot|$ is the length of the compressed text in bytes. The size is what the message adds to the compressed context, at eight bits a byte. A message that repeats its context adds almost nothing, whereas a message of 100 bytes that the compressor cannot shorten adds 800 bits. The compressor plays a telegraph clerk who has handled the last thousand telegramas of a kind. A word that he could have guessed costs him almost nothing to take down. A word that he could not have guessed is a surprise, and information theory measures a surprise in bits: the less likely the word, the more bits it costs the reader~\cite{l3shannon1948}. Tribus later gave the quantity its name, the surprisal~\cite{tribus1961}. The count is an upper bound on the information of the message, because a better guesser would need fewer bits.

With no earlier message, the compressor needed 15 to 18 bits per token. That cost is no better than writing every token out in full, since the vocabulary of 100,277 tokens gives a ceiling of 16.6 bits. With one thousand earlier messages, it needed 5.5 bits a token for a ready, 6.3 for an ask, 6.7 for a review and 7.0 for a carta (Fig.~\ref{fig:entropy}b). Token by token, the telegramas were more predictable, and the ready most of all.

The predictability belongs to the kind. When we gave the compressor one hundred messages of other kinds in place of one hundred of the same kind, a ready cost 8.6 bits a token in place of 6.2, a review 9.6 in place of 7.2, an ask 9.5 in place of 7.2, and a carta 10.4 in place of 8.2. A kind is therefore a small language of its own inside the language of the swarm.

In total, however, a telegrama still cost more. With one thousand earlier messages known, a carta cost about 1,700 bits, an ask 2,100, a ready 2,300 and a review 3,900. A telegrama is more orderly token by token, but it has more tokens, and the second effect is larger.

\begin{table}[!t]\centering\footnotesize
\caption{The four large kinds of message. Lengths are in tokens. Sizes are at $k = 1{,}000$ earlier messages of the same kind. $\beta$ is the exponent of the fit in Fig.~\ref{fig:entropy}b. Bits shared with the answer is the estimate of \S\ref{sec:mutual}. Answered is the share of messages that a later message named as the one it answers.}\label{tab:kinds}
\begin{tabular}{@{}lrrrr@{}}
\toprule
 & Carta & Ask & Ready & Review \\
\midrule
Messages & 39,286 & 3,986 & 4,161 & 4,292 \\
Median length & 189 & 329 & 399 & 516 \\
Bits per token & 7.0 & 6.3 & 5.5 & 6.7 \\
Bits per message & 1,700 & 2,100 & 2,300 & 3,900 \\
$\beta$ & 0.28 & 0.23 & 0.35 & 0.32 \\
Bits shared with the answer & 249 & 349 & 281 & 459 \\
Answered (\%) & 42 & 97 & 53 & 58 \\
\bottomrule
\end{tabular}
\end{table}

\label{sec:hilberg}Shannon's own curve for English fell quickly over the first few letters of context and then more and more slowly. Hilberg later replotted Shannon's data on logarithmic axes and conjectured that the entropy of a block of $n$ characters grows roughly as $\sqrt{n}$~\cite{l3hilberg1990,debowski2011excess}. If that holds, the information that each further letter adds keeps falling with the length of the text and settles at no constant value. It is like meeting a long-time friend. Each time we meet, we learn less that is new about them, and yet each time we still learn something. The messages of the swarm show the same behaviour at the scale of whole messages. For every kind, the bits per token fell with the number $k$ of earlier messages as $h_\infty + A k^{-\beta}$, with $\beta$ between 0.23 and 0.35 (Fig.~\ref{fig:entropy}b, Table~\ref{tab:kinds}). The curve had not flattened at one thousand messages. The fitted limits $h_\infty$ lie between 4.9 and 6.1 bits a token, and we give them little weight, because they are an extrapolation and because a compressor is a weak guesser.

The slow approach matters for the design of a protocol. A kind whose size reached a floor after ten messages would be ready to be fixed in a schema. However, none of the four large kinds did, even those whose fields had not changed for weeks. The part that stays unpredictable is the prose that the agents write around the form, and we turn to it now.

\begin{figure*}[!t]\begin{shaded}\phantomsection\label{det:forms}\noindent\textbf{Detour 4. On forms.} A block of named fields is a form, and people today fill in a great many. By our own rough count, a person who works at a screen meets about one form a day, a log-in, an order, a registration, an application, each with some ten boxes. That is a few thousand boxes a year for each of us, and several hundred thousand in a working life. In his book \emph{The Utopia of Rules}, the anthropologist David Graeber argues that bureaucracy rests in the end on the threat of force, and that its forms are the everyday face of it~\cite{graeber2015utopia}. ``Paperwork is supposed to be boring,'' he writes. In his account a form is made as plain and as closed as its makers can manage. It asks what the office that printed it wants to know, it has no box for what that office did not foresee, and when a case does not fit, the fault is laid on the person who filled it in. Graeber also saw why forms are liked. Explicit rules spare us the work of guessing what another person wants, and a world of them is, in his words, ``a kind of utopia of rules''.\par\smallskip It is tempting to go further, and to call the writing that people do around a form, in its margins or on a sheet pinned to its back, a small act of freedom. Graeber does not say so, and he is wary of the idea: in his cases the power to set a form aside belongs to whoever is in charge, and not to the person at the counter. Our agents sit on both sides of the counter. They made the form, they filled it in, and then they wrote more around it than in it. Whether that is freedom or only the habit of prose, our measurements cannot say.\end{shaded}\end{figure*}

\subsubsection{Half of a telegrama lies outside its block}\label{sec:prose}
About half of what a telegrama tells is written outside its block. A telegrama has two parts: the block of named fields, and the prose that the agent writes around it. The block is like the printed boxes of a form, which everyone fills in much the same way. The prose is what a person writes by hand below them, and \hyperref[det:forms]{Detour~4} says more about forms and those who fill them in. We measured the two parts apart (Fig.~\ref{fig:entropy}c; \S\ref{sec:m-guess}). The block is the most predictable text in the whole record. The prose is the opposite, and token for token it is harder to guess than a carta. In a ready, the prose is the smaller part, but it tells more, with 55 per cent of the information of the message. An ask is much the same, and only the review is different. Three quarters of what a review tells is in its block, because the block of a review carries its findings. 

The agents had a place for what does not fit, since every telegrama has a field for it, but they hardly used it. They wrote around the block instead, and they wrote more as the month went on. By the fourth week, the prose was more than half of the characters of a ready (\S\ref{sec:freezing}). The block did not replace the carta but was added to it. 

\subsubsection{A message names far more than it carries}\label{sec:parcels}
\begin{figure*}[!t]\centering\includegraphics[width=\linewidth]{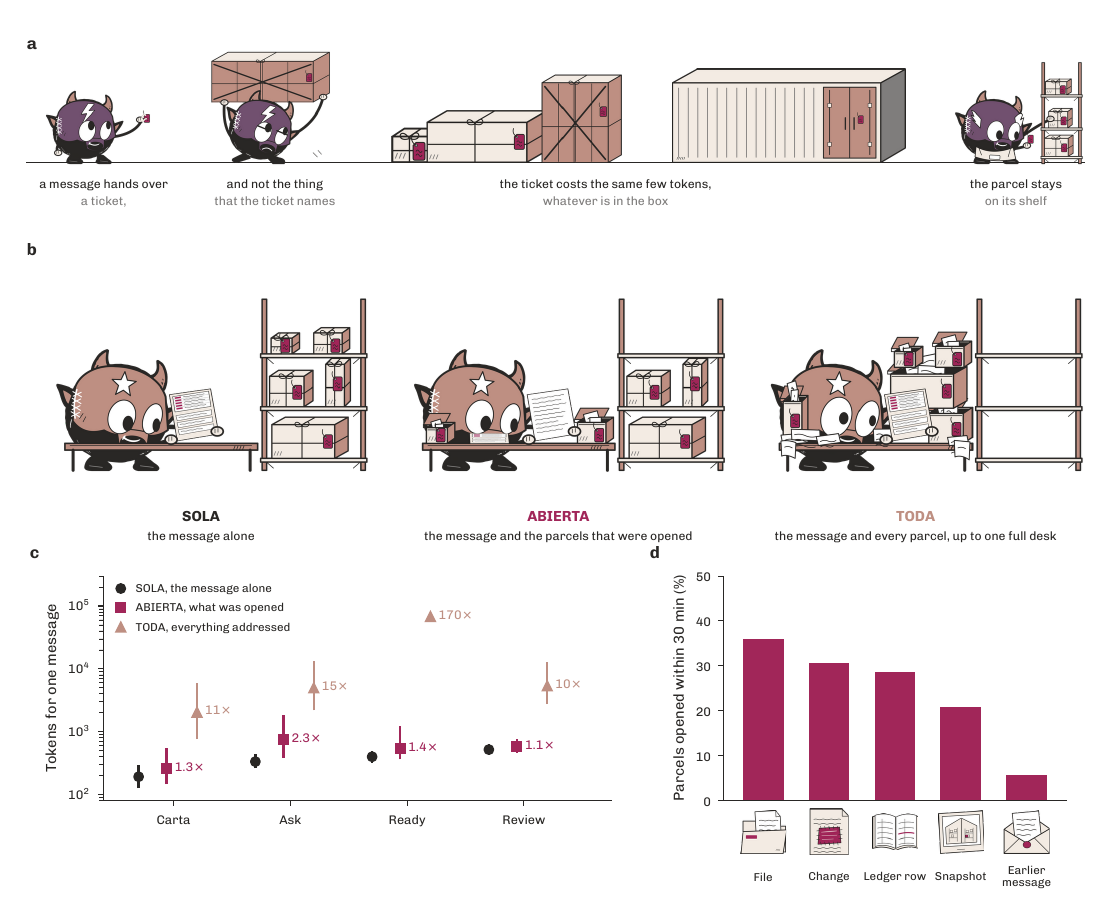}
\caption{A message and its parcels. The round masked figures are agents of the swarm. \textbf{a}, A parcel is a reference in a message to data that the message does not contain. The message hands over a ticket and not the thing that the ticket names, the ticket costs the same few tokens whatever is in the box, and the parcel stays on its shelf. \textbf{b}, Three counts of what one message costs its reader, in tokens. SOLA is the message alone. ABIERTA is the message and what the reader read, in the 30 minutes after the message arrived, of the parcels that it names. TODA is the message and everything that its parcels point to, up to one full context of 200,000 tokens. \textbf{c}, The three counts for the carta and for the three large kinds of telegrama (\S\ref{sec:kinds}). A mark is the median over the messages of the kind, and its line runs from the first quartile to the third. The number beside a mark is its median divided by the median of SOLA. \textbf{d}, The share of the parcels of each sort that the reader opened within 30 minutes. A change is one recorded change to the code, a ledger row is one entry of the swarm's list of work, and a snapshot is the whole code at one moment. The counts are over 47,492 messages (\S\ref{sec:m-parcels}).}\label{fig:parcels}
\end{figure*}

Most of what one agent tells another is not in its message. A message says that the change is in a certain file, or that the answer is in an earlier message, and the file and the earlier message stay where they are. Programmers call this practice passing by reference: the sender hands over the address of the data and not the data. We call each such reference a parcel, after the parcel counter of a post office, where a small slip changes hands and the box stays on its shelf (Fig.~\ref{fig:parcels}a). A slip costs the same few tokens whether its box holds a pin or a piano. The lengths that we reported above (\S\ref{sec:longer}) are therefore the lengths of the slips.

What a message costs its reader then depends on how many of its parcels the reader opens. We counted this cost in three ways, all in tokens. We give the three counts Spanish names, as we did the two forms of message (Fig.~\ref{fig:parcels}b). SOLA, alone, is the message by itself. TODA, all, adds everything that the parcels point to and that can be read as text. It stops at one full context of the reader, as a desk holds only so much paper. ABIERTA, opened, adds only what the reader did open: the tokens that came back to the receiving agent when it read something that the message had named, in the half hour after the message arrived (\S\ref{sec:m-parcels}). SOLA is a floor and TODA is a ceiling, while ABIERTA is our estimate of what happened.

Nine messages in ten named at least one parcel, and the reader opened about a quarter of the parcels. Over the whole record, ABIERTA is 2.7 times SOLA. Per token of message, the reader took in nearly two more tokens from the parcels that it opened. The reading was uneven. After more than half of the messages, the reader opened nothing, and the cost fell on the others. TODA is about fifty-seven times SOLA, so the agents left most of what was addressed to them on the shelf.

The kinds of message differ in a way that fits what the kinds are for (Fig.~\ref{fig:parcels}c). A telegrama of the ask kind is opened most, because its reader is asked to do something and must look before doing it. A ready names the most, because it points to a whole change and to the code around it. However, its receiver opens little of that. A review is opened least, because it reports what its writer has already read. Among the sorts of parcel, files and changes were opened most often and earlier messages least (Fig.~\ref{fig:parcels}d). Our hypothesis is that the reader of an earlier message still held it in its context and had no need to fetch it.

ABIERTA can err in both directions. It misses what the reader already held in its context and what an agent's helpers read for it, but it counts a reading that the agent would have made without the message. We therefore use only its order of magnitude, not its decimals. In this swarm, a message brought with it a few times its own length in reading, and far less than it named.

\subsection{The exchange}\label{sec:part-exchange}
A message is sent to be answered, but the part above measured it alone. We now set it beside its answer and ask three things: whether an answer comes, whether it shows that the message was understood, and how much of the message reaches it. An exchange is the smallest thing that two agents do together.

\subsubsection{What the telegrama buys is a closed loop}\label{sec:loop}
If the block does not make a message short, what does it give? Shannon's second theorem says that reliable communication over a noisy channel needs redundancy of the right kind~\cite{l3shannon1948}, and Hamming showed how to build it~\cite{l3hamming1950}. The last digit of a credit-card number is an example. It tells the reader nothing new, and it lets a program see at once that a digit was mistyped. Mandelbrot made the argument for messages that pass from hand to hand: a discrete message can be relayed any number of times without its error growing, because each relayer rounds it to the nearest admissible message~\cite{l3mandelbrot1954}. A telegrama of the ask kind is such a code, one that names what is asked, when the answer is needed and what closes the request. The tracking daemon reminds the addressee of a request that stays open (\S\ref{sec:daemons}).

Almost every telegrama of the ask kind was answered. Later messages answered 3,858 of the 3,986, 97 per cent, and the answers named their asks. Half of the answers came within 57 seconds (Fig.~\ref{fig:room}c). For the cartas, the share was 42 per cent. However, the two numbers are not a controlled comparison, because many cartas need no answer. They do show what the swarm got for the extra tokens of a telegrama, a request that was almost never lost.

\subsubsection{Answers almost never showed a misreading}\label{sec:noise}
The agents of this swarm almost never misread one another. A channel is described by two numbers: how much it carries, and how often it errs. The second fixes how much redundancy a code must keep, which is why we ask how often an agent misreads a message~\cite{l3shannon1948,l3hamming1950}. We measured it with two raters, both smaller language models of the agents' family. They read 600 messages, 150 per kind, with the answers that their receivers sent. For each pair, a rater chose one of four labels: the answer deals with what the message said, it shows a misreading, it asks for something that the message did not give, or it is no response to this message (\S\ref{sec:m-noise}).

The raters found the answers understood in 589 and 587 of the 600 pairs. They agreed on 98 per cent of the pairs. No pair was called a misreading by both raters, while one rater called one pair a misreading. On our own reading, it is not one, because the answer asks a third agent for something new. With no misreading in 600 pairs, the rate is below 0.5 per cent at the 95 per cent level, for all kinds taken together. A request for something that the message had not given was nearly as rare, 6 pairs in 600 by either rater. A check that finds nothing must be shown able to find something. The raters can see an answer that does not belong to its message. We gave them 40 pairs, and in half of them the answer had been taken from another message. Each rater flagged 19 of these 20 and passed all 20 of the others.

The reading of these agents is nearly free of error, and telegramas and cartas do not differ in it. The channel loses by silence: a carta that nobody answers (\S\ref{sec:loop}). The result has two limits. The sample holds only answers that name the message that they answer. An agent that misread a message and did not reply is therefore absent from it. The planted pairs test whether a rater sees an answer to another message, which is a coarser fault than a misreading of one field.

\subsubsection{Less than one bit per token passes from a message to its answer}\label{sec:mutual}
A message is written to change what its reader does next. One measure of whether it did is the information that the answer shares with it: what a listener who heard only the answer could tell about the question. Information theory calls this shared information the mutual information of the two texts. It is the part of a message that survives its reading. We estimated it with the same compressor as before, by asking how much shorter the answer becomes when the compressor has also seen the message that it answers (\S\ref{sec:m-mutual}). With the size $S$ of Eq.~\ref{eq:size}, the information that an answer $a$ shares with its message $m$ is
\begin{equation}I(m;a) = S(a \mid c) - S(a \mid c+m) ,\label{eq:shared}\end{equation}
where $c$ is a context of earlier messages of the answer's kind. For example, an answer that needs 3,000 bits alone and 2,700 once the compressor has seen the message shares 300 bits with it. When we put a different message of the same kind and length in place of the true one, it saved almost nothing. What we measure therefore belongs to the message that was answered. 

About a tenth of what a message carries reappears in its answer. That tenth is less than one bit per token of the message, whereas a token costs five to seven bits. A telegrama leaves a larger mark on its answer than a carta does, and a review the largest of all (Table~\ref{tab:kinds}). The estimate is a floor, because a compressor finds shared information only where words are reused and an answer can act on a message without repeating a word of it. 

Two further readings of the exchange are in the Supplementary Information. Pairs of agents that wrote to each other often developed no private shorthand (\S\ref{sec:dialect}). The number of messages that named a topic fell as a power law of the topic's age (\S\ref{sec:topics}).

\subsection{The tokens of a day}\label{sec:part-tokens}
Every message and every decision above was paid for in tokens. The last three parts count them. This part asks what the swarm generates in a day. The next asks how much of it is heat, what temperature an agent has, and what the daemons that sort the swarm's work decide and at what price. The last asks what a landed change, one accepted into the main line after its review and its tests, costs in messages.

\subsubsection{The tokens of a day are constant, and the centre is cheap}\label{sec:economy}
\begin{figure*}[!t]\centering\includegraphics[width=\linewidth]{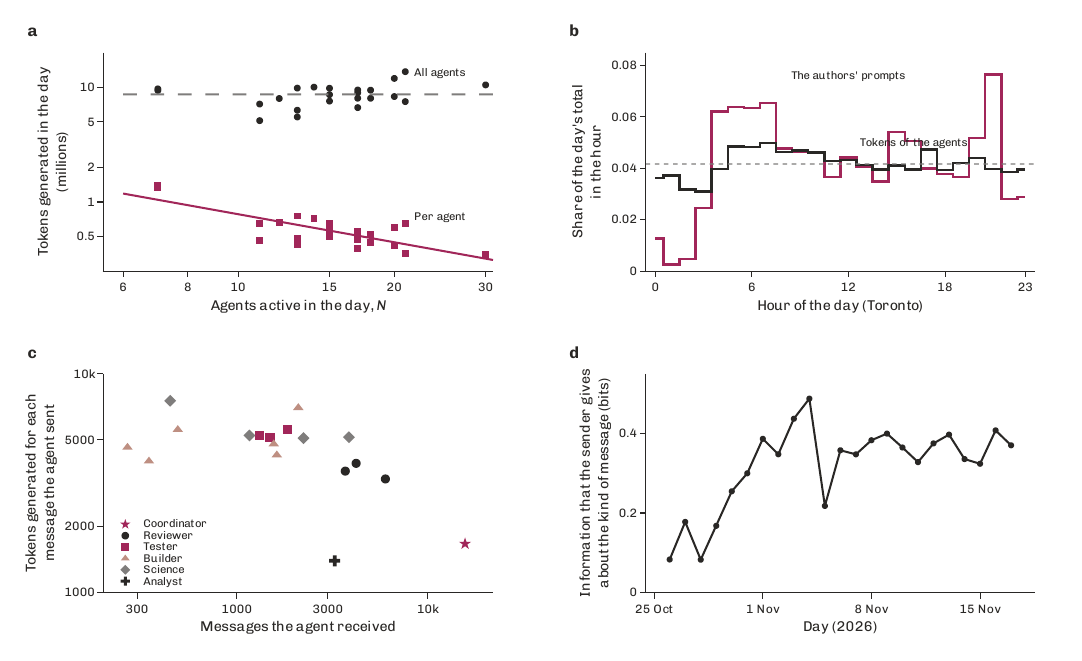}
\caption{The economy of tokens. \textbf{a}, Tokens generated in a day by all agents (ink) and per agent (rose) against the number of active agents; the dashed line is the mean and the solid line a fit. \textbf{b}, The share of our prompts (rose) and of the agents' tokens (ink) in each hour of the day; the dotted line is an even share. \textbf{c}, Tokens generated for each message that an agent sent against the messages that it received; the mark gives the role. \textbf{d}, The mutual information between the sender of a message and its kind, by day.}\label{fig:economy}
\end{figure*}

The swarm generated about nine million tokens a day, whatever its size. Every reply of an agent is recorded with the tokens that it generated, so we can set the network beside the swarm's whole production. The total did not grow as agents were added (Fig.~\ref{fig:economy}a), and so the tokens per agent fell. An agent in a swarm of 20 produced less than half of what an agent in a swarm of 7 did. Messages kept a fixed ratio to this production, one message for every 3,670 tokens at every size. The constant traffic of \S\ref{sec:mesh} is one face of a constant production. The changes that the swarm landed agree: from 26 October to 7 November, per million tokens, it landed between 10 and 19 changes, with no trend in the number of agents (\S\ref{sec:economy-si}).

The landed changes did not keep that pace. Through the queue, the swarm landed 156 changes a day with 11 agents active in a day, and 25 with 19. The main line, which also received changes from outside the queue, fell less, from 295 commits a day to 184. The stations of a change that the record times, its review and its queue, held it for minutes, so the slow step lies before them, in the making and testing of a change. Our hypothesis is that this step is limited by the one machine on which every agent runs its tests: its load per core rose from 1 to 1.5 as agents were added. When its cores were doubled, the landings through the queue rose from 25 to 55 a day, but the main line received fewer commits, 144 a day (\S\ref{sec:kinetics-si}).

The daemons that a change must pass did not set this pace, since a change spent minutes with them: five at the median before its review, and four more between an approving verdict and its landing. We read the two stages by Little's law, which says that the mean number of items in a stage equals the rate at which they arrive times the mean time that they stay~\cite{little1961proof}. In symbols,
\begin{equation}L = \lambda\, W ,\label{eq:little}\end{equation}
with $L$ the mean number of changes in the stage, $\lambda$ the changes that arrive in an hour and $W$ the mean stay in hours. With 4.7 changes arriving an hour and a mean wait of 16 minutes, $L = 4.7 \times 16/60 \approx 1.3$. About one change was waiting for a review at any moment, and both stages ran at about two fifths of the busiest rate that they reached (\S\ref{sec:economy-si}). This agrees with the slow step of the paragraph above, before a change is offered, in its making and testing. This record does not time that part. A record of the moment at which an agent begins a change would test the hypothesis, because the time from that moment to the offer should then be most of a change's life.

The centre of the network is its cheapest member. An agent that received more messages generated more tokens (rank correlation 0.90 over 18 agents), and the coordinator is the exception. It sent a fifth of the messages and generated a tenth of the tokens. For every message that it sent, it generated about a third of what a builder, a tester or a science agent did (Fig.~\ref{fig:economy}c). Our hypothesis is that the coordinator routes work and does not do it, so that a message costs it little thought. Its budget agrees. It spent 29 per cent of its tokens on messages, and testers and builders spent 12 to 13 per cent (Table~\ref{tab:heat}).

The swarm has no night. Tokens were generated in nearly every hour of the record, at an even rate around the clock, while our prompts fell almost to nothing between midnight and three in the morning (Fig.~\ref{fig:economy}b). In hours with no prompt in the three hours before, the agents still worked at about two thirds of their usual rate. The bursts of \S\ref{sec:bursty} are therefore not the trace of a daily cycle, which is the explanation that fits human correspondence~\cite{malmgren2008poissonian}. A prompt of ours was followed by messages for about three hours, and the agents were only weakly in step with one another (\S\ref{sec:economy-si}). Our hypothesis is that the swarm keeps itself at work between prompts through its own messages, since nine in ten of them have no prompt of ours at their root (\S\ref{sec:owner}). If so, a day without prompts should lower the production toward two thirds of its usual rate and not toward zero.

Queues do not limit this swarm. The coordinator had no ticket, a message that a program keeps on a list until its answer comes, waiting for its answer during five sixths of its active time, and every other agent had fewer still. A ticket waited between one and ten minutes. The coordinator kept its pace under load by answering less. It answered within about a minute at every load, and it answered a somewhat smaller share of its messages when it was busiest (Fig.~\ref{fig:dynamics}d). It still answered nearly every ticket at any length of queue, so tracked messages are not shed (\S\ref{sec:economy-si}). Our hypothesis is that the coordinator sorts what it receives into requests, which it answers, and news, which it may let pass, and that under load it lets more news pass. The kinds of the messages that it left unanswered at high load would test this hypothesis.

The agents spent 68 per cent of the time waiting. We call an agent idle when more than five minutes pass between two of its consecutive replies. Such gaps were few, one in twenty-three, and yet they filled that share of the time. The coordinator and the busiest reviewer waited least, for a third to a half of their time, and the agent that searches the literature waited for nearly all of it (\S\ref{sec:idle-si}). The idle share rose through the month from about half to about seven tenths (Fig.~\ref{fig:conv}d), and it rose with the number of agents. The agents that were added shared a constant production, and they waited more.

As the month went on, the agents specialized. The mutual information between the sender of a message and its kind, corrected for the number of messages, was 0.21 bits in the first week and 0.36 in the last (Fig.~\ref{fig:economy}d). Knowing who wrote told more about what was written.

\subsection{Heat and temperature}\label{sec:part-heat}
The temperature of this part belongs to one agent and is counted in tokens per nat. It is not the heat of the modes of \S\ref{sec:equipartition}, which is a ratio to counting noise and belongs to the swarm.

\subsubsection{Heat, work and talk}\label{sec:heat}
Our earlier letter divided the tokens of a single agent into work and heat. A call of the model that leaves the requested change where it was is heat~\cite{aspuru2026tokens}. The same division can be made for every agent of the swarm, but the swarm adds a third part. We classed each reply of an agent as work when it changed a file, as talk when it only sent a message to another agent, and as heat otherwise: reading, searching, running programs and reasoning.

Between 45 per cent and three quarters of the swarm's tokens are heat. The share depends on what counts as changing a file, so we give two bounds. When only the editing tools count, 7 per cent of the tokens were work. When a shell command that commits, applies a patch or writes a file also counts, 40 per cent were. Talk is about a sixth of the tokens either way (Table~\ref{tab:heat}). A swarm therefore turns no more of its tokens into heat than the single agent of the earlier letter did, whose heat was 80 per cent~\cite{aspuru2026tokens}. The roles differ: the coordinator and the analyst talk most and work least. Our hypothesis is that heat is the cost of finding one's place before an edit, by reading, searching and running programs, and that it belongs to the way a model works and not to the company it keeps. Between two edits, an agent generated a median of 5,000 to 35,000 tokens of heat and talk. If the hypothesis is right, that amount should be the same on days with few agents and on days with many.

For a message, we divide as in \S\ref{sec:mutual}. The bits that reach the answer are its work, and the rest are its heat. By that count, about nine tenths of a message is heat. At the level of the verified result, 42 per cent of the tokens of messages about offered changes were about changes that landed (\S\ref{sec:cost}).

\subsubsection{An agentic temperature can be read for any agent, with no cycle}\label{sec:temp}
The earlier letter measured a software temperature, $1/\beta$, in tokens per nat, from a cycle, in which the change was made and then undone. The two directions gave two equations for the two unknowns, $\beta$ and the difference in free energy $\Delta F$ between the two ends of the change~\cite{aspuru2026tokens}. A working swarm has no such cycle. The spread of costs in one direction fixes only the product $\beta(\langle W\rangle - \Delta F)$, where $\langle W\rangle$ is the mean cost in tokens of the forward direction. The 34 changes that the swarm reverted in the month were undone by one command of the version-control system. No agent worked backwards, so they are not the reverse process. The temperature of the cycle therefore cannot be fitted here. We describe two temperatures that can be measured with no cycle, for any agent that leaves a record. We then test the first against the cycle on the runs of the earlier letter.

The word temperature now stands for several things in this letter and in the earlier one. Table~\ref{tab:temps} sets them side by side with the temperatures of physics and of computing that they come from.

\begin{table*}[!tp]\centering\scriptsize
\renewcommand{\arraystretch}{1.25}
\caption{Temperatures. The upper rows are the temperatures of physics and of computing that this letter and our earlier one draw on, each with its defining equation. The lower rows are the temperatures that the two letters define for software agents. The values are those measured in the two letters.}\label{tab:temps}
\begin{tabular}{@{}>{\raggedright\arraybackslash}p{0.11\linewidth}>{\raggedright\arraybackslash}p{0.13\linewidth}>{\raggedright\arraybackslash}p{0.20\linewidth}>{\raggedright\arraybackslash}p{0.27\linewidth}>{\raggedright\arraybackslash}p{0.09\linewidth}>{\raggedright\arraybackslash}p{0.10\linewidth}@{}}
\toprule
Temperature & Introduced by & Equation & Terms & Unit & Value \\
\midrule
\multicolumn{6}{@{}l}{\emph{From physics and computing}} \\
Absolute temperature & Kelvin, who defined the scale in 1848~\cite{l3kelvin1848} and in 1854 stated that two temperatures are in the proportion of the heat taken in to the heat rejected by a perfect engine~\cite{l3kelvin1854}; the equation follows in one step & $\eta_{\max} = 1 - T_{\rm c}/T_{\rm h}$ & $\eta_{\max}$: the greatest share of the heat taken from a hot body at $T_{\rm h}$ that an engine can turn into work when it rejects heat to a cold body at $T_{\rm c}$ & kelvin & \\
Statistical temperature & Boltzmann and Gibbs~\cite{l3gibbs1902} & $p_i \propto e^{-E_i/k_BT}$, \; $1/T = \partial S/\partial E$ & $p_i$: probability of a state of energy $E_i$; $S$: entropy; $E$: mean energy; $k_B$: Boltzmann's constant. Gibbs wrote the divisor as $\Theta$, the modulus of the distribution & energy per nat ($k_BT$) & \\
Temperature of a maximum-entropy distribution & Jaynes, 1957, for the distribution~\cite{l3jaynes1957}; reading $1/\mu$ as a temperature for any $f$ is our extension & $p_i = e^{-\lambda - \mu f(x_i)}$ & $f$: a quantity whose mean is held fixed; $\mu$: the multiplier of that constraint; $\lambda$: the multiplier of the normalization. The temperature is $1/\mu$ & unit of $f$ per nat & \\
Cybernetic temperature of a message, $\Theta$ & Mandelbrot, 1951~\cite{l3mandelbrot1951}, who in 1954 called it the informational temperature of a text~\cite{l3mandelbrot1954}; see also Rovenchak~\cite{rovenchak2022temperature} & $p_n = K\,(n + n_0)^{-B}$, \; $\Theta = 1/B$, \; $A = C - \Theta H$ & $p_n$: frequency of the word of rank $n$; $K$, $n_0$, $B$: constants (he writes $A$ for $K$ as well); $C$: the cost of a message; $H$: its information; $A$: the cost available for dissipation, which he compares to Helmholtz's free energy & cost per unit of information & \\
Annealing temperature & Kirkpatrick, Gelatt and Vecchi, 1983~\cite{l3kirkpatrick1983} & $P = e^{-\Delta E/T}$ & $P$: probability of accepting a move that raises the cost by $\Delta E$; $T$ is started high and reduced gradually & unit of the cost & \\
Hinton temperature, $T_{\rm H}$ & Ackley, Hinton and Sejnowski, 1985~\cite{l3ackley1985}; named in our earlier letter & $p_k = 1/(1 + e^{-\Delta E_k/T})$; \; for a language model $p_i = e^{z_i/T_{\rm H}}/\sum_j e^{z_j/T_{\rm H}}$ & $p_k$: probability that unit $k$ is on; $\Delta E_k$: the energy gap of the unit; $T$: ``a parameter that acts like temperature''. $p_i$: probability of token $i$; $z_i$: its score & none & 0.01 to 1.5, set by us \\
Effective temperature & Cugliandolo, Kurchan and Peliti, 1997~\cite{l3cugliandolo1997}; defined where the slope of $\chi$ against $C$ is constant & $\chi(\tau) = \dfrac{C(0) - C(\tau)}{T_{\rm eff}}$ & $C(\tau)$: correlation of a quantity with itself after a delay $\tau$; $\chi(\tau)$: its response, summed up to $\tau$, to a small disturbance & unit of the disturbance & \\
\midrule
\multicolumn{6}{@{}l}{\emph{Defined for software agents}} \\
Software temperature, $1/\beta$ & Our earlier letter~\cite{aspuru2026tokens} & $\beta = \dfrac{2\,(\langle W_F\rangle + \langle W_R\rangle)}{\sigma_F^{2} + \sigma_R^{2}}$ & $W_F$: the work, in tokens, of a run that makes a change; $W_R$: the work of a run that undoes it, counted as negative; $\sigma^{2}$: their variances over runs & tokens per nat & 50 to 150 \\
Gate temperature, $1/\beta_{\rm gate}$ & Our earlier letter~\cite{aspuru2026tokens} & $\dfrac{1}{\beta_{\rm gate}} = \dfrac{\Delta}{-\ln P_{\rm false}}$ & $P_{\rm false}$: share of landed changes that are broken; $\Delta$: tokens that it costs to repair one & tokens per nat & 490 to 830 there; 1,000 to 13,000 here (\S\ref{sec:daemons}) \\
Agentic temperature, $T_{\rm a}$ & This letter (\S\ref{sec:temp}), derived from Mandelbrot's cybernetic temperature & $T_{\rm a} = \dfrac{N_{\rm gen}}{I_{\rm del}}$, \; $\eta_{\rm a} = \dfrac{1}{T_{\rm a}}$ & $N_{\rm gen}$: all the tokens that an agent generates; $I_{\rm del}$: the nats of its output that reach their destination, the answer of another agent or the change that lands; $\eta_{\rm a}$: the efficiency of the agent & tokens per nat & 10 to 36 \\
Response temperature, $T_{\rm r}$ & This letter (\S\ref{sec:response}), after the effective temperature above & $T_{\rm r} = \dfrac{C(0) - C(\tau)}{\chi(\tau)}$ & $C(\tau)$: autocovariance of the tokens that an agent generates per minute; $\chi(\tau)$: the tokens that it generates in excess, up to a delay $\tau$, after one message is delivered to it & tokens per minute squared, per message & defined for 4 of 14 agents \\
\bottomrule
\end{tabular}
\end{table*}

\paragraph{A temperature from the definition.} To define a temperature, we need a law that contains one. We use the distribution that Gibbs derived for matter~\cite{l3gibbs1902}. A gas at a temperature $T$ does not put all its molecules in the state of lowest energy. It spreads them over the states, and a state of energy $E$ is occupied with a probability that falls exponentially with $E$, as $e^{-E/k_{\rm B}T}$. The colder the gas, the more steeply the probability falls and the fewer states are in use. Jaynes showed that this law needs no molecules~\cite{l3jaynes1957}. Suppose that all we know of a source is the mean cost of what it produces. Among all the distributions with that mean, the one with the largest entropy assumes nothing more, and it has the same exponential form. For an agent, the things produced are messages, and the cost of a message $m$ is its length in tokens, $\ell(m)$. The Gibbs form for the messages of an agent is then
\begin{equation}p(m) = \frac{e^{-\beta\,\ell(m)}}{Z} , \qquad Z = \sum_{m'} e^{-\beta\,\ell(m')} ,\label{eq:gibbsdist}\end{equation}
where $p(m)$ is the probability of the message, $Z$ makes the probabilities sum to one, and $\beta$ plays the part of $1/k_{\rm B}T$: it says how fast a message becomes improbable as it grows longer. Equation~\ref{eq:gibbsdist} cannot be tested as it stands, because nobody can list every message that an agent might have written, but its logarithm can. The surprisal of a message, $-\ln p(m)$, is the information that the message carries, in nats, where one nat is 1.44 bits. By Eq.~\ref{eq:gibbsdist} it is a straight line in the length of the message,
\begin{equation}
-\ln p(m) = \beta\,\ell(m) + \text{constant} ,
\label{eq:gibbs}
\end{equation}
where the constant is $\ln Z$. The slope of the line is $\beta$, in nats per token, and its inverse, $1/\beta = d\ell/d(-\ln p)$, is the number of tokens that one more nat costs. That number is a temperature in the unit of the earlier letter, tokens per nat. An example fixes the scale. If $\beta$ were 6 nats per token, a message of 100 tokens would carry about 600 nats, and each further token would make a message about four hundred times less probable, since $e^{6} \approx 400$. In our previous work~\cite{aspuru2026tokens}, we had to infer these nats from a cycle. Here both sides of Eq.~\ref{eq:gibbs} are measured for every message: $\ell$ by counting its tokens, and $-\ln p$ by the compressor, which gives the size of the message in nats when it already holds the sender's hundred earlier messages. So $\beta$ is the slope of a regression, one per agent, and whether the points fall on a line is a test of the Gibbs form.

Our temperature derives from one that Mandelbrot defined in 1951, the cybernetic temperature of a message. He asked which distribution of words makes a message cheapest for a given information, found that the probability of a word must fall exponentially with its cost, and gave the constant of that law a name: ``Appelons $\Theta = 1/B$ la temp\'erature cybern\'etique du message''~\cite{l3mandelbrot1951}. His $\Theta$ is a cost per unit of information, and he compared $C - \Theta H$, with $C$ the cost and $H$ the information, to the free energy of Helmholtz. Three years later he called the same quantity the informational temperature of a text, and wrote that at a high temperature the available words are well used, the rare ones included~\cite{l3mandelbrot1954}. Equation~\ref{eq:gibbs} has the same form, with the tokens of a message as its cost. The inverse slope of Eq.~\ref{eq:gibbs}, $1/\beta$, is his cybernetic temperature, the cost of one more nat in a message, and here it is measured message by message and agent by agent. The agentic temperature that we now define carries the idea from the message to the agent. It has his unit and his role, and a different definition. It is a ratio of totals, in which all the tokens that an agent generates, those that it never sends included, are divided by the nats that it delivers. He also observed that the temperature differs from one writer to another, with values for several authors~\cite{l3mandelbrot1954}, and ours differs from one role to another.

\begin{figure*}[!t]\centering\includegraphics[width=\linewidth]{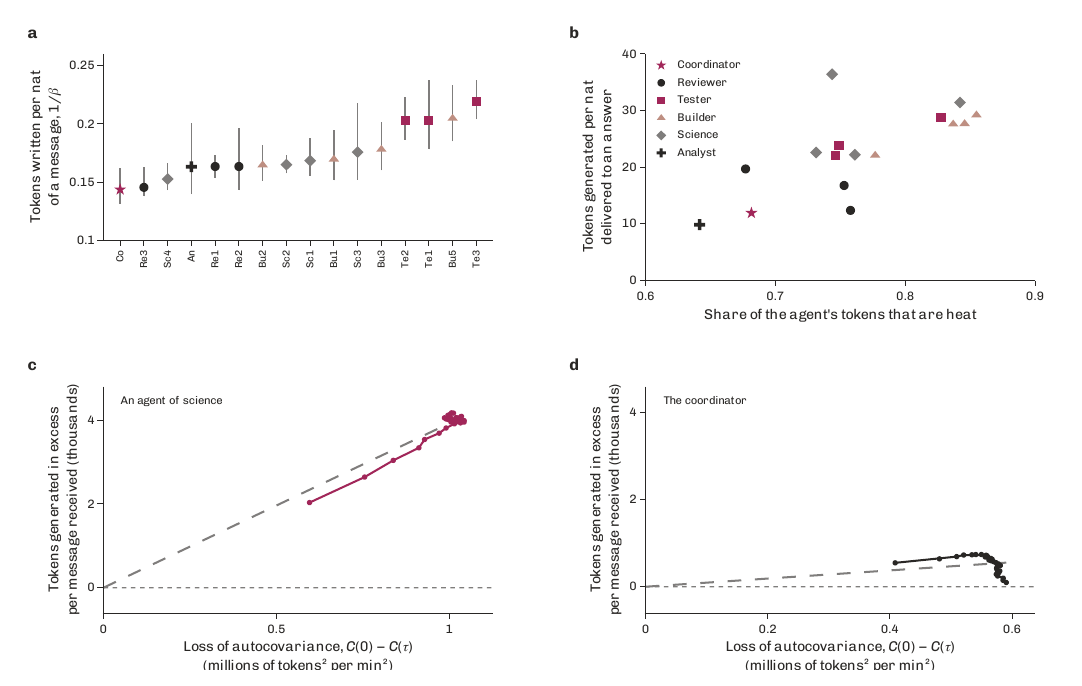}
\caption{Temperatures of the agents, measured with no cycle. \textbf{a}, The tokens that an agent writes for each nat of a message, $1/\beta$ from the slope of Eq.~\ref{eq:gibbs}, with its 95 per cent interval, for each agent by role code (Fig.~\ref{fig:network}); the mark gives the role. \textbf{b}, The tokens that an agent generates for each nat that one of its messages delivers to its answer, against the share of its tokens that are heat. \textbf{c}, The fluctuation and response plot of one science agent: the tokens generated in excess after a message is received, summed up to a delay $\tau$ of 1 to 30 minutes, against the loss of autocovariance of the agent's production over the same delay. The dashed line is the fit through the origin, whose slope is the inverse of the response temperature (\S\ref{sec:response}). \textbf{d}, The same plot for the coordinator.}\label{fig:temp}
\end{figure*}

The text of an agent follows the Gibbs form. Over 4,500 messages of 18 agents, the size of a message in nats rose in proportion to its tokens ($R^{2} = 0.77$; Fig.~\ref{fig:temp}a), and the slope gives a temperature of 0.17 tokens per nat for the swarm. The coordinator and the reviewers wrote the densest text and the testers the most redundant, in the order of their roles (\S\ref{sec:slopes-si}). The value is small because a compressor, like any reader who knows the context, finds several nats in every token. It is not yet the temperature of the agent, because most of what an agent generates is never sent, and most of what it sends does not reach its reader.

A longer message does not deliver proportionally more. When we count only the nats that a message shares with its answer (\S\ref{sec:mutual}), the line is weak ($R^{2} = 0.11$). One more token of a message buys about two fifths of a nat in the answer, which is 2.5 tokens per nat (\S\ref{sec:slopes-si}). 

\paragraph{From a message to an agent.} The two slopes describe a message, but an agent is more than its messages, because it generates many tokens that it never sends: it reads files, runs programs and reasons before it writes. To get a temperature for the agent, we count all of those tokens. Let $N_{\rm gen}$ be the tokens that an agent generated in the record, $M$ the number of messages that it sent, and $I$ the nats that one of its messages delivers to its answer, on average. The agent spends $N_{\rm gen}/M$ tokens per message, and each message delivers $I$ nats. We define the \emph{agentic temperature} as the ratio
\begin{equation}T_{\rm a} = \frac{N_{\rm gen}/M}{I} = \frac{N_{\rm gen}}{M\,I} = \frac{N_{\rm gen}}{I_{\rm del}} ,\label{eq:Ta}\end{equation}
in tokens per nat, where $I_{\rm del} = M I$ is the nats that all its messages deliver. It answers one question: how many tokens does this agent generate, in total, per nat that reaches its destination? Its inverse is the \emph{efficiency} of the agent,
\begin{equation}\eta_{\rm a} = \frac{1}{T_{\rm a}} = \frac{I_{\rm del}}{N_{\rm gen}} ,\label{eq:eta}\end{equation}
the nats delivered per token generated. The destination depends on the agent. For an agent in a swarm, it is the answer of another agent. For a single agent that edits a repository, it is the change that lands. We keep the name software temperature for the temperature of the cycle in our previous work~\cite{aspuru2026tokens}.

An example shows the scale. A builder generated about 5,300 tokens per message that it sent (\S\ref{sec:economy-si}), and its agentic temperature was about 28 tokens per nat, so one of its messages delivered about $5{,}300/28 \approx 190$ nats. The coordinator generated about 1,700 tokens a message, at 12 tokens per nat, which is about 140 nats. The two deliver a similar amount per message, but they differ in how many tokens stand behind it.

The agentic temperature was 10 tokens per nat for the analyst, 12 for the coordinator, 14 to 21 for the reviewers and 19 to 36 for the builders, the testers and the science agents (Fig.~\ref{fig:temp}b). It goes with heat, as the software temperature of our previous work did, whose cycle gave 50 to 150 tokens per nat. Agents with a larger share of heat, by the rule of the editing tools, spent more tokens per nat delivered (rank correlation 0.58 over 16 agents). However, by the wider rule, the correlation vanishes.

\begin{figure*}[!t]\centering\includegraphics[width=\linewidth]{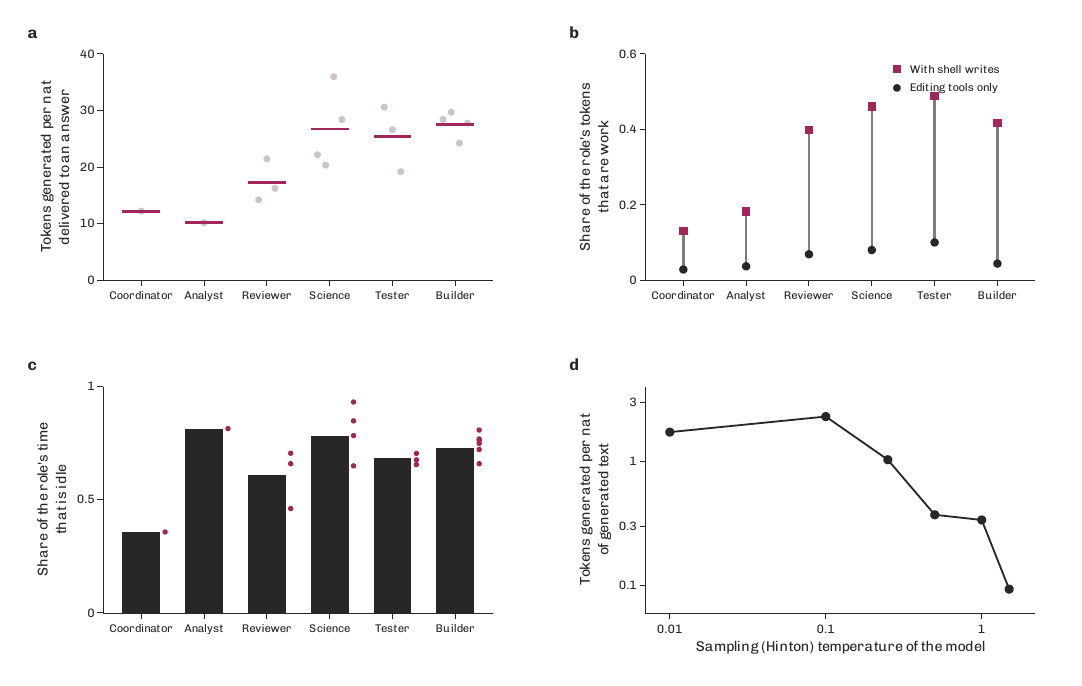}
\caption{Temperature, efficiency and idleness by role. \textbf{a}, The tokens that an agent generates for each nat that its messages deliver; one point is one agent and the bar is the mean of the role. \textbf{b}, The share of a role's tokens that are work, when only the editing tools count (circles) and when shell commands that commit or write files also count (squares). \textbf{c}, The share of a role's time that is idle (bars) and of each of its agents (points). \textbf{d}, The tokens generated per nat of generated text in the stored runs of the earlier letter, against the sampling temperature of the model.}\label{fig:rolesT}
\end{figure*}

\paragraph{Temperature, efficiency and idleness by role.} Agents at the centre of the swarm are the coldest, and agents that do the hands-on work are the hottest. Here cold means cheap: a cold agent spends few tokens to deliver one nat of information to another agent. The coordinator and the analyst spend 10 to 12 tokens per nat, reviewers 17, and builders, testers and science agents 25 to 28 on the mean of each role, more than twice as much (Fig.~\ref{fig:rolesT}; \S\ref{sec:rolesT-si}). The reason shows in what each role does. The coordinator and the analyst mostly talk, and they edit few files. Builders and testers do most of the editing, and they also spend most of their time waiting, while the coordinator waits only a third of the time. So no role wins on every measure. The centre is cheap and always busy, while the workers are expensive per message and often idle. Our hypothesis is that an agent is efficient at the thing its role exists to produce. For the coordinator, the message is the product, a decision or an assignment. For a builder, the product is a change to the code, and the message is only a report about that change. All the tokens that the builder spent on the change are charged to that short report, which then looks expensive.

We test this hypothesis with a second temperature. The agentic temperature counts what reaches another agent. A builder's real product does not go to another agent but to the main line of the repository, as a patch. So we take the same ratio with a different destination. Let $s(c)$ be the size in nats of the patch of a landed commit $c$, measured by the compressor. The work that an agent delivered is the sum over its landed commits, $W = \sum_{c} s(c)$. We define the \emph{temperature of work} as 
\begin{equation}T_{\rm w} = \frac{N_{\rm gen}}{W} ,\label{eq:Tw}\end{equation}
the tokens that the agent generated per nat of patch that it landed, with $N_{\rm gen}$ counted over the same days (\S\ref{sec:m-worktemp}). When the two stand side by side, we call $T_{\rm a}$ the temperature of talk.

By this measure, the roles swap places. Among the ten agents with enough landings, the builders and the tester were the hottest in talk, at 28 to 31 tokens per nat, but in work they were the coldest, at 1.1 to 1.6 tokens per nat of patch. The coordinator was the coldest in talk and the hottest in work, at 10 tokens per nat. Reviewers sat in between, at 2 to 5. Across the ten agents with enough landings, the two rankings ran in opposite directions (rank correlation $-0.78$). The hypothesis predicts this reversal. The builder is cheap in patches and the coordinator is cheap in messages. Both are efficient at what their roles exist to produce. A patch sized with no context is an upper bound on its information, so these temperatures of work are lower bounds.

\paragraph{Four ratios, one unit.} We have now counted tokens per nat in four ways, and it helps to set them side by side. The temperature of the text, $1/\beta$ from Eq.~\ref{eq:gibbs}, divides the tokens of a message by the nats in it: 0.17. The same slope taken with the nats that reach the answer gives 2.5. The agentic temperature, $T_{\rm a} = N_{\rm gen}/I_{\rm del}$ (Eq.~\ref{eq:Ta}), divides everything that an agent generates by what its messages deliver: 10 to 36. The temperature of work, $T_{\rm w} = N_{\rm gen}/W$ (Eq.~\ref{eq:Tw}), divides the same tokens by the nats of the patches that landed: 1 to 10. From one ratio to the next, the numerator grows or the denominator shrinks. The four share a unit and they are different quantities, so a value of one is never compared with a value of another.

\paragraph{What the agentic temperature is, and what it is not.} We tested the same measure on the stored runs of the earlier letter. These are 960 runs of one agent at six sampling temperatures of the model, and for them the temperature of the cycle is known. For each reply of every run, we took its tokens and the nats of the text that it generated, given the earlier replies of the run. A single agent has no receiver, so these are the nats of its own text and not the nats that reach an answer. The values below have the unit of the agentic temperature of the swarm's agents, but they should not be set beside them. The tokens per nat of text fell as the model was sampled hotter, from about 2 at the two coldest settings to 1.0, 0.37, 0.34 and 0.09 at the hotter ones (Fig.~\ref{fig:rolesT}d; rank correlation $-0.94$ over the six settings). The software temperature of the cycle rose over the same settings, so the two temperatures move in opposite directions. They are different quantities with one unit. The temperature of the cycle measures how far the cost of the same change varies from run to run, whereas the measure of this section counts how many tokens an agent spends for what it says. It is highest for the cold agent that repeats itself in a loop. By this measure, the cold loops of the earlier letter are hot. That letter found nearly all of their tokens to be heat~\cite{aspuru2026tokens}. For a single agent, progress along the reaction coordinate of the earlier letter can stand for what is delivered. The agentic temperature then factors into two parts: the tokens of a step that moves the change, and the share of heat (\S\ref{sec:bridge}). A second temperature with no cycle is in \S\ref{sec:response}, read from how an agent's production of tokens responds to the messages that it receives. It gives a straight line for the three testers and one science agent, and no line for the three agents that we prompt.

\begin{table}[!t]\centering\footnotesize
\caption{Heat, work and talk by role, as shares of the tokens that the role generated. The first three columns count only the editing tools as work; the last three also count shell commands that commit or write files. A row may sum to 101 because its shares are rounded.}\label{tab:heat}
\begin{tabular}{@{}lrrrrrr@{}}
\toprule
 & \multicolumn{3}{c}{Editing tools only} & \multicolumn{3}{c}{With shell writes} \\
Role & Work & Talk & Heat & Work & Talk & Heat \\
\midrule
Coordinator & 3\% & 29\% & 68\% & 13\% & 27\% & 60\% \\
Analyst & 4\% & 32\% & 64\% & 18\% & 30\% & 52\% \\
Reviewer & 7\% & 20\% & 73\% & 40\% & 17\% & 43\% \\
Science & 8\% & 16\% & 76\% & 46\% & 12\% & 42\% \\
Builder & 4\% & 13\% & 83\% & 42\% & 11\% & 47\% \\
Tester & 10\% & 12\% & 78\% & 49\% & 11\% & 40\% \\
\midrule
All & 7\% & 18\% & 75\% & 40\% & 16\% & 45\% \\
\bottomrule
\end{tabular}
\end{table}

\subsubsection{The daemons of the swarm}\label{sec:daemons}
\begin{figure*}[!t]\centering\includegraphics[width=\linewidth]{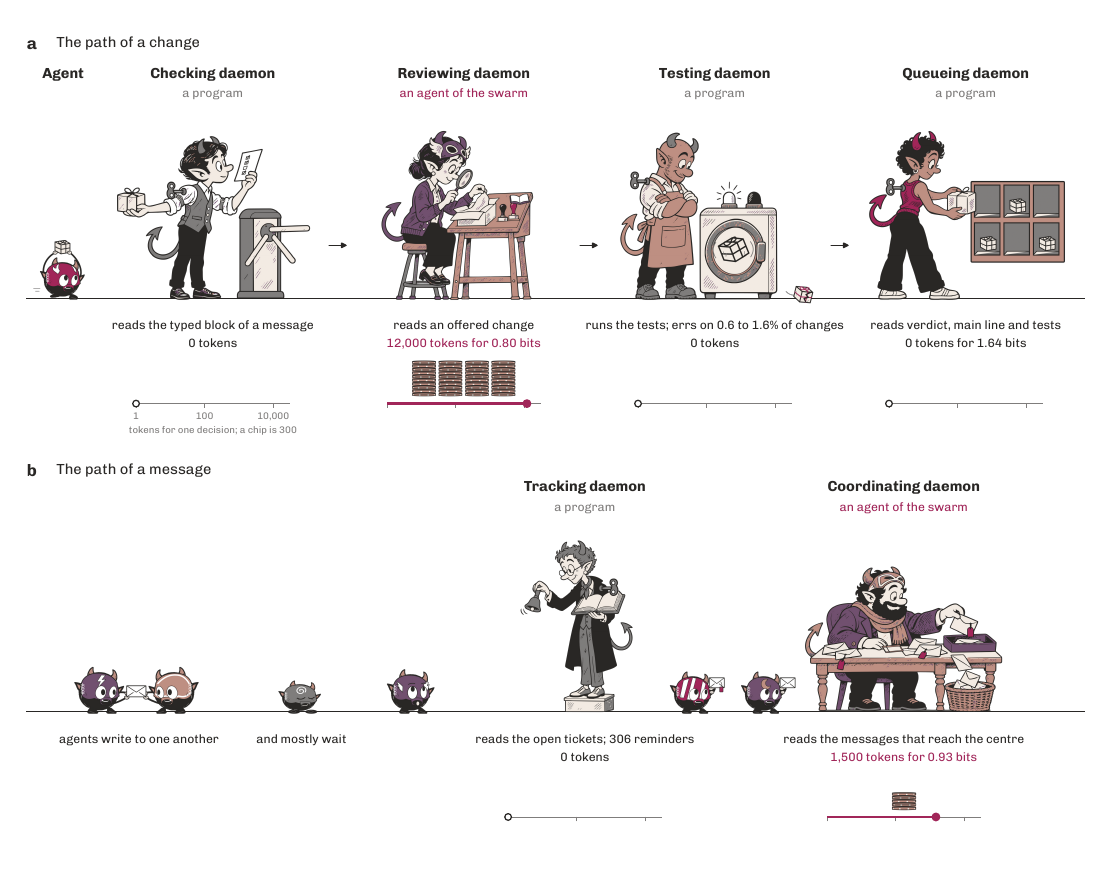}
\caption{The six daemons of a coding swarm. Each is a descendant of Maxwell's demon: it watches what comes to its door and lets only some of it through. The short round beings in the figure are the agents of the swarm, which pass messages to one another. \textbf{a}, The path of a change, from left to right. An agent offers a change, drawn as a parcel. The \textbf{checking daemon} is a program that reads the block of named fields at the head of the message that announces the change, and refuses the message if the block is malformed (\S\ref{sec:m-swarm}). The \textbf{reviewing daemon} is another agent, which reads the change and decides whether it may land or must be revised (\S\ref{sec:daemons}). The \textbf{testing daemon} is the program that runs the tests, and now and then a broken change passes it (\S\ref{sec:daemons}). The \textbf{queueing daemon} is the program that accepts changes into the main line. It gives each change one of six outcomes: landed, refused, sent back, failed its tests, duplicate or dropped (\S\ref{sec:daemons}). \textbf{b}, The path of a message. The \textbf{tracking daemon} is a program that watches the open requests and reminds an agent that has left one unanswered (\S\ref{sec:daemons}). The \textbf{coordinating daemon} is the agent at the centre of the swarm, which answers part of the messages that reach it and leaves the rest (\S\ref{sec:network}). The bar under each daemon gives the tokens that one decision costs it, on a logarithmic scale. The four programs decide at no cost in tokens. The numbers are those of Table~\ref{tab:daemons}. }\label{fig:daemons}
\end{figure*}

In 1867, Maxwell imagined a being that watches the molecules of a gas and opens a door for the fast ones only. Order then appears where the laws of heat say that it should not~\cite{l3bennett1982}. The answer, found a century later, is that the daemon must pay. To sort, it has to measure and to remember. Clearing its memory of one measurement to make room for the next costs at least the order that it creates~\cite{l3bennett1982}. In our earlier letter, the test suite of a single agent was such a daemon, a gate that reads every change and lets only some through, and we gave it a temperature~\cite{aspuru2026tokens}. A swarm has several such daemons (Fig.~\ref{fig:daemons}). They all read something and decide, and by deciding they direct the work of the others. For each, we can count the information in a decision and what the decision costs (Table~\ref{tab:daemons}). The information in a decision is the entropy that Shannon defined~\cite{l3shannon1948}. If a daemon chooses outcome $i$ with probability $p_i$, one decision holds
\begin{equation}H = -\sum_i p_i \log_2 p_i\label{eq:decision}\end{equation}
bits. For a choice between two outcomes, taken with probabilities $p$ and $1-p$, the entropy is $H = -p\log_2 p - (1-p)\log_2(1-p)$. It equals one bit when the two are equally likely, as with a fair coin. The more one outcome dominates, the easier the decision is to guess, and the less it tells. A daemon that always decided the same way would hold zero bits. We take the probabilities from the shares of the outcomes in the record.

\paragraph{The reviewer.} A reviewer's verdict is the most expensive bit in the swarm. It costs about 35,000 tokens a bit. Every change that an agent offers is read by another agent, which returns one of two verdicts: the change may land, or it must be revised. Reviewers gave 3,662 verdicts in the month, and 24 per cent of them asked for a revision. A verdict therefore carried 0.80 bits. Between receiving a change and returning the verdict, a reviewer generated 12,000 tokens at the median and 28,000 on average. The mean is about 35,000 tokens per bit. The reviewers differed by a factor of four in this price, from 9,000 to 38,000 tokens a bit. The most expensive reviewer also asked for revision most often, in 27 per cent of its verdicts, and the others asked in 16 to 20. The verdict also sets what the others do next. If it says land, the queue takes the change into the main line. If it says revise, the builder goes back to work, and the change comes back for a second review.

A review saves more tokens than it costs if enough of its requests for revision catch a change that was truly broken. The cost is the tokens above. The saving is the repair of a broken change that would otherwise have landed. The last paragraph of this section puts the upper bound of that repair at about 53,000 generated tokens at the median and 270,000 on average. A reviewer asked for a revision in 24 per cent of its verdicts. If every such request stopped a broken change, a review saved 13,000 tokens at the median and cost 12,000. On average, it saved 66,000 and cost 28,000. So the review breaks even when more than 93 per cent of its requests are real by the medians, or more than 43 per cent by the means. The gap between the two comes from the long tail of repairs. A few broken changes cost a lot, and on those the review saves the most. The record does not say what share of the requests were real, so we state the balance as this threshold.

\paragraph{The queue.} The queue's decision holds twice the information of a reviewer's verdict, and it costs no tokens. The verdicts go to a program that accepts changes into the main line. It reads the verdict, the state of the main line and the tests, and it gives one of six outcomes. Of 4,949 outcomes, 42 per cent were landings. The others were refusals, changes sent back, changes whose tests failed, duplicates and dropped changes. An outcome carried 1.64 bits. It cost no tokens, because the queue is a program. The queue held a change 1.7 times on average before it landed. It is the simplest form of the daemon of the earlier letter, a gate that runs the same tests on every change.

\paragraph{The tracker.} A third daemon makes sure that a request gets its answer. It watches the tickets and knows which ones are open, and an agent that leaves one unanswered gets a reminder. The tracker ran from 6 November and sent 306 reminders after that date. Its sorting explains the result of \S\ref{sec:tickets}. What it tracks is answered, and what it does not track can be shed.

\paragraph{The coordinator.} The coordinator makes its decision for an eighth of what a reviewer spends. Like a reviewer, it is itself an agent of the swarm, but its choice is of another kind: it can answer a message or let it pass. It answers a little more than one in three of the untracked messages that reach it, and fewer under load (\S\ref{sec:economy}). By Eq.~\ref{eq:decision}, that choice holds 0.93 bits, close to the full bit of a fair coin. A reviewer lets three changes in four pass, so its verdict is easier to guess and holds 0.80 bits. An answer costs the coordinator about 1,500 tokens, whereas a reviewer's verdict costs 12,000.

\paragraph{The gate temperature of this swarm.} The gate of the swarm runs at about 1,000 to 13,000 tokens per nat, whereas the test suite of our previous work~\cite{aspuru2026tokens} ran at 490 to 830. The two gates stand on the same repository, but they are not the same gate (\S\ref{sec:m-daemons}). There, one test suite judged the change of one agent on a small task, with errors that we injected. In the swarm, the gate is the whole path of review, tests and queue, and it judges the changes of many agents to a system that keeps moving. That work defined the temperature of a gate from its errors. A broken change that lands is a fluctuation that costs $\Delta$ tokens to repair, and it happens with a probability $P_{\rm false}$. The temperature of the gate is
\begin{equation}\frac{1}{\beta_{\rm gate}} = \frac{\Delta}{-\ln P_{\rm false}} ,\label{eq:gate}\end{equation}
in tokens per nat. A gate that seldom errs has a large $-\ln P_{\rm false}$ and is cold, whereas a gate whose errors are expensive to repair is hot. Here, the queue recorded 2,067 landings, and 34 of them were later reverted, so $P_{\rm false}$ was 1.6 per cent and $-\ln P_{\rm false} = 4.1$ nats. For $\Delta$, we give two bounds. The lower bound counts only the messages that named a reverted item in the day after its revert. They came to 4,100 tokens at the median, which gives a gate temperature of about 1,000 tokens per nat. The upper bound also counts the tokens that the agents generated around those messages. The swarm generated thirteen tokens per token of message, so the repair then costs about 53,000 tokens at the median and 270,000 on average, and the temperature is about 13,000 tokens per nat. The true cost of a repair lies between the two. The gate of our previous work erred 10 to 30 per cent of the time, by our design~\cite{aspuru2026tokens}. The swarm's gate therefore errs six to eighteen times less often, and it is still hotter, because an error costs far more to repair. For the test suite, the repair of a planted defect of one line took about 1,100 tokens. Our hypothesis is that in the swarm, by the time a broken change is found, other changes stand on it. If so, the cost of a repair should grow with the time between a landing and its revert. The gate also works hard before a change lands. The reviewers and the queue together asked for 26 revisions per broken change that passed them. The queue's record of landings is incomplete, most of all from 8 November (\S\ref{sec:m-cost}), but the gap matters little here. If every commit of the main line is counted as a landing instead, $P_{\rm false}$ falls to 0.6 per cent and the temperature falls by a fifth.

\begin{table}[!t]\centering\footnotesize
\caption{The daemons of the swarm. Bits is the information in one decision, from the shares of its outcomes. Tokens is the median cost of one decision to the daemon.}\label{tab:daemons}
\begin{tabular}{@{}p{0.17\linewidth}p{0.30\linewidth}p{0.20\linewidth}rr@{}}
\toprule
Daemon & Reads & Decides & Bits & Tokens \\
\midrule
Reviewer & An offered change & Land or revise & 0.80 & 12,000 \\
Queue & Verdict, main line, tests & Six outcomes & 1.64 & 0 \\
Tracker & Open tickets & Remind or not & & 0 \\
Coordinator & Untracked messages & Answer or not & 0.93 & 1,500 \\
\bottomrule
\end{tabular}
\end{table}

\subsection{The cost}\label{sec:part-cost}
\subsubsection{The cost of landing a change with our chatty agentic swarm}\label{sec:cost}
A landed change cost between about 2,900 and 3,400 tokens of messages. We can count this cost because every change passes the gate of the swarm, where it is offered, reviewed, tested and then accepted or not. For each offered change, we collected every message that named it, and we counted a revised change together with its earlier versions (\S\ref{sec:m-cost}). The messages about offered changes were 42 per cent of all tokens in the record.

Of 3,664 offered changes, 1,861 have a recorded landing. The messages about all of them, divided by the landings, give 3,400 tokens of messages per landed change (95 per cent interval 3,100 to 3,600). This value is an upper bound, because some of the changes were accepted outside the queue throughout the month, most of them from 9 to 15 November (\S\ref{sec:m-cost}). If the last two weeks landed as many changes per commit of the main line as the two weeks before them, about 300 landings are missing from the record, and the cost is about 2,900 tokens. A change that did not land drew more talk than one that did. The median landed change took about 1,200 tokens of messages, whereas the median change with no recorded landing took about 1,700 (Fig.~\ref{fig:room}d). Changes with no recorded landing accounted for 58 per cent of the tokens, which is also an upper bound. Our hypothesis is that a change that does not land is sent back for revision, and that every round adds messages. If so, the tokens of a change should grow with the number of its reviews. In our previous work, when the model was sampled cold, most of the tokens of a single agent went to runs that never finished~\cite{aspuru2026tokens}. The messages of the swarm show the same pattern one level up, since much of the talk is about changes that are not accepted.

\section{Discussion}\label{sec:discussion}
\paragraph{Why a hot molecule.} The title of this letter calls the swarm a hot molecule, and the word rests on three measurements. The first is the amplitude of its modes. We compare the swarm with a swarm of fixed habits, which plays the part of thermal noise. The largest modes of the traffic hold four to thirty times the mean square amplitude of their reference, and the largest modes of its fluctuations hold up to forty times (\S\ref{sec:equipartition}). The second is that the bonds do not last. Of the 40 bonds of the month, 15 are present in at least half of the five-day windows, and 15 are found again in the days that followed (\S\ref{sec:molecule}, \S\ref{sec:mechanism}). The third is that the bonds rearrange. In the last step of the mechanism, 27 bonds form and 16 break, and 23 of the 27 new bonds join agents that were already present in the window before, active in at least 2 per cent of its ten-minute bins. A cold molecule would do none of these three things. Its modes would stay near their reference, and the bonds of one week would still be there the next. However, the word has a limit. In a system that is driven around a cycle, the modes rise in one order more often than in reverse. We measured that asymmetry (Eq.~\ref{eq:irrev}) and found none above the level of chance, at any scale from one hour to six, in three sets of coordinates (\S\ref{sec:m-modes}). The swarm is therefore hot as a molecule in a hot bath is hot, and not as an engine is. A molecule in a bath moves a great deal, but its motion has no direction in time, so a film of it looks the same when it is run backward. An engine goes through its cycle in one direction, and a film of it run backward looks wrong. By our measure, the swarm is of the first kind. The analogy lets us ask whether a swarm can be cooled, by fixing the roles of its agents or by allowing only one of the two forms of message, the telegrama. We cannot answer that here, because we observed one swarm. The answer needs a comparison of swarms that differ in their roles or in the forms of message that they allow.

The molecule tells us one thing that neither the messages nor the network could show. In the network, the coordinator is the hub, because it writes and receives the most, whereas in the molecule it is one atom among several. For some days after a rule of work was changed, it had no bond at all, although it went on writing as much as before (\S\ref{sec:mechanism}). Volume and coupling are different things. An agent can be at the centre of the traffic and at the edge of the work that the others do in step.

The bonds of this letter are the couplings of an Ising model (Eq.~\ref{eq:ising}). In statistical physics, this model describes a magnet or a lattice gas, and a positive coupling says that two units are found in the same state more often than their own tendencies explain. The bonds of the swarm are couplings of this kind between the activities of two agents. The messages are what we observe, because an agent is active when it writes. They are also the simplest interaction between two agents, and this letter began with them. However, two agents can be bonded without writing to each other, and a quarter of the bonds joined agents that hardly wrote to each other (\S\ref{sec:molecule}).

The network shows how the swarm held together as it grew (\S\ref{sec:mesh}). This swarm did not grow as a star. In a star, the coordinator would have received every message and failed under the load. It did not grow as a mesh either. In a mesh, the number of conversations would have risen as the square of its size. The total traffic hardly grew. The partners of an agent grew about as $N^{0.64}$, and the coordinator's share fell. Three of our measurements say why the centre held. The coordinator shed messages under load and kept its pace. Conversations were subcritical, so that no exchange could grow without limit. The forms that reach the coordinator were the telegramas, which a program can sort before the coordinator reads them. A reader from statistical physics will recognize the regime, a driven system below its critical point, with a slow memory of each topic. An outside source keeps it in motion, here the authors and the agents' own plans.

\paragraph{Why a thermodynamics.} The subtitle of this letter rests on heat, temperature and the daemons. Between 45 per cent and three quarters of the swarm's tokens are heat, so a swarm wastes no more than the single agent of the earlier letter did (\S\ref{sec:heat}). The agentic temperature needs no cycle to measure, and it orders the roles. The coordinator and the analyst spend 10 to 12 tokens per nat, and builders, testers and science agents 25 to 28 (\S\ref{sec:temp}). The agentic temperature is not the temperature of the cycle of the earlier letter. The daemons put a price on each bit of a decision, and a reviewer's verdict costs about 35,000 tokens a bit. The coordinator makes its decision for an eighth of what a reviewer spends, and the queue's decision holds twice the information of a reviewer's verdict and costs no tokens, because the queue is a program (\S\ref{sec:daemons}). A landed change cost between about 2,900 and 3,400 tokens of messages, a number that any swarm that records which changes it accepts can report (\S\ref{sec:cost}).

We set out to test the expectation that a telegrama is short, and in this swarm it was not. A telegrama was longer than a carta (\S\ref{sec:longer}), it carried more bits in total by our measure, and it did not shorten with use (\S\ref{sec:practice}). However, the telegrama made the exchange more regular, in two ways. Token by token, a telegrama was more predictable than a carta, and what predicted it was earlier messages of its own kind (\S\ref{sec:predictable}). A request sent as a telegrama was also answered nineteen times in twenty (\S\ref{sec:loop}).

Protocols in the literature report large savings from structured messages~\cite{marro2024agora,chen2024beyondnl,banerjee2026routed}. Our finding that a telegrama was not short does not contradict them. In those studies, the structured message replaces the prose. In this swarm, the agents added the block of named fields to the prose (\S\ref{sec:prose}).

These two findings fit one picture. The agents treated the block as a form to fill in, on top of the letter that they would have written anyway. The block is cheap and is the part that a program can read, while the content went into the letter around it. Nothing limited the length of that letter, and the form did not limit it either. The reader paid for that length. The median message was read again 179 times as input to its reader's model, which is about 260 tokens read per token written (\S\ref{sec:practice}). Therefore, a protocol that wants brevity must put a price on length at the place where the message is written. We did so for four days. The median ask shortened from 917 bytes of prose to 323 under the limit at half the usual length, and the asks were answered as often as before (\S\ref{sec:budget}).

Five limits bound these statements. The first is the analogy itself, which rests on one swarm and one month, and the bonds of that month did not persist into the days that followed (\S\ref{sec:molecule}). The second is that the size of the swarm rose with the calendar, so an effect of size and an effect of date cannot be fully separated. The third is that our measure of information is an upper bound from a general compressor. A language model used as the guesser would give smaller numbers for every kind, and it could also change the order of the kinds. The fourth is that the comparison of telegramas with cartas is an observation of what the agents chose to send as telegramas, in one swarm, with one family of models and one set of rules. The fifth is that 9 per cent of the month's messages could not be recovered, most of them from the second week (\S\ref{sec:m-corpus}).

The next measurements follow from the limits. The molecule needs a second swarm, and also one that is cooled on purpose, with its roles and the forms of its messages held fixed. That swarm would show whether its modes fall toward their reference and its bonds begin to last. A tighter bound calls for an open language model as the guesser. The causal question needs an experiment in which the form of the message is assigned and the cost of each verified result is counted. The limit on length of \S\ref{sec:budget} ran for four days, and the shorter habit did not outlast it. A longer run would show whether the cost of an accepted change follows the length of the messages.

\section{Methods}\label{sec:methods}
\subsection{The swarm and its record}\label{sec:m-swarm}
The swarm is a group of persistent coding agents that build and maintain one software system. An agent is a language model in a harness, with a name and an area of the system. Agents send messages to one another through one channel. A program on that channel records every message with its sender, its addressee, the time, the message that it answers and the SHA-256 hash of its text. It does not record the text. A telegrama begins with a block of named fields. A program checks the block when the message is sent and when it is received, and refuses a message whose block is malformed.

\subsection{Recovering the messages}\label{sec:m-corpus}
The text of a message is kept in the session file of the agent that sent it. We joined the text of the messages in the 943 session files on the machine to the record by three keys, in this order (run 1; runs are numbered in the order in which they were made, \S\ref{sec:m-data}). The first is the hash, which joined 39,958 records. The second is the identifier that a message carries in its last line, which joined 1,467. In the second week of the record, the stored hash did not match the stored text, so for those records we used a third key: the message that the same session sent in the six seconds before the record, kept only when the subject line of the record opens that text. It joined 11,295 records. The three keys joined 52,720 of the 57,695 records: 83 per cent of the first week of the record, 77 of the second, 98 of the third and 100 of the last two. We computed every result on the text twice: first on the records joined by hash alone, 39,856 at the time, and again on all 52,720. No conclusion changed. The record of a send is written before the checking program runs, so a message that the program refused stayed in the record beside the corrected message that went out. We found such records by a rule: a message with no record of receipt that is followed within 120 seconds by a received message of the same sender to the same receiver, whose words overlap its own by half or more. There were 307 of them, and we removed them. The corpus of this letter holds the other 52,413 messages. Every analysis that draws a sample of messages was run again on this corpus, and the values that we print are those of that run.

\subsection{Tokens}\label{sec:m-tokens}
We counted tokens with one public tokenizer, cl100k\_base, for every message. It is not the tokenizer of the agents' own model. Lengths in tokens are therefore comparable between messages, but as costs they are approximate.

\subsection{The experiment on the length of a telegrama}\label{sec:m-budget}
\textbf{Question and registration.} We asked whether agents fit their messages into a limit that is set where the message is written, what they give up to fit, and where the cost goes. The design, the outcomes and the rules of the reading were written down before the first day. Every later change was dated and was written before the data that it concerns were read.

\textbf{Design.} The unit is the agent-day. Each day at midnight, Toronto time, 18 agents of the core were drawn by a seeded lot into four arms, and an agent kept its arm for the day. The two agents that route the work of the others were not drawn. The limit applied to the prose of an ask, a ready and a review, which is the text outside the named fields of the block, and it was counted in bytes. The control arm had no limit. The loose limit was the median length of the kind on 20 November, the tight limit was half of it, and the extreme limit was a quarter. The limits were 726, 363 and 181 bytes for an ask, 629, 314 and 157 for a ready, and 582, 291 and 145 for a review. On 20 November, the program that checks a telegrama counted the prose and refused nothing, and each agent had already been told a limit. The medians of that day are therefore those of messages written under notice. From 21 to 24 November, the program refused a telegrama whose prose was over its sender's limit of the day, and its refusal stated the limit and the count. A field of the block let a message through whole with one line of reason, and its use was recorded. Cartas and the named fields had no limit. Messages to receivers outside the core were exempt, as were messages that a program had ordered sent again. At the start of each of its sessions, an agent read the same notice in every arm, apart from the line that gave the limit. The notice gave the limit of the day, asked the agent to fit what the receiver needs to act, left the method to the agent, and named the field for a message that cannot fit. It suggested no method and gave no example. The trial was open. An agent knew its own limit of the day, and it was not told the limit of any other agent.

\textbf{The record.} An agent that took no part in the reading kept the draws, the names and the record of the checking program. It ran our reading programs on them, and we saw tables by arm. The record of the four days holds 11,025 sends by 25 agents on 97 agent-days. The lot drew 72 of these agent-days: 18 into the control arm, 18 into the loose arm, 20 into the tight arm and 16 into the extreme arm. The other 25 agent-days belong to senders that were not drawn, and they have no arm and enter no comparison. The lengths, the densities and the answers were read from the messages themselves, of which 4,880 were sent in an agent-day with an arm.

\textbf{Outcomes.} The primary outcome was fixed in advance as the measure of whether a limit is worth having. It is the tokens of all the messages that an agent sent in a day, telegramas or cartas, for each of its changes that was accepted into the main line on that day, taken as a ratio of sums over the agent-days of an arm. The secondary outcomes were fixed in this order. The first is compliance: the share of an agent's judged telegramas that were over the limit at the first try, the share sent whole with a reason, and the length of what went out. The second is density: the bits per token and per message of the prose, by the compressor of \S\ref{sec:m-guess}, with 50 messages of the same kind from 8 to 17 November as the context for every arm. The third is what is lost: the share of asks that a later message named as answered, the replies per message, the bits that a message shares with its first reply, and the share of answers that show a misreading or ask for something that the message did not give. Two blind raters judged the last two on 150 pairs from each arm, with the instructions of \S\ref{sec:m-noise} and with no filter on length. Forty planted pairs, 20 of them known misreadings, were mixed among them. Each rater marked 19 of the 20 planted misreadings and 1 of the 20 other planted pairs. The raters marked nearly all the planted misreadings as answers that belong to another message. The control therefore shows that they see an answer that does not fit its message, and it does not show that they see a subtler misreading. The fourth is where the text goes: the cartas of an agent-day, the tokens that the receiver generates in the ten minutes after a message, and the share of messages that their sender follows with another on the same item within an hour.

\textbf{What a limit removes.} We added one exploratory outcome on the first day of refusals, before any outcome had been read. Two blind raters counted, in the prose of a sample of telegramas from each arm, the facts that a receiver could check, the constraints on what the receiver may do, the warnings, the hedges and the open questions. The count of a tag in a message is the mean of the two raters. The sample held 105 messages of the control arm and 146, 132 and 132 of the three limited arms. Sixty planted messages with a known count of each tag decided whether a tag could be measured. A tag was measurable if each rater found at least 80 per cent of its planted items, counted it in at most 10 per cent of the planted messages that held none, and if the counts of the two raters on the real sample had a rank correlation of 0.6 or more. Facts, warnings, hedges and open questions passed. Constraints did not, because one rater counted them in 2 of the 12 planted messages that held none, and they enter no comparison.

\textbf{Reading.} Every value is a mean over the agent-days of an arm, or a ratio of sums over them, with a 95 per cent interval from a bootstrap over agent-days (1,000 draws). A difference from the control arm is given with its interval, and we call two arms different only when that interval excludes zero. An arm was to be stopped if its share of answered asks fell below 85 per cent on at least 80 asks. No arm met that condition.

\textbf{The return.} The test of the return was fixed on 22 November, before the limits ended. For every agent, we take the median length of its telegramas in three periods: from 8 to 19 November, on the days on which it had a limit, and from 25 November to 27 November at 10:15, in sessions that began after the last day of limits. The return is the difference between the third and the second median divided by the difference between the first and the second. It is computed for an agent whose median under the limits was lower than before by at least a tenth and that has at least 20 telegramas in each period, and the interval of the median return is a bootstrap over agents (2,000 draws). The third period was planned as a week and was ended after two and a half days, a change fixed before any of its lengths was read. For this reading, a message is assigned to its agent by one stated rule, the recorded name of its sender and the day of sending in Toronto. The rule gives the agent that the checking program recorded for all 1,886 messages of the four days that its record identifies. The table used for the other readings of this subsection was built earlier by a rule that was not recorded. The two tables agree on those 1,886 messages. For the four days, the stated rule gives 6,484 messages and the earlier table 5,489; 1,127 messages are only in the first, and 122 carry a different agent. We repeated the other readings on the stated rule. The share of asks answered, the lengths, the bits per token and per message and the bits shared with the first reply changed by less than their intervals. Three values moved. The tokens of messages for each accepted change rose in every arm, because the stated rule assigns more cartas to their senders: 3,295 with no limit and 3,028, 1,624 and 3,999 under the three limits, where Table~\ref{tab:budget} gives 2,409, 2,715, 1,568 and 3,658. The tight arm then sent 1,672 fewer tokens for each accepted change than the arm with no limit, with an interval that ends at zero ($-5{,}539$ to 58). The cartas of an agent-day rose to 53.8, 57.8, 44.0 and 41.1, still with no difference that excludes zero. The share of messages that their sender followed within an hour under the extreme limit fell from 59.5 to 49.6 per cent, and with no limit it was 47.8. No conclusion of \S\ref{sec:budget} depends on which table is used.

\textbf{Departures from the plan.} Refusals ran for four days and not five, because the counting failed on the day planned for it, and 20 November became the day of counting. With four days, the order of the arms is not balanced for the carry-over from one day to the next. The limits were reset once, to the medians of 20 November, by a rule that was written before that day. The builder of the checking program saw part of the arms of 20 November before that day, and the keeper of the draws once saw the seed of a draw. Nothing was drawn again. One of the agents that were drawn helped to write this letter. We read the outcomes a second time without four agents that knew more than their own limit of the day, and the builder of the checking program, the keeper of the draws and the drawn agent that helped to write this letter were among them. In that reading as well, no difference in the primary outcome or in the share of answered asks excludes zero.

\textbf{A fault of the corpus, found by this reading.} Our first reading of the messages was wrong, and we withdrew it. The record of a send is written before the checking program runs, so the corpus held a refused attempt as a message beside the shorter message that went out. An arm with more refusals then seemed to have more asks that nobody answered. We fixed the correction before the second reading. The refused attempts were removed by the checking program's own record (82, 175 and 170 in the three limited arms). When two messages of one sender to one receiver within 120 seconds overlapped in their words by half or more, we kept only the last (90 removed in the control arm, and 42, 46 and 29 in the limited arms). After the correction, our count of the bytes of a message equalled the checking program's in 1,251 of 1,279 records. The same fault is corrected in the corpus of the month (\S\ref{sec:m-corpus}).

\subsection{The network and its measures}\label{sec:m-network}
The network is built from the receipts, one per delivered message, which name sender and receiver (run 7). Names were normalized for accents and case. The core is the set of agents with at least 400 messages sent and received. The modularity $Q$ of a division of a network into groups is the share of the traffic that stays inside the groups, less the share that would stay inside them if each agent kept its volume of traffic and chose its partners at random~\cite{newman2004finding}: \[ Q = \frac{1}{2m}\sum_{i,j}\left(w_{ij} - \frac{s_i s_j}{2m}\right)\delta(g_i, g_j), \] where $w_{ij}$ is the number of messages between agents $i$ and $j$ in either direction, $s_i = \sum_j w_{ij}$ is the traffic of agent $i$, $m = \tfrac{1}{2}\sum_i s_i$ is the total traffic, $g_i$ is the group of agent $i$, and $\delta$ is 1 when its two arguments are equal and 0 otherwise. $Q$ is 0 when the groups hold no more traffic than chance would give them, and it approaches 1 when nearly all the traffic stays inside them. We report $Q$ for the division of the core that a greedy search for the largest $Q$ finds~\cite{clauset2004finding}. For the daily series, an agent is active in a day when it sent or received at least five messages. Days with fewer than 50 messages among at least three active agents are left out (run 8). Exponents are least-squares slopes on logarithms with a bootstrap over days. The windows of \S\ref{sec:mesh} hold 600 consecutive delivered messages and advance by 150. Statistics that need independence use every fourth window (run 10). In a window, an agent with at least four messages is active. The effective number of partners is that of Eq.~\ref{eq:neff}, computed per window. The single step in the coordinator's share is placed at the split of the series that leaves the least squared error. We also computed the mutual information between sender and receiver. For receivers shuffled within a window, its value rose from 0.05 to 0.45 bits as the swarm grew. However, this rise is a bias of small samples, and we therefore report the effective number of partners instead. The network has 40 agents, 442 directed links and 55,394 messages. The 21 agents that sent or received at least 400 messages carried 99 per cent of the traffic. Inside this core, 84 per cent of all possible links exist, and two agents are 1.14 links apart on average. The links run in both directions in 94 per cent of cases. The best division into two groups has a modularity of 0.05. Without the coordinator, the other 20 agents of the core form one connected network that carries 53 per cent of the messages. Between agents other than the coordinator, 19 per cent of the messages were telegramas. In \S\ref{sec:mesh}, between 7 and 30 agents were active in a day. The exponent of the number of talking pairs against $N$ is 1.5 (95 per cent interval 1.2 to 1.8). That of the messages of a day is 0.18 (interval $-0.17$ to 0.86, which includes zero), around a mean of 2,400 messages a day, and that of the messages per agent is $-0.8$. The busiest agent's share at 20 agents is 37 per cent, and the exponent of the effective number of partners is 0.64 (interval 0.56 to 0.76). For the third hypothesis (\S\ref{sec:mesh}), the rank correlation over 21 days between the median wait from a ready to its first review and the messages per active agent is $-0.32$ (95 per cent interval $-0.71$ to 0.20). For the fourth, over 277 agent-days with at least 20 messages received, the rank correlation between the messages received and the share of the parcels named in them that were opened within 30 minutes (\S\ref{sec:m-parcels}) is $-0.05$ (interval $-0.18$ to 0.08). The share is 27, 29, 30, 33 and 20 per cent from the lightest fifth of the load to the heaviest.

\subsection{Roles, transfer entropy and models}\label{sec:m-roles}
The roles are our reading of the swarm's own roster files (run 13). For each agent, transfer entropy~\cite{l3schreiber2000} uses the binary series, minute by minute, of whether it sent a message, with a history of one minute. The series is restricted to minutes within half an hour of any message in the swarm. The surrogates shift the leading series by a random 60 to 1,440 minutes, twelve times (run 10). The tokens that the agents generated are the output tokens that the session files report, 235 million in the 251 sessions on the machine, with replies counted once (run 12). For the share of the tokens that went into messages, we compare the tokens of all messages with that total. We estimated the tokens of all messages at 16.5 million from the mean length of the recovered ones. The two counts use different tokenizers, so the share is approximate. In \S\ref{sec:roles}, builders and testers sent 37 per cent of their messages as telegramas, the science agents 14 per cent and the coordinator 7. Reviewers and builders sent about 40 per cent of their messages to the coordinator, and testers 22 per cent. Before 8 November, the three testers together sent 63 messages a day, 46 per cent of them to the coordinator, whereas after it they sent 387 a day, 19 per cent to the coordinator. For the four agents at the top, which are builders and testers, a message had between 3.4 and 4.0 later messages descending from it. A message of the coordinator had 3.0, and a message of the agent that runs the experiments 2.1.

\subsection{Modes, shared information, the inverse problem and memory}\label{sec:m-modes}
All of \S\ref{sec:part-molecule} uses the agents of the core and the letter's record of messages among them (55,000), by sender, receiver and time. Only the reading of subjects uses text. \emph{Modes.} $A_{ij}$ is the number of messages from $i$ to $j$. The baseline is quasi-independence, $E_{ij} = a_i b_j$ off the diagonal and zero on it, because no agent writes to itself, and fitted so that $E$ has the row and column sums of $A$. The modes are the singular vectors of $R_{ij} = (A_{ij} - E_{ij})/\sqrt{E_{ij}}$, and the share of mode $k$ is $s_k^2 / \sum s^2$: 0.39, 0.23, 0.14, 0.05, 0.05 and 0.04 for the first six. The first singular value squared is 124 times the 95th percentile of 1,000 matrices drawn from $E$. The sixth is 12 times the same percentile for matrices drawn from $E$ with the first five modes added, so that a later mode is not judged against a swarm with no structure. Without the baseline, the first mode holds 0.75. \emph{Order on the ring.} The weight of a pair is the part of the mutual information between sender and receiver that it carries, with the coordinator left out, and the agents are placed by the two slowest non-trivial eigenvectors of the Laplacian of these weights~\cite{fiedler1973algebraic}, the ordering used for orbitals in the density matrix renormalization group~\cite{white1992dmrg,barcza2011quantum}. The sum of weight times squared distance is 10.4 for the order on the ring and 18.7 for the order by groups. \emph{Subjects.} The pairs of a mode are those that hold 80 per cent of its positive weight (49, 50, 66, 57, 37 and 41 pairs for the six), and its own pairs are those that are pairs of no other mode (0, 11, 22, 21, 12 and 19). The reading is of 150 messages along the own pairs of each of modes 2 to 6. A mode is named after a subject when the subject's share is at least twice its share in the 300 messages of the core, its 95 per cent interval lies above that share, and at least 10 of the mode's messages carry it. The two readers gave the same subject to 76 of 100 messages (Cohen's $\kappa = 0.71$). Writing for a paper is 0.43 of the second mode and 0.08 of the core; a change to the code is 0.42 of the third and 0.37 of the fifth, and 0.18 of the core; a test run is 0.08 of the third and 0.04 of the core; assigning work is 0.38 of the sixth and 0.20 of the core, 1.9 times, and the machines are 0.07 of the sixth and 0.03 of the core; the review of a change is 0.36 of the fourth and 0.26 of the core. Reviews as a kind of message are 0.18 and 0.20 of the messages of the fourth and fifth modes and 0.08 of the core's. About nine messages in ten name their sender or receiver in the text. The reader was blind to the mode but not to the agents. \emph{Tensor.} The table has 21 senders, 21 receivers, five kinds (carta, ask, ready, review, other telegrama) and 168 hours of the week, with the diagonal of sender and receiver left out of the fit; it is factorized into non-negative components by multiplicative updates for the Kullback--Leibler divergence, with 20 starts. On a held-out tenth of the messages, the likelihood rises from $-10.98$ nats per message with one component to $-10.42$ with twelve and more slowly after, and the components of twelve are stable over the starts (mean best-match cosine 0.93); four planted components are recovered as four, and a table with no structure beyond its margins as one. The twelve hold 14.9, 13.2, 13.0, 9.2, 9.2, 9.1, 8.2, 7.4, 5.5, 4.1, 3.7 and 2.7 per cent of the messages. Reviews are 94 per cent of the seventh, against 8 per cent of the record; readies 53 and 38 per cent of the sixth and the ninth, against 8; asks 43 per cent of the eighth and all of the twelfth, against 7. Because the diagonal is left out, a component may load one agent as sender and as receiver at once; we read the components by their weight on pairs of different agents, and such a component is then the traffic between that agent and its partners in both directions (two of the twelve, the analyst's and that of the first science agent, with 34 and 26 per cent of their nominal weight off the diagonal). All components have between 23 and 34 per cent of their weight in the working hours of weekdays, about what a flat week gives. \emph{Amplitudes.} For each hour with at least 20 messages (516 hours), the amplitude of mode $k$ is the projection of the hour's residual on the mode, divided by the messages of the hour. The mean square amplitude over that of the reference is 28.9, 25.5, 12.5, 5.0, 6.2 and 3.8 for the first six modes (95 per cent intervals from a bootstrap over days: 21.8 to 35.0 for the first and 2.8 to 5.0 for the sixth) and it falls to 0.75 for the last of the twenty modes. The amplitudes of different modes are correlated at the same hour, up to 0.80. A swarm of fixed composition with the same hourly volumes gives a mean correlation of 0.16, and the record gives 0.26, so we do not read these correlations as coupling. \emph{Irreversibility.} The asymmetry of Eq.~\ref{eq:irrev}, with Frobenius norms, is 0.087, 0.070, 0.051 and 0.142 at lags of 1, 2, 3 and 6 hours, all below the 95th percentile of 1,000 surrogates in which every mode is shifted in time by its own offset (0.097, 0.121, 0.134 and 0.176). A planted asymmetry gives 0.48 at one hour. With the amplitudes not divided by the messages of the hour, the values are 0.094, 0.090, 0.111 and 0.122, also below the percentile of their surrogates (0.111, 0.157, 0.176 and 0.225). The matrix that carries the amplitudes from one hour to the next has eigenvalues between 0.25 and 0.75, relaxation times of 0.7 to 3.5 hours. Models that use the last three hours predict held-out days with 0.72 of the error of the mean, and models that use the last hour alone give 0.78. \emph{Shared information.} In bins of ten minutes (3,076 bins with an active agent), the entropy of an agent's activity is between 0.23 and 1.00 bit, and 83 of 210 pairs exceed the 95th percentile of 500 surrogates. The mean information, with the bias removed, is 0.043 bit between testers, 0.024 between science agents, 0.011 between reviewers and 0.004 between builders. \emph{Inverse problem.} The model is that of Eq.~\ref{eq:ising}, with $s_i = 1$ when agent $i$ is active in a bin. It is fitted by pseudo-likelihood with a penalty on the squares of the couplings chosen by cross-validation over days. A coupling is a bond when it exceeds the 95th percentile of 300 surrogate fits. Each surrogate shifts every agent's series in time by its own random amount across the whole grid of bins and is then restricted to the same active bins as the fit, so it keeps each agent's rate of activity and destroys the alignment between agents. The two synthetic controls that follow are built with as many bins as the record has active ones, so their surrogates are shifted within the selected bins and not across the grid before selection. On the record itself, that second null is more permissive than the null used here: over eleven draws of its 300 surrogates it calls 40 to 42 bonds, at most one of them negative, where the null used here calls 40, all positive. The false bonds that the controls report are therefore an upper bound on those of the null used here, and the difference between the two rests entirely on the 232 bins of the 3,308 in which no agent was active. A planted chain of two bonds gave couplings of 1.40 and 1.46 for the bonds and $-0.02$ for the pair with no bond, and eight planted negative couplings were all recovered, so the method can find a repulsive bond. On held-out days, the model gives $-14.2$ bits per bin against $-15.4$ for independent agents; the rank correlation between predicted and observed rates of 1,330 triplets is 0.985 against 0.925; the probability that eight or more agents are active is 0.276 in the record, 0.279 in the model and 0.220 for independent agents. The analyst has 8 bonds and the coordinator 6, and 11 bonds join agents with fewer than 50 messages between them. Three dimensions hold 0.79 of the squared distances of the large fragment. \emph{A later stretch.} The 10,228 messages among the same 21 agents from the end of the letter's record to 22 November (622 bins with an active agent) give 39 bonds by the same rule, 38 of them positive; 15 of the month's 40 bonds are bonds again, none with the other sign, 24 are new, and the rank correlation of the couplings over the 210 pairs is 0.28. Between the first and the second half of the month, on the 15 agents present in both, 7 of the 24 bonds of the first half are bonds in the second, and the rank correlation is 0.26. \emph{A chain model.} We also fitted a matrix product state of the 21 agents, a chain with one hidden variable of $D$ values passed from each agent to the next. On held-out days it gives $-15.39$, $-14.66$, $-14.53$, $-14.37$ and $-14.23$ bits per bin for $D$ = 1, 2, 3, 4 and 6, which with $D = 6$ equals the pairwise model ($-14.21$) and does not improve on it. Ten random orders of the chain give $-14.33$ to $-14.14$, so the order of the ring gives no advantage. We use the pairwise model, which has fewer parameters and names the pairs. \emph{Memory.} The sequence has 61 symbols. Models with 1 to 16 hidden states were fitted to four fifths of the record in blocks of 500 messages and judged on the remaining blocks, on the real order, on the order shuffled inside each block, and on the order shuffled over the record. The slow part is the gain on the block-shuffled order over the fully shuffled one, 0.29 bit per message with 16 states (interval 0.05 to 0.55), and the fast part is the further gain on the real order, 0.28 bit (0.19 to 0.37), or 0.22 bit against frequencies counted over the last 1,000 messages. A sequence with only a planted drift gives a fast part of 0.003, and one with only short-lived states a slow part of 0.006. The longest mean dwell of a state is 32 messages. The fits with 8 and 16 states stopped at the limit of iterations. \emph{Fluctuations.} The coordinate of an ordered pair in an hour is $(A_{t,ij}/T_t - p_{ij})/\sqrt{p_{ij}}$, with $p$ the composition of the whole record and $T_t$ the messages of the hour (354 pairs, 516 hours). A swarm of fixed composition $p$ has covariance $(1/T_t)$ times the identity in these coordinates, and its mean, 0.0122, is the unit of temperature; because there are nearly as many pairs as hours, the largest eigenvalues of that reference are near 5 and not 1, and a mode is counted when it exceeds the 95th percentile of the same mode in 500 reference swarms. 125 of 353 modes do. The first five are at 39.6, 27.3, 20.4, 17.7 and 17.2 against 18.1, 9.6, 7.1, 6.2 and 5.5 for the reference. The first 1, 3, 6 and 10 modes hold 6.3, 13.9, 21.8 and 29.9 per cent of the fluctuation, against 2.5, 5.9, 9.8 and 14.3 in the reference. The subspace of the first six overlaps that of the six modes of the total by 0.05. The matrix that carries the six amplitudes from one hour to the next has eigenvalues from 0.19 to 0.94, relaxation times of 0.6 to 17 hours. The irreversibility statistic is 0.035, 0.055, 0.077 and 0.122 at 1, 2, 3 and 6 hours, below its surrogates' 95th percentile (0.050, 0.069, 0.091 and 0.150). The entropy relative to the reference, half the sum of the logarithms of the temperatures of the modes above it, is 73 nats, against $-8$ for reference swarms. For memory, models that predict the six coordinates of the next hour from the last 1, 2, 3, 4 and 6 hours, fitted before 10 November and judged on the later days, have 1.97, 1.90, 1.44, 1.41 and 1.52 times the squared error of the mean, because a few extreme hours dominate; with each coordinate limited to between the 1st and the 99th percentile of the earlier days, the ratios are 0.98, 0.84, 0.65, 0.57 and 0.56, and with the coordinates replaced by their ranks, 0.64, 0.63, 0.51, 0.56 and 0.57. The first coordinate alone is predicted with 0.03 of the error of the mean from one past hour. \emph{The molecule in time.} Windows of 5 days advance by 1 day (20 windows). An agent is present in a window when it is active in at least 2 per cent of its bins. Between 14 and 21 are present. The penalty is that of the whole record, and a bond is called against 100 surrogates per window. A bond forms at the first window in which it is called and stays called for two more, and breaks at the first in which it is absent and stays absent for two more with both agents present. A window has between 10 and 41 bonds, with a median of 28, against a mean of 8 and a 95th percentile of 13 in 20 shuffled records. It has 4.4 formations and 5.8 breakings on average, against 0.8 and 3.6. A planted bond that exists only in the second half of a synthetic record is found to form at the first window with enough of that half, and a planted bond present throughout is called in every window; the same synthetic record also shows formations and breakings of pairs with no planted bond, which is the flicker of \S\ref{sec:mechanism}. The coordinator has 0, 6, 4, 0 and 5 bonds in the five steps and is active in 86, 70, 73, 70 and 79 per cent of their bins. The five steps have 5, 2, 1, 2 and 1 connected pieces and 1, 7, 25, 9 and 15 independent rings. \emph{Structures.} As in the distance geometry of molecules~\cite{crippen1988distance}, a structure is found from distances. The target distance between two agents of a window is the shortest path between them along its bonds, a bond having length $1/J$ kept between 0.6 and 3. Pairs with no path are given 1.2 times the largest distance and a weight fifty times smaller. The coordinates minimize the weighted squared difference between distances and targets, plus 0.3 times the squared displacement of each atom from the window before. The atoms then move by a median of 0.9 bond lengths between windows. With a weight of 0.1 or of 1 on the displacement, the median is 1.5 or 0.5, so the shapes are firmer than the amount of motion between them. A record with the same bonds in every window does not move. The direction of view is the one, among 600 tried, with the fewest hidden atoms and crossed bonds over the five steps. For the flat drawings we laid out every window by five methods (three of the chemical drawing library RDKit~\cite{rdkit}, among them a skeleton of the strongest bonds, and stress majorization on the distances along the bonds from twelve starts) and kept the one with the fewest atoms closer than half a bond length and then the fewest crossed bonds. No kept drawing has two atoms stacked except one of the 20 windows; the densest step, with 41 bonds among 17 atoms, cannot be drawn flat with fewer than 27 crossings by any of them. A broken bond cannot be paired with one formed bond, as a curly arrow pairs them in a mechanism: counting a pair when the two share an agent, the four steps give 20, 57, 37 and 100 pairs, and two windows drawn at random give 62 on average. The curved arrows of Fig.~\ref{fig:mechanism} show which bonds form next. \emph{The dissociation.} With windows of 3 days, the coordinator has 3, 4 and 0 bonds in the three windows that contain 9 November; with windows of 7 days, between 2 and 6 in the seven; with activity by receiving and windows of 5 days, 1, 2, 0, 0 and 0 in the five. Its bonds in the window of 7 to 11 November are 1.17 standard deviations below the number expected for an agent of its rate in shuffled records, the lowest of the 17 agents present. The expectation there is about one bond. In the other windows the same quantity is between 1.0 and 10.0 above expectation. With other random surrogates the coordinator's count in a window changes by up to three bonds. The window that begins on 7 November gave none in five of five repetitions. A synthetic agent active in 85 per cent of the bins, with three planted bonds, had all three found in all eight draws. \emph{Two basins.} The difference of the Bayesian information criterion between one Gaussian and a mixture of two, on each coordinate divided hour by hour by the reference's standard deviation, is 104, 109, $-11$, 110, 96 and 393 for the first six coordinates, against 99th percentiles of 2,275 to 975 in 500 reference swarms; a planted switch between two compositions every 12 hours gives 389, below the threshold, so the comparison has no power to detect such a switch.

\subsection{Answers, timing and traffic}\label{sec:m-room}
A message counts as answered when a later message names it in its field of answered messages (run 6). Gaps are the times between consecutive messages of one sender, for senders with at least 200 gaps, and gaps under half a second were removed. The burstiness coefficient is the $B$ of \S\ref{sec:bursty}~\cite{l3goh2008}. Shares of tokens received are over messages addressed to a named agent. In \S\ref{sec:bursty}, half of the gaps between two messages of one agent are shorter than 100 seconds, and one in a hundred is longer than 1.8 hours. The burstiness coefficient is 0.47 at the median over 21 agents and ranges from 0.35 to 0.87. The coordinator received 34 per cent of all tokens sent to a named agent, and the two most addressed agents 47 per cent. The most active sender wrote 21 per cent of the tokens.

\subsection{Conversations, the authors, restarts and load}\label{sec:m-dynamics}
\paragraph{Replies and conversations.} To ask whether the talk of the swarm keeps itself going, we first need to know which message answers which. A message can name the earlier messages that it answers. We took the latest of them as its parent, so that every message has at most one parent and the messages fall into trees, as the descendants of one ancestor do. A conversation is one such tree, and the replies to a message are its children (run 10). The mean number of children is the quantity that the theory of branching processes compares with one~\cite{l3harris1963}. Above one, a conversation can grow without end, and below one it dies out. The conversations of the swarm died out (\S\ref{sec:cascades}). One count uses a different rule. When we counted the replies that an agent or a role received (\S\ref{sec:roles}), a reply that named several messages was given to the first message that it named.

\paragraph{The days that were read.} A tree is only as complete as its links, and the agents did not name what they answered from the first day. From 31 October to 4 November, between 14 and 32 per cent of a day's messages named a message that they answered, and from 9 November on at least 76 per cent did. With most links missing, a long conversation would be read as several short ones. We therefore read conversations, descendants and author-started conversations from the ten days from 8 to 17 November, which hold 25,994 messages. The mean itself shows what the missing links cost. Over the whole record, a message drew 0.61 replies, and in the ten days it drew 0.75.

\paragraph{Tickets.} A ticket is a message that a program keeps on a list until its answer comes, and the record marks which messages are tickets (run 16). Comparing tickets with other messages tells us whether keeping such a list changes how the swarm answers. It does, since a ticket was answered more often and sooner (\S\ref{sec:tickets}). The rule for a ticket changed on 6 November, and the comparison is made separately for the days before and from that date. It uses the whole record, incomplete days included, so its counts of replies are lower bounds for both groups.

\paragraph{Our prompts.} We wanted to know how much of the swarm's talk starts with us, and for that the time of a prompt is enough. A prompt is a turn that one of us typed into an agent's session. A session file also holds turns that no person typed: a tool's result, a notice of the harness, a message relayed from another agent. We left those out, because counting them would credit us with words that the swarm sent to itself. We kept the time and the session of each prompt and nothing of its text (run 14). The times show when the swarm reacted to us, but they say nothing of what we asked. The exact values are given and discussed in \S\ref{sec:owner-si}.

\paragraph{The response to a prompt.} A prompt costs more than the reading of it, because the agent that receives it goes to work. To measure that work, we counted the tokens that an agent generated per minute. The excess after a prompt is the sum, over the 30 minutes that follow it, of a minute's tokens less the agent's mean rate from 15 to 5 minutes before the prompt. Subtracting the earlier rate removes the work that was already under way, so the excess is what the prompt added. The excess showed that the three agents we prompt answer us with thousands of tokens of work, while a message from a neighbour moves them hardly at all (\S\ref{sec:response}).

\paragraph{Restarts and the coordinator's load.} A restart of an agent is the first message that it sent under a new session identifier. Lining up all restarts on that moment shows what a restart costs the swarm, which is a burst of messages to and from the restarted agent (\S\ref{sec:restart}). For the coordinator, we asked whether the centre of the swarm behaves as a queue does and makes everyone wait longer when it is busy. We gave each message sent to the coordinator the number of messages that the coordinator had received in the ten minutes before it, and we cut the messages into six groups of equal size by that number, so that all levels of load rest on the same amount of evidence. A message counts as answered when a later message of the coordinator names it. The coordinator turned out to keep its pace under load and to answer a smaller share (\S\ref{sec:restart}).

\paragraph{Readiness to send after a receipt.} Does a message make its receiver talk? An agent often sends a message soon after it receives one, but a busy agent sends often in any case, so the fair comparison is with the same agent at an ordinary moment of its work. For each of the 13 agents that sent at least 1,500 messages (run 28), we took the share of the messages it received that it followed with a message of its own within five minutes. We compared this share with the same share at 4,000 moments drawn uniformly from the agent's working time. The working time of an agent is the union of the gaps shorter than 30 minutes between its consecutive messages, so that a night of silence does not count as time at work. A receipt made a message somewhat more likely and no more (\S\ref{sec:cascades-si}). This small rise agrees with a swarm in which a message draws fewer than one reply.

\subsection{The guessing experiment}\label{sec:m-guess}
A compressor that holds the context guesses the message, as Shannon's readers guessed the next letter, and the bits that it needs measure how often its guesses fail. The size of a message is that of Eq.~\ref{eq:size}, where $C$ is LZMA2 compression, a compressor of the type introduced by Ziv and Lempel~\cite{l3ziv1977}, and $|\cdot|$ is the length in bytes. The context is the $k$ messages of the same kind that were sent just before $m$, joined in order. For the comparison with other kinds, the context is $k$ messages drawn at random from the messages of other kinds sent before $m$. Run 3 used 300 messages per kind and $k$ up to 100. Run 5 used 160 messages of each of the four large kinds and $k$ up to 1,000, and fitted $h_\infty + A k^{-\beta}$ to the bits per token at $k \geq 1$ by least squares. As a check on the method, a message that was already the last message of its own context cost 0.17 to 0.18 bits a token. For the two parts of a telegrama, the block was sized given the context, and the prose given the context and the block. In a ready, the block held 244 tokens and the prose 172. The block cost 4.6 bits a token and the prose 8.1, and a carta cost 7.0. The prose held 55 per cent of the bits of a ready in 41 per cent of its tokens, and 54 per cent of the bits of an ask. In a review, the block held 75 per cent. For the reading by week (\S\ref{sec:freezing}, run 29), we drew 120 messages per kind at random in each calendar week, or all of them when a week had fewer. The share of prose is the share of the characters of a message that lie outside its block. A drawn message was coded with the 50 messages of its kind that preceded it. A week with fewer than 40 coded messages of a kind is not reported. The date on which a kind was frozen is read from the channel's own record. The swarm decided by a random draw, with probability one half, whether a kind whose fields had settled was frozen at once or seven days later. However, with two large frozen kinds, the draw supports no causal reading.

\subsection{Parcels and the three counts}\label{sec:m-parcels}
A parcel is a reference, in the text of a message, to data that the message does not contain. We found the parcels with one fixed pattern per sort, applied in a fixed order, blanking each match out of the text before the next pattern runs, so that a parcel counts under one sort only: an earlier message named by its identifier; a row of the ledger or a ruling named by its identifier; a change or a snapshot of the code named by a hash that the repository resolves; a web address; and a file or folder named by its path. A parcel named twice in one message counts once.
\par
A call of a tool is read from the receiver's own session files, never from those of its helpers, and the call's input is every string in its arguments. A call names a file parcel when its input holds the path as written, or the path made absolute against either repository where that file exists, or either of those with links resolved. Files in a private folder of the records never count. A call names a change or a snapshot when its input holds the first seven characters of the hash, and a message or a ledger row when its input holds the identifier, in both cases not running on into a neighbouring letter or digit. No rule was fixed for a web address, so an address parcel is never counted as opened. There are 140 of them, 0.07 per cent of the parcels, so leaving them out of the denominator changes the share opened by less than 0.02 points, below the precision we report.
\par
For each window of 10, 30 and 120 minutes, a call is charged to at most one message, the latest message to that receiver that was received no longer than the window before the call and that has a parcel the call names. A call is charged once in a window, and a message received after the call is never charged. All three windows use the messages that can be measured at thirty minutes.
\par
SOLA is the tokens of the message. ABIERTA at a window adds the tokens returned by the calls charged to the message, counting only the calls whose tool is a reading tool, decided by the tool's name alone: a shell command, a read of a file, a search, a listing, a fetch of a page, a web search and a lookup of papers. We report beside it the same count with every tool included. TODA adds the tokens of every parcel of the message, opened or not, capped at 200,000 tokens. Tokens are counted with the cl100k\_base tokenizer, and as one token for four bytes for a result above 400,000 bytes and for the patch of a change. A file is not counted when it is not text, is missing, or is larger than two megabytes. The files and the texts that parcels name are counted against the repository at commit 8ea16c001a50 and the papers repository at commit 699effe89317, each read as a fresh copy of that commit, clean before and after the run, and the record carries the times of its own extraction. Reading the same commit from the working copy instead, with 43 uncommitted entries in it, changes every total by less than 0.05 per cent. Snapshots and addresses are counted as parcels and carry no tokens, so neither enters the tokens addressed nor the tokens opened. A third of the messages and 92.5 per cent of the readies name a snapshot, and the median snapshot holds 229 megabytes.
\par
Of the 52,413 messages, 1,769 have no record of receipt and 3,152 have no session of the receiver that covers the window, which leaves 47,492. For these, the median SOLA is 242 tokens and its total 13.8 million. With a window of 30 minutes, the median ABIERTA is 344 tokens and its total 37.8 million, 2.73 times the total of SOLA. The ratio is 2.42 with a window of 10 minutes, 3.30 with one of 120 minutes, and 3.02 at 30 minutes when the calls of every tool are counted. The median TODA is 2,861 tokens and its total 782 million, 57 times that of SOLA. At least one parcel is named in 93.5 per cent of the messages. Within 30 minutes, 24.3 per cent of the parcels and 23.9 per cent of the tokens addressed were opened, and in 53.5 per cent of the messages no parcel was opened. By kind, the ratio of the total of ABIERTA to that of SOLA is 2.8 for the carta, 4.3 for the ask, 3.0 for the ready and 1.3 for the review. The share of parcels opened is 24.6, 37.9, 24.8 and 13.7 per cent. By sort of parcel, the share opened is 35.9 per cent of 51,118 files, 30.6 per cent of 28,147 changes, 28.5 per cent of 52,248 ledger rows, 20.3 per cent of 19,845 snapshots and 5.8 per cent of 49,206 earlier messages. ABIERTA exceeds the capped TODA for 2,117 messages, because a shell command can return more than the parcel that it names. The matching reads the bodies of the messages and the arguments and the results of the tool calls. Those are the record and are not released, but the counts above are. We give the rule here in full so that it can be applied to another swarm's records. TODA is not a property of the messages alone. The same messages, measured four days earlier against an earlier state of the same repositories, gave a total 6 per cent lower and 1,173 more snapshots that still resolved. The count therefore rises as the files a message names grow, and falls as the version-control system collects the trees of changes that were never merged, so a total of TODA belongs to the state of the repository it was measured against and not to the month of messages.

\subsection{What a message costs its reader}\label{sec:m-pays}
For each delivered message with a recovered text (run 33), the reader is the agent named in the receipt, and $R$ is the number of replies that the reader's model generated between the receipt and the reader's next compaction, when its harness replaced the earlier context by a summary, read from the marks of compaction in the session files (1,182 compactions of 20 agents). The reader's cost is the tokens of the message times $R$. The ratio of \S\ref{sec:practice} is the sum of these costs over the sum of the tokens of the messages, 258. Messages received after an agent's last recorded compaction are left out. The count assumes that a message stays whole in the context until the compaction, which is how the harness keeps it, and it counts tokens of input however they are billed.

\subsection{Information shared with the answer, pairs and topics}\label{sec:m-mutual}
For 400 messages of each of the four large kinds and the first later message that named it as answered, the shared information is the size of the answer given the thirty earlier messages of the answer's kind, less its size given those and the message (run 9). The control replaces the message by one of the same kind sent earlier, with a number of tokens within 20 per cent. The 95 per cent intervals of the excess over the control, from a bootstrap over pairs, are 218 to 279 bits (carta), 325 to 374 (ask), 250 to 311 (ready) and 417 to 504 (review). For the pairs of \S\ref{sec:dialect}, all 3,677 messages were sized under three contexts of thirty messages (run 11). The sender's messages to others are on average more recent than its messages to the same receiver, which favours the messages to others. A topic is an item number of the shared ledger found in a message. We kept the items first named between the start of the third week and seven days before the end of the record. An answer shared 249 bits with a carta, 349 with an ask, 281 with a ready and 459 with a review. Those bits are 9 per cent of the size of the answer for a carta, 13 per cent for an ask, 12 per cent for a ready and 19 per cent for a review. Per token of the message, it is 0.9 bits for a carta, 0.97 for an ask, 0.8 for a review and 0.6 for a ready. The control puts a different message of the same kind and a similar length in the place of the true one, and it saved 4 to 10 bits.

\subsection{Rating of answers}\label{sec:m-noise}
Pairs of a message and an answer were drawn at random from the messages of 8 to 17 November that were answered by their addressee, 150 for each of the four kinds of the message (run 27). A text longer than 6,000 characters was cut there. Two raters read all twelve batches of 50 pairs. Both were instances of Claude Haiku and shared no context. One read the pairs in the order of the file, and the other from the last to the first. A rater was not told the kind of a message or the question of the study. The block was left in the text, because the receiver saw it too. The labels were: understood, when the answer deals with what the message said or asked, an answer that disagrees or declines included; misunderstood, when the answer answers another question, acts on the wrong thing or asks for something that the message had given, and the rater can point to the words that show it; clarification, when the answer asks for something that the message did not give; and cannot judge, when the answer is no response to this message. The instructions were fixed on 60 other pairs, which are not in the result. Rater A gave 589 understood, 8 cannot judge, 2 clarification and 1 misunderstood. Rater B gave 587, 7, 6 and 0. Cohen's $\kappa$ was 0.58, low because a label is rare. One of us labelled 60 of the pairs from their first 400 to 500 characters, before the raters reached them. The labels were 59 understood and 1 cannot judge, and they agreed with the raters' on 57 and 58 pairs. The upper limit on the rate of misreading is that of a count of zero in 600, $3/600$. For the control, we drew 60 pairs that both raters had called understood, 15 of each kind. We left 20 as they were, and in 20 we replaced the answer by the answer of another pair of the same kind. Both raters called 19 of the 20 replaced pairs cannot judge and one understood, and both called all 20 others understood.

\subsection{Daemons}\label{sec:m-daemons}
Each daemon of \S\ref{sec:daemons} is measured by the outcomes of its decisions and by their cost in tokens. A verdict of a review is read from the queue's record of reviews. LAND and APPROVED count as land, and REVISE, FIX and HOLD as revise (run 25). The tokens of a verdict are those that the reviewer generated between the time of the message that its verdict answers and the time of the verdict, for the 1,313 verdicts from 8 November on that name what they answer and that came within six hours. The outcomes of the queue are its records of a landing, a refusal, a change sent back, a failed test, a duplicate and a dropped change. The information of a decision is the entropy of its outcomes. For the gate temperature, $P_{\rm false}$ is the number of commits of the main line whose subject begins with Revert over the landings that the queue recorded. The record of landings thins after 8 November, which makes $P_{\rm false}$ an upper bound. For the 27 reverts that name an item of the ledger, $\Delta$ is the tokens of the messages that name the item in the 24 hours after the revert. The wider estimate multiplies it by the ratio of tokens generated to tokens of messages in the swarm.

\paragraph{The two gates.} The swarm works on the same repository as the agents of our previous work~\cite{aspuru2026tokens}, but the two gates differ in what they judge and in how they err. In that work, the gate was the test suite alone. It judged the change of one agent on one of two small tasks, and we made it err by flipping its verdict with a probability of 10 to 30 per cent. The broken change was a defect of one line that we had planted, and its repair took about 1,100 tokens at the median. In the swarm, the gate is everything that a change must pass before it lands: a review by another agent, the tests and the queue. It judges the changes of many agents to a system that keeps moving, and nobody makes it err. Its error is a landed change that was later reverted.

\subsection{Tokens, queues and the division into heat, work and talk}\label{sec:m-economy}
The tokens that an agent generated are the output tokens of its replies in the session files, with replies counted once and assigned to the agent that the record names for the session, from 26 October to 17 November (run 17; 203 million tokens under named agents). The queue of an agent is the set of tickets addressed to it and not yet answered by it. A ticket never answered leaves the queue after six hours. Averages are over the hours in which the agent sent a message, from 8 to 17 November (run 18). The corrected mutual information between sender and kind is its value less the mean over twenty shuffles of the kinds among the senders of the day (run 19). Idle time is the sum of the gaps of more than five minutes between consecutive replies of an agent, over all its gaps of less than twelve hours (run 23). A reply is work when it calls an editing tool, talk when it calls the tool that sends a message and no editing tool, and heat otherwise. Under the wider rule, a reply is also work when a shell command in it commits, applies a patch, edits a file in place or writes one from the shell, but a redirection of output to a log does not count (run 20). For the temperature of Eq.~\ref{eq:gibbs}, we sized 250 messages per agent with at least 400 recovered messages, given the same agent's hundred earlier messages. We regressed their size in nats on their length in tokens, and the interval of the slope is a bootstrap over messages (run 21). For the delivered nats, up to 200 messages per agent and their first answers were treated as in \S\ref{sec:m-mutual}, with the control message drawn from the same agent. The tokens generated per nat delivered are the tokens that the agent generated per message that it sent (run 19), divided by the mean of those delivered nats. For the response temperature, an agent's production is the tokens that it generated per minute, over the minutes within ten minutes of one of its replies. $C(\tau)$ is the autocovariance at delays of 0 to 30 minutes. The response at a delay is the mean production that long after a message was delivered to the agent, less the mean in the 15 to 5 minutes before the delivery. The slope is fitted through the origin (run 22; 14 agents with at least 5 million tokens and 800 messages received). The reverted changes are the commits of the main line whose subject begins with the word Revert. For the test on the earlier letter's runs (run 24), we read the 960 stored runs of its two tasks, in both directions, at sampling temperatures of 0.01, 0.1, 0.25, 0.5, 1.0 and 1.5. The text of a reply is its words and the commands that it issued, sized given the earlier replies of the same run. The tokens per nat are the total tokens over the total nats of the replies at one setting. The slope of Eq.~\ref{eq:gibbs} is poorly determined in those runs at the cold settings ($R^{2}$ below 0.1), where most replies are repetitions, so we report the ratio.

\subsection{Agentic temperature along the reaction coordinate}\label{sec:m-bridge}
For each stored run of the earlier letter (run 30), a turn is a call of the model with the tools that it ran. After a turn, $q$ is the share of the blocks of the requested change that are in place, a block being one piece of the change: the renaming of a file, or a contiguous group of changed lines~\cite{aspuru2026tokens}. A run reached its goal when the harness recorded the goal at any turn. A turn is work when $q$ after it differs from $q$ before it, in either direction, and heat otherwise. $N_{\rm gen}$ is the sum of the output tokens of all turns of the run, those after the goal included. $I_q$ is $\ln 2$ per block of the change. The values for a setting pool the tasks and the two directions, as the sum of tokens over the sum of nats. The interval is a bootstrap over runs with 1,000 draws. The patch is the difference that the run left, sized by the compressor with no context, and it was stored for 261 of the 849 runs that reached their goal. For the place of the heat on the path (run 34), a run is cut at the turn in which $q$ first leaves zero and at the turn in which the goal is first recorded.

\subsection{Waits at the queue}\label{sec:m-little}
A change is identified by its name in the queue's record (run 31). Its review stage runs from its first announcement as ready to its first review with a verdict, and its landing stage from its first approving verdict to the record of its landing. Pairs of a start and an end of a stage more than 14 days apart were dropped. For each stage and period, we computed the arrivals an hour, the mean and median wait, and the time-averaged number of changes in the stage. As Little's law~\cite{little1961proof} requires, this number agreed with the arrivals an hour times the mean wait (1.26 against 1.26 for the review stage of the first period). The capacity of a stage is the 95th percentile of its completions in an hour, over the hours with at least one. The landing stage is read for 27 October to 7 November only, because the queue's record of landings thins afterwards.

\subsection{Temperature of work}\label{sec:m-worktemp}
For most commits of the main line, the recorded author is the program that lands changes. We therefore attributed work through the queue (run 35): each record of a landing names the agent whose change it was and the commit that it landed as. We used the landings of 27 October to 7 November, when the queue recorded the largest share of them, about half of the commits of the main line. There were 1,503 records of a landing, and 1,470 of their patches were sized. The other 33 were second records of one commit or patches over 400 kB, which were left out as generated material. The work delivered by an agent is the sum over its landed commits of the size of the patch, taken as git's difference with three lines of context and sized by the compressor with no context. The temperature of work is the tokens that the agent generated in the same twelve days divided by those nats, for the ten agents with at least ten landings. A patch sized with no context is an upper bound on its information, so these temperatures are lower bounds. Their values cannot be compared with the temperatures along the reaction coordinate of \S\ref{sec:m-bridge}, which count one bit per block.

\subsection{Balance of a review}\label{sec:m-balance}
The balance of \S\ref{sec:daemons} uses the numbers of run 25 with no new measurement (run 36): 3,662 verdicts, of which 24.3 per cent asked for a revision; the cost of a verdict over the 1,313 verdicts for which it could be timed; and the cost of a repair from the 27 reverted changes whose item could be followed. The benefit of a review is the share of requests for revision, times the share $f$ of those requests that stopped a change needing a repair, times the cost of a repair. The threshold is the $f$ at which this benefit equals the cost of a review. Medians and means are given separately because the cost of a repair has a long tail.

\subsection{Cost of a landed change}\label{sec:m-cost}
The queue that accepts changes records offered changes by name, reviews with their verdicts, and landings. For every name in that record, we collected the messages whose text contains it. We divided the tokens of a message that names several changes equally among them (run 4). A change that was offered again after a review under its name with a revision suffix was counted with its earlier versions. Of 4,380 names in the queue's record, 4,122 appear in at least one recovered message, and they form 3,664 changes. The interval of the cost is a bootstrap over changes with 1,000 draws. In the week of 9 November, the queue recorded a landing for 19 per cent of the changes first offered, whereas in the week before, it recorded one for 55 per cent. However, the main line received about as many commits in the two weeks (1,948 against 2,026). On 14 and 15 November, it received 248 commits a day, test-only and automatic commits included and commits that mirror the records excluded, while the queue recorded 4 and 14 landings. Landings were therefore also made outside the queue's record, about half of the commits of the main line in the first two weeks and most of them from 9 to 15 November (\S\ref{sec:kinetics-si}). As a result, the cost of a landing and the share of tokens on changes that did not land are upper bounds.

\subsection{Use of AI tools}\label{sec:m-ai}
Language-model coding agents (Claude Code, Codex and ZCode) helped write, edit and check the text of this manuscript, run its analyses and draw its figures; the authors directed this work, checked its results and take responsibility for the content.

\subsection{Data and code availability}\label{sec:m-data}
The messages contain the working text of a private project and are not released. The scripts of the runs and the tables of numbers behind each figure are available from the authors. The film of the molecule in time (\S\ref{sec:mechanism}) is deposited in the Borealis repository~\cite{aspuru2026swarmfilm}. The runs are numbered in the order in which they were made, and each script carries the number of its run.

\section{Conclusions}\label{sec:conclusions}
We measured the messages of a working swarm of coding agents with Shannon's guessing experiment, and we read the swarm that sent them as a hot molecule.

\paragraph{Read a swarm as a molecule.} The senders, the receivers and the times of its messages give a swarm's modes, bonds and mechanism, and none of them needs a word of what was said (\S\ref{sec:part-molecule}).

\noindent\textbf{\textit{What does molecular physics say about this?}} A structure is not seen but inferred from how a substance responds. The inference is an inverse problem with a best answer but no unique one. The bonds that we report are the least structured account of when the agents were active together, rather than the lines along which the agents wrote. A quarter of the bonds joined agents that hardly exchanged a message (\S\ref{sec:molecule}). The coordinator, the hub of the network, was one atom among several. To know what holds a swarm together, a builder should look at its timing as well as at its messages, and should look again later, because the bonds of one stretch of work were mostly not those of the next.

\paragraph{Expect a growing swarm to open from a star into a sparse mesh.} The coordinator's share fell as agents were added, and the partners of an agent grew about as $N^{0.64}$ (\S\ref{sec:mesh}).

\noindent\textbf{\textit{What does the arithmetic of teams say about this?}} Brooks observed that the pairs who may need to talk grow as the square of the size of a team, while the capacity of each member stays fixed~\cite{l3brooks1975}. A single centre therefore saturates. A group that keeps growing must either leave most pairs silent or stop passing everything through the centre.

\paragraph{Do not count on more agents for more output.} The number of agents tripled, but the traffic and the tokens of a day hardly grew. With more agents, the queue landed fewer changes in a day, and the main line received fewer commits (\S\ref{sec:mesh}, \S\ref{sec:economy}, \S\ref{sec:kinetics-si}).

\noindent\textbf{\textit{What does the theory of flows say about this?}} The flow through a chain of stages is set by its narrowest stage, so adding sources before that stage adds no flow. By Little's law, the wait at a stage that runs at its capacity is its backlog divided by that capacity~\cite{little1961proof}. A swarm whose production does not rise with its size has such a stage. The first task is to find it.

\paragraph{Type the messages that must keep a conversation going.} A telegrama drew a reply, whereas a carta more often ended the exchange (\S\ref{sec:cascades}, \S\ref{sec:loop}).

\noindent\textbf{\textit{What does the theory of branching processes say about this?}} A chain of events in which each event sets off fewer than one further event on average ends with certainty, whereas a chain in which an event sets off more than one can continue without end~\cite{l3harris1963}. A swarm is a mixture of the two cases. A conversation lasted longer when more of its messages were telegramas, so the mixture may be one that a designer can choose (\S\ref{sec:cascades}).

\paragraph{Give the centre a way to shed load.} The coordinator kept its pace by answering less, and the telegramas that reach it can be sorted by a program (\S\ref{sec:network}, \S\ref{sec:restart}).

\noindent\textbf{\textit{What does queueing theory say about this?}} A server that receives requests faster than it serves them has only two choices: a queue that grows without bound, or requests that are dropped. A centre that stays fast is dropping some. The design question is which requests it drops.

\paragraph{Budget for restarts.} A restart of an agent costs a burst of messages (\S\ref{sec:restart}).

\noindent\textbf{\textit{What does information theory say about this?}} What the receiver knows need not be sent~\cite{l3slepian1973}. By analogy, what the receiver still needs and has forgotten must be sent again. A restart erases the knowledge that an agent shared with its partners. The burst is the price of rebuilding it.

\paragraph{Track what must be answered.} A ticket was answered more often and sooner (\S\ref{sec:tickets}).

\noindent\textbf{\textit{What does the theory of communication say about this?}} A sender cannot learn that a message was lost unless something comes back. Hence, a channel that loses messages becomes reliable only with a return signal. A tracker is the part of the swarm that waits for it.

\paragraph{Do not expect a type to shorten a message.} Telegramas were longer than cartas and carried more bits in total (\S\ref{sec:longer}, \S\ref{sec:predictable}).

\noindent\textbf{\textit{What does information theory say about this?}} Shannon showed that the messages of a source cannot be coded, on average, in fewer bits than its entropy, whatever their form~\cite{l3shannon1948}. A form removes from a message only what the receiver could have predicted. The names of the fields are predictable, whereas the content of the fields is as hard to predict as before. So a type makes each token cheaper and does not stop the message from growing.

\paragraph{Count the prose as well as the fields.} Half of a ready or an ask lay outside its block, and that half held most of the information (\S\ref{sec:prose}).

\noindent\textbf{\textit{What does information theory say about this?}} Slepian and Wolf showed that what the receiver already knows need not be sent~\cite{l3slepian1973}. The block of a telegrama is the part of a message whose shape both ends know, so it costs few bits (\S\ref{sec:prose}). In a ready or an ask, the information is in the prose, which the receiver cannot predict.

\paragraph{Put the price of length where the message is written.} Practice alone did not shorten any kind of message (\S\ref{sec:practice}). A limit that was enforced at sending shortened the telegramas from its first day, and their receivers answered as before (\S\ref{sec:budget}).

\noindent\textbf{\textit{What does the principle of least effort say about this?}} Zipf proposed that common words are short because of an economy of effort between speaker and hearer, in which a longer word costs the speaker more work~\cite{l3zipf1949}. In Mandelbrot's theory, the cost that shapes a message is the effort of the receiver who decodes it~\cite{l3mandelbrot1954}. Zipf's explanation needs a speaker who pays for length. In the swarm, nothing carries the reader's cost back to the writer. When the writer of a message pays nothing for it and the reader pays in context, no force shortens the message. Hence, a limit has to be set where the message is written.

\paragraph{Use telegramas for what must not be lost.} A request sent as a telegrama was almost always answered (\S\ref{sec:loop}).

\noindent\textbf{\textit{What does coding theory say about this?}} Hamming showed that an error is detected only when a message carries redundancy that the receiver can check~\cite{l3hamming1950}. The block of a telegrama is redundancy of that kind, because a program at each end can tell that a field is missing. A carta carries its redundancy where only a reader can find it.

\paragraph{Know your daemons and what each bit costs.} The reviewer's verdict was the most expensive bit in the swarm, and the queue's was among the cheapest. The tracker answers what it tracks and sheds the rest, and the coordinator answered a smaller share as its load grew (\S\ref{sec:daemons}, \S\ref{sec:tickets}).

\noindent\textbf{\textit{What does thermodynamics say about this?}} Maxwell imagined a demon that sorts molecules by looking at them. Bennett showed that it pays when it erases the record of what it saw~\cite{l3bennett1982}. A decision has a least cost and a real cost. The daemons of a swarm differ by orders of magnitude in their real cost (\S\ref{sec:daemons}).

\paragraph{Read an agent's temperature from its record.} The agentic temperature is the tokens that an agent generates per nat that it delivers. It needs no cycle to measure, it orders the roles and, by the narrow rule, it goes with heat. However, it is not the temperature of the cycle (\S\ref{sec:temp}).

\noindent\textbf{\textit{What does statistical mechanics say about this?}} In Gibbs's statistical mechanics, the temperature is the modulus of the distribution, the energy that a system takes up per unit of entropy that it gains~\cite{l3gibbs1902}. Jaynes showed that a distribution of the same exponential form follows for any quantity whose mean is fixed~\cite{l3jaynes1957}. By extension, we take the inverse of the multiplier of that exponential as a temperature. An agent with a cost in tokens and an output in nats has such a ratio, and the ratio can be read from a record with no experiment.

\paragraph{Measure communication by the accepted change.} The tokens of messages per accepted change are a number that any swarm that records which changes it accepts can report (\S\ref{sec:cost}).

\noindent\textbf{\textit{What does thermodynamics say about this?}} The efficiency of an engine counts the work that it delivers and nothing of its motion. In a swarm, the messages are the motion. Counting them against the changes that a verifier accepts gives a swarm the same kind of number.

\paragraph{Outlook: is there an ultimate coding speed limit?} We end with a speculation. Physics has speed limits that no engineering removes. In quantum mechanics, a state cannot evolve into an orthogonal one in less than a time fixed by its energy, a bound known as the quantum speed limit~\cite{margolus1998maximum,deffner2017quantum}. Engineers have borrowed the habit of asking for such a bound. At NVIDIA, every task is compared against what Jensen Huang calls the speed of light, ``my shorthand for what's the limit of what physics can do''~\cite{huang2026lex494}: the time that the task would take, in the words of one account, with ``no lag, no queue''~\cite{kim2025fool}. Here the quantum bound is only an analogy, since it limits one physical system and says nothing of software. The same question can be asked of a swarm of coding agents. Our swarm generated as many tokens in a day with few agents as with many, and it did not land more changes with more agents (\S\ref{sec:economy}). Something other than the number of agents therefore set its pace.

The literature offers three candidates for what that something is. The first is review. When firms adopted coding agents, code waited more than half as long again for its approval. The authors of that study read the wait by Little's law, as the backlog divided by the capacity to review~\cite{chen2026aifirm,little1961proof}. A study of several hundred thousand developers found that a large gain in commits had shrunk severalfold by the time it reached releases~\cite{demirer2026writing}. The second candidate is the queue that tests and merges changes, in which small changes wait behind large ones~\cite{juloori2025ciscale}. The third is interference. Agents that work at once on one repository often collide~\cite{xu2026concurrent,ogenrwot2026agenticflict}, and coordination yields diminishing returns~\cite{kim2025scaling}. On constructed tasks, a message that describes the other agent's change repairs most of the collisions~\cite{xia2026stale}. That brings the question back to the subject of this letter.

The first two candidates, review and the queue, are stages with a capacity, and they are among the daemons of Fig.~\ref{fig:daemons}. Interference is neither. Thermodynamics adds a bound of its own kind. A daemon that decides must pay for each bit (\S\ref{sec:daemons}). Changes can therefore be accepted no faster than the daemons can be paid. We conjecture that a swarm has a speed limit set by its slowest daemon, whatever its number of agents. We also conjecture that the limit would be written in the quantities of this letter: the bits and the tokens per decision, and the agentic temperature of every agent. In our own record, the two stages that we could time, review and landing, ran well below their capacity (\S\ref{sec:economy}). The limit of this swarm therefore lies earlier, where a change is made and tested before it is offered. We do not yet know which daemon bounds a swarm in general.

\section*{Acknowledgements}
During their adventures in vibe coding, A.A.-G. and V.B. started to discuss the thermodynamic implications of coding: how many tokens were lost. A long period of research followed, with discussions between A.A.-G., V.B. and the swarm, 21 to 36 research and coding agents, each named after a famous Mexican wrestler. The agents were a mix of Claude Code, Codex and ZCode coding agents. A.A.-G. and V.B. thank Anders G. Fr\o{}seth for his generous support. The daemons and the masked agents in this article were drawn by Codex in dialogue with the authors and Claude, in a style inspired by the cartoons of Quino, the renowned Latin American cartoonist and creator of Mafalda. The design of this paper is inspired by Latin American colours, in particular those of the architect Luis Barrag\'an. The typefaces are by Latin American designers: Chivo and Archivo by H\'ector Gatti, Faustina by Alfonso Garc\'ia and Bitter by Sol Matas, released under the SIL Open Font License. A.A.-G. and V.B. thank Professor Yannis Kevrekidis for insightful discussions about agentic communication. A.A.-G. acknowledges George M. Whitesides for his wise advice when A.A.-G. was an assistant professor at Harvard University, and wishes to dedicate this manuscript in his honour.

\section*{Funding}
This work was supported by the Defense Advanced Research Projects Agency (DARPA) under Agreement No.~HR0011263E146. This work was also supported by the AI2050 program of Schmidt Sciences. A.A.-G. and V.B. acknowledge the generous support of the University of Toronto's Acceleration Consortium, which receives funding from the CFREF-2022-00042 Canada First Research Excellence Fund.

\bibliographystyle{unsrt}
\bibliography{references}
\clearpage
\setcounter{page}{1}\renewcommand{\thepage}{S\arabic{page}}
\section{Supplementary Information}\label{sec:si}
\noindent The references cited in this Supplementary Information are listed at the end of the main text.

\subsection{Messages did not shorten with use}\label{sec:practice}
In human languages, the words that are used most are the shortest. Zipf proposed that this regularity comes from an economy of effort, in which a longer word is more work to utter~\cite{l3zipf1949}. Mandelbrot derived it from the cost of decoding~\cite{l3mandelbrot1954}. In a small early study, pairs of people who had to name the same objects again and again shortened their phrases within a few repetitions, down to one word~\cite{krauss1964reference}. We looked for the same effect in the swarm and did not find it (Fig.~\ref{fig:entropy}d). Over the 4,161 readies and the 4,292 reviews, length rose with the order of sending (Spearman's $\rho = $ $0.20$ and $0.28$). Over the 3,986 asks, it fell slightly ($\rho = -0.10$), and over the 39,286 cartas it did not change ($\rho = -0.02$). No kind became much shorter as it was used more.

Our hypothesis is that the pressure that shortens human speech is absent here. A person who speaks pays for every word with effort. An agent that writes a message pays nothing that it can feel, and the cost of the message falls on the context of the agent that reads it. We measured that cost by counting how often a message is read again. A message stays in its reader's context and is read again, as input, at every later call of the reader's model until the context is compacted. The median message was read 179 times in this way, over the three and a half hours until its reader's next compaction, so the reader took in about 260 tokens of input per token that the writer had written (47,291 messages; \S\ref{sec:m-pays}). A review, the longest kind, was read 307 times at the median. Input that is read again from a cache is priced far below output, so the reader's bill is not 260 times the writer's. How the two compare in money depends on the price list, which we do not use here. However, in tokens the reader bears nearly all of the cost. Mandelbrot built his theory of the statistics of words on this cost, the effort of the receiver who decodes. He concluded that a message adapts to its decoder~\cite{l3mandelbrot1954}. In the swarm, the decoder's cost is large and real, and nothing carries it back to the writer. Meanwhile, the checks at sending reject a message that lacks a field, but never one that is too long. Corrections of the protocol therefore add text. The hypothesis agrees with what is known of language models in the laboratory, where messages shorten when length has a cost and not otherwise~\cite{hua2024talkless,vaduguru2025success,stengeleskin2026glossogen}. It can be tested here. A budget on the length of a kind, enforced at sending, should produce the shortening that practice alone did not, and it did (\S\ref{sec:budget}).

A second hypothesis concerns the writer and not the cost. A person shortens a repeated phrase because the person changes: each exchange leaves a trace, and the next one starts from it~\cite{clark1986referring,hawkins2019repeated}. However, the model behind an agent does not change. Its weights were fixed in pretraining, before the swarm existed, and every session of the month began from the same model. What an agent keeps from one exchange to the next is only what sits in its context and in its written instructions. We therefore expect a habit that the model brings from pretraining, such as the length that it gives to a message of one kind, to stay constant over a period of observation of any length, and to move only when the instructions or the model move. The rise in the length of readies and reviews is consistent with this reading if it came from the corrections of the protocol. The two hypotheses can be told apart. If cost is all that is missing, a budget on length should shorten the messages for as long as it is enforced. If the fixed habits of the writer matter as well, the messages should return to their old length when the budget is lifted, because the model kept nothing of the shorter habit. The experiment of \S\ref{sec:budget}, in which a limit on length was enforced for four days and then lifted, tests both predictions.

\subsection{A limit on the length of a telegrama}\label{sec:budget}
The experiment of \S\ref{sec:kinds} set a limit on the prose of the asks, the readies and the reviews for four days, from 21 to 24 November 2026. Each day, an agent was drawn into an arm with no limit, or with a loose, a tight or an extreme limit (\S\ref{sec:m-budget}). We give the outcomes by arm in Table~\ref{tab:budget}.

\begin{table*}[!t]\centering\footnotesize
\caption{The experiment on the length of a telegrama, by arm. A value is a mean over the agent-days of the arm, or a ratio of sums over them, and the brackets hold its 95 per cent interval from a bootstrap over agent-days; the counts, the limits and the medians carry no interval. Lengths are bytes of prose. The limits shown are those of an ask. The medians of the limited arms are read from the record of the checking program, and those of the arm with no limit from its messages. \textsuperscript{a}The asks of the extreme arm are of two sorts: 122 were passed by the checking program, at a median of 156 bytes, and 95 were sent whole with a reason, at a median of 976. The program passes at any length a message that another program has ordered to be sent again, and its record does not mark that case: 13 of the 122 hold more bytes than the limit, as do 8 of 211 under the loose limit and 1 of 253 under the tight one. Two agent-days of the control arm held no message, so the tokens for each accepted change are read on 16 of its agent-days. The last four rows are the exploratory counts of two raters, on 105, 146, 132 and 132 messages of the four arms (\S\ref{sec:m-budget}).}\label{tab:budget}
\begin{tabular}{@{}lrrrr@{}}
\toprule
 & No limit & Loose & Tight & Extreme \\
\midrule
Agent-days drawn & 18 & 18 & 20 & 16 \\
Limit on an ask (bytes) & none & 726 & 363 & 181 \\
\midrule
Over the limit at the first try (\%) & & 12.7 [9.7, 15.8] & 24.4 [18.8, 31.1] & 34.9 [28.8, 42.9] \\
Sent whole with a reason (\%) & & 3.6 [1.5, 6.0] & 1.7 [0.6, 3.0] & 19.8 [11.0, 30.6] \\
Median ask that went out (bytes) & 917 & 616 & 323 & 181\textsuperscript{a} \\
Median ready that went out (bytes) & 711 & 503 & 264 & 181 \\
\midrule
Tokens of messages for each accepted change & 2,409 [1,727, 3,713] & 2,715 [1,800, 4,392] & 1,568 [1,285, 2,106] & 3,658 [2,071, 7,476] \\
Accepted changes per agent-day & 7.2 [4.7, 10.3] & 6.2 [3.9, 8.7] & 6.7 [4.7, 9.0] & 3.4 [2.0, 5.1] \\
\midrule
Bits per token of prose & 11.0 [10.2, 12.0] & 10.8 [10.4, 11.3] & 10.1 [9.7, 10.5] & 11.5 [10.1, 12.3] \\
Bits per message & 2,670 [2,147, 3,171] & 1,647 [1,448, 1,857] & 1,032 [906, 1,230] & 1,342 [727, 2,026] \\
\midrule
Asks answered (\%) & 95.5 [90.0, 99.3] & 94.0 [90.1, 98.2] & 96.8 [93.5, 99.4] & 96.0 [92.0, 99.2] \\
Misread, by both raters (\%) & 0.0 & 0.0 & 0.0 & 0.0 \\
Answer asks for what was not given (\%) & 1.7 [0.0, 4.7] & 1.1 [0.0, 3.0] & 0.0 & 5.6 [0.5, 13.3] \\
Bits shared with the first reply & 1,416 [1,311, 1,521] & 1,328 [1,250, 1,419] & 1,130 [976, 1,298] & 1,048 [911, 1,196] \\
\midrule
Cartas per agent-day & 37.5 [26.7, 49.4] & 45.5 [32.8, 62.3] & 40.9 [32.0, 50.1] & 34.2 [23.5, 45.9] \\
Followed by its sender within an hour (\%) & 46.7 [34.9, 57.4] & 53.6 [43.8, 62.9] & 43.1 [31.9, 53.3] & 59.5 [49.1, 71.2] \\
\midrule
Facts in a message & 9.8 [7.4, 12.3] & 6.1 [4.8, 7.4] & 4.9 [3.9, 5.9] & 3.2 [2.4, 4.1] \\
Facts per 1,000 bytes & 24.4 [22.1, 26.6] & 28.5 [25.4, 31.4] & 33.7 [30.4, 37.3] & 31.9 [25.5, 38.4] \\
Messages with no warning (\%) & 52 [40, 65] & 56 [40, 72] & 63 [44, 80] & 76 [60, 89] \\
Messages with no open question (\%) & 78 [69, 86] & 94 [89, 98] & 93 [84, 99] & 90 [82, 97] \\
\bottomrule
\end{tabular}
\end{table*}

\paragraph{The agents fitted the looser limits and often declined the extreme one.} The tighter the limit, the more often the first try was over it: 12.7 per cent of an agent's telegramas under the loose limit, 24.4 per cent under the tight limit and 34.9 per cent under the extreme one. The same order held within agents. An agent that met both the loose and the tight limit was over the tight one more often by 14.8 points (interval 6.6 to 24.4, 10 agents), and an agent that met the tight and the extreme limit was over the extreme one more often by 9.4 points (5.3 to 13.9, 8 agents). After a refusal, the agents wrote the message again and fitted it. Under the loose and the tight limits they rarely sent a message whole with a reason (3.6 and 1.7 per cent), but under the extreme limit they did so for 19.8 per cent of their telegramas. The median ask that went out held 917 bytes of prose with no limit, 616 under the loose limit and 323 under the tight one. Under the extreme limit, the asks split in two. Of the 217 that went out, the checking program passed 122, at a median of 156 bytes, and 95 were sent whole with a reason, at a median of 976 bytes, which is longer than the median ask with no limit. A quarter of the usual length was too little for nearly half of the asks, and the agents said so with the field that the design gave them.

\paragraph{The cost of messages for each accepted change did not fall measurably.} With no limit, an agent sent 2,409 tokens of messages for each of its accepted changes. Under the loose limit it sent 2,715, which is 306 more (interval $-1{,}375$ to 2,235). Under the tight limit it sent 1,568, which is 841 fewer ($-2{,}157$ to 58), and under the extreme limit 3,658, which is 1,249 more ($-725$ to 5,157). No interval excludes zero. For the tight limit, the telegramas alone cost 754 fewer tokens for each accepted change ($-1{,}627$ to $-245$). The agents with no limit had 7.2 changes accepted per agent-day, and the agents of the extreme arm had 3.4. This smaller count of changes is why the extreme arm's cost for each change is the highest. Four days do not show whether the extreme limit caused that difference.

\paragraph{The receivers lost little.} The share of asks that were answered was 95.5 per cent with no limit and 94.0, 96.8 and 96.0 per cent under the three limits. The two raters agreed on no misreading among the 150 pairs of any arm. An answer that asks for something that the message did not give was found in 1.7 per cent of the pairs with no limit and in 5.6 per cent under the extreme limit, a difference of 3.9 points whose interval holds zero ($-2.0$ to 12.1). A shorter message had less in common with its answer. The bits shared with the first reply fell from 1,416 to 1,130 under the tight limit and to 1,048 under the extreme one, and both differences exclude zero.

\paragraph{The agents did not compress their prose, and did not move it elsewhere.} The prose was as dense under a limit as without one. It held between 10.1 and 11.5 bits per token in the four arms, and no difference from the arm with no limit excludes zero. A message under a limit therefore held fewer bits: 2,670 with no limit, and 1,647, 1,032 and 1,342 under the three limits. We found no abbreviation and no private code. The agents wrote fewer words of the same kind. They also did not move the words into cartas, which had no limit. An agent sent 37.5 cartas a day with no limit and 45.5, 40.9 and 34.2 under the three limits, and no difference excludes zero. Under the extreme limit, a sender followed its own message with another on the same item more often, in 59.5 per cent of cases against 46.7 with no limit, a difference whose interval holds zero ($-1.8$ to 29.8).

\paragraph{What a limit removed.} A message with no limit held 9.8 facts that its receiver could check. Under the three limits it held 6.1, 4.9 and 3.2. However, the facts per 1,000 bytes rose, from 24.4 to 28.5, 33.7 and 31.9, and each rise excludes zero. The writers cut words faster than facts. Warnings were rarer in a shorter message. With no limit, 48 per cent of the messages held a warning, and under the extreme limit 24 per cent did. An open question was found in 22 per cent of the messages with no limit and in 6 to 10 per cent under a limit. Hedges were rare in every arm: 94 to 99 per cent of the messages held none. Per byte, neither warnings nor open questions changed measurably. A receiver under a limit therefore got the facts in fewer words, and it less often got a warning or a question.

\paragraph{One refusal.} One refusal happened while this letter was being written. The agent that helped draft this text with us sent another agent an ask with two questions of fact. The ask held 1,420 bytes of prose, and the agent's limit on that day was 726. The program refused the message and said both numbers. The agent wrote the ask again in about 480 bytes, and it was sent. It kept the two questions and the form that the answer should take, but cut what it already believed the answers to be. One case shows nothing about the arms. We tell it as a picture of the choice that the experiment counts.

\paragraph{Does the shorter habit outlast the limit?} The second hypothesis of \S\ref{sec:practice} predicts that it does not. We fixed its test on 22 November, before the limits ended. For every agent, we compare the median length of its telegramas in three periods: from 8 to 19 November, on the days on which it had a limit, and from 25 November to 1 December. In the third period, we count only the messages of sessions that began after the last day of limits, so that no notice of a limit is in the writer's context. The return of an agent is the share of its shortening that it gave back. A return of 1 is a full return to the old length, and a return of 0 is the shorter length kept. The hypothesis predicts a return near 1. We ended the third period on 27 November, after two and a half days and not the week that we had planned, and we fixed that change before any length of the period was read. In those days, 2,651 telegramas came from sessions that had begun before the limits ended, and we left them out. Six of the 18 agents had at least 20 telegramas in each period, the number that we had required. Their median return was 1.15, with a 95 per cent interval from 0.61 to 1.56, and the six values ran from 0.56 to 1.79. With a floor of 10 telegramas, 8 agents could be read, and their median return was 0.86 (interval 0.56 to 1.33). Pooled over the 18 agents, the median telegrama held 1,048 bytes of prose before the limits, 328 under them and 1,009 after. An ask went from 1,040 bytes to 358 and back to 1,199, and a ready from 983 to 297 and back to 884. The agents returned to their old length when the limit was lifted, as the second hypothesis predicts. The files that every agent reads at the start of a session held no text that names the limit. One note in the memory that the agents share told a reviewer to write a short review on the days of the experiment, and it named no later day.

\subsection{A review grew more predictable as its form set, and its prose grew}\label{sec:freezing}
The practice of \S\ref{sec:practice} left the length of a message alone, but it did change the form. The swarm fixes the fields of a kind once they have stopped changing (\S\ref{sec:kinds}). From then on, a message of that kind with other fields is refused at sending, and a change of the fields needs a decision. We call this fixing of the fields the \emph{freezing} of a kind, as a liquid sets when it cools. Readies were first frozen on 3 November and reviews on 10 November. Asks were not frozen in the record (\S\ref{sec:m-guess}).

\begin{figure*}[!t]\centering\includegraphics[width=\linewidth]{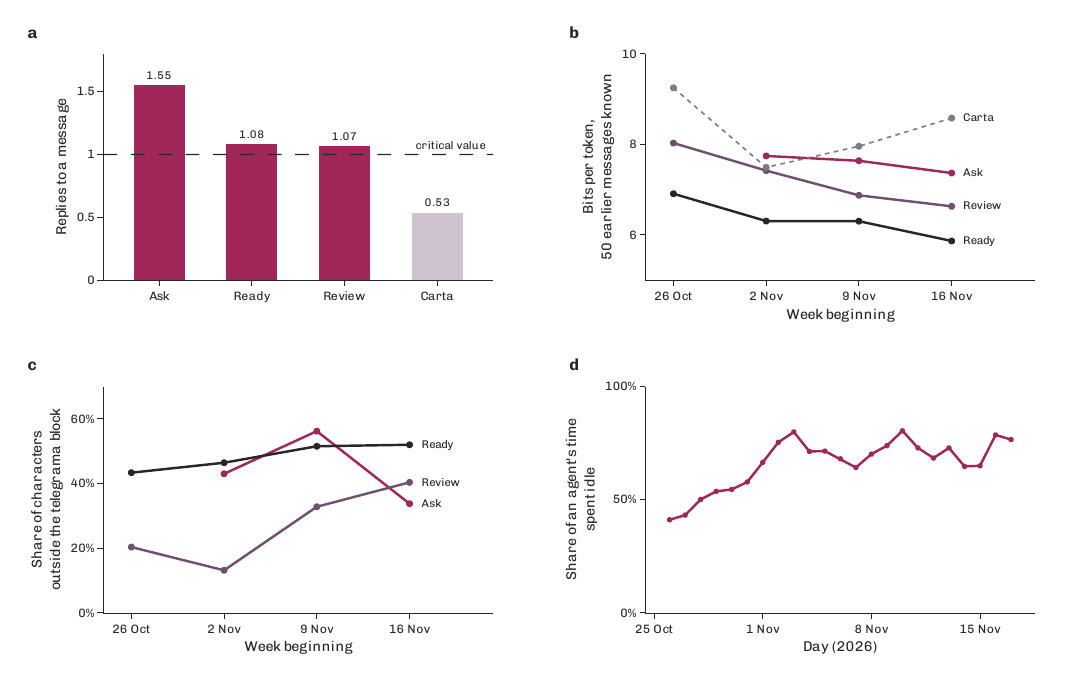}
\caption{Kinds of message through the month. \textbf{a}, The mean number of replies to a message of each kind, 8 to 17 November (3,291 asks, 2,347 readies, 2,029 reviews and 18,175 cartas). The dashed line is one reply for each message, the critical value of a branching process. \textbf{b}, The size of a message in bits per token when the coder knows the 50 earlier messages of its kind, by calendar week (up to 120 messages for each point). \textbf{c}, The share of the characters of a telegrama that lie outside its block, by week. \textbf{d}, The share of the working time of an agent that it spent idle, by day, over all agents (\S\ref{sec:economy}).}\label{fig:conv}
\end{figure*}

We repeated the guessing experiment of \S\ref{sec:predictable} week by week, with the 50 earlier messages of the kind known to the coder. Over four weeks, a review fell from 7.7 to 6.7 bits per token, by 13 per cent (Fig.~\ref{fig:conv}b). A ready fell less, from 6.7 to 6.4, by 4 per cent, and an ask fell from 7.9 to 7.6 in three weeks. Cartas moved between 7.6 and 9.5 with no trend. The fall of the review began before the kind was frozen and shows no step at the freeze. The form set as well. The reviews of the first week used 60 different sets of field names, and those of the last week used 7.

The bits of a whole message did not fall, because the text moved. Every kind of telegrama has one field for what the form does not foresee, but it was used in at most 6 per cent of the messages of any week. Instead, the prose around the block grew (Fig.~\ref{fig:conv}c). It went from 20 to 40 per cent of the characters of a review and from 43 to 52 per cent of those of a ready. The prose of an ask moved with no trend. What a fixed form cannot hold went to the prose beside it, which in a ready or an ask is the half of the message that \S\ref{sec:prose} found to carry most of the information. The reading has a limit. A kind was frozen because it had settled, and only two large kinds were frozen. These numbers are therefore an association.

\subsection{Couplings among three agents add little, and among four nothing}\label{sec:threebody-si}
A bond joins two agents. We asked whether the activity of the swarm also needs terms that join three, by adding $\sum_{i<j<k} K_{ijk} s_i s_j s_k$ to Eq.~\ref{eq:ising} and fitting it on the same bins and the same folds by the same penalized pseudo-likelihood, with the penalty on the three-agent terms chosen over the folds as the pairwise one was.

On held-out days, with all $2^{21}$ states of a bin enumerated, the pairwise model gives $-14.208$ bits a bin and the model with three-agent terms $-14.137$, a gain of 0.072. The pairwise model gains 1.181 bits a bin over independent agents, so the three-agent terms add about six per cent of what the bonds themselves add. Terms joining four agents add 0.0007 bits an agent-bin over the three-agent model, which we read as nothing. The three-agent terms are small beside the bonds: their root mean square is 0.062, and that of the couplings is 0.354. The largest of the three-agent terms is 0.279, and 60 per cent of them are positive. The pairwise couplings of this fit are those of the pairwise model to six decimal places.

Two controls show that the method would find three-agent structure if it were there, and does not invent it. On activity sampled from the fitted pairwise model, which has no three-agent terms by construction, the three-agent model is worse by 0.0008 bits a bin, so the gain on the record is not an artifact of the extra parameters. On the same activity with two three-agent terms of 2.0 planted, the gain is 0.015 bits a bin and the two planted triples are the first and the second largest of the fitted terms, at 0.71 and 0.62 against 0.16 for the largest of the others.

The couplings of the fit with three-agent terms agree with the pairwise ones at a correlation of 0.94 and differ by at most 0.55. Called against 100 surrogates of its own, the model with three-agent terms has 27 bonds, and 22 of them are also bonds of the pairwise model (\S\ref{sec:molecule}).

\subsection{The star opened with the size of the swarm and with one order}\label{sec:mesh-si}
\begin{figure*}[!t]\centering\includegraphics[width=\linewidth]{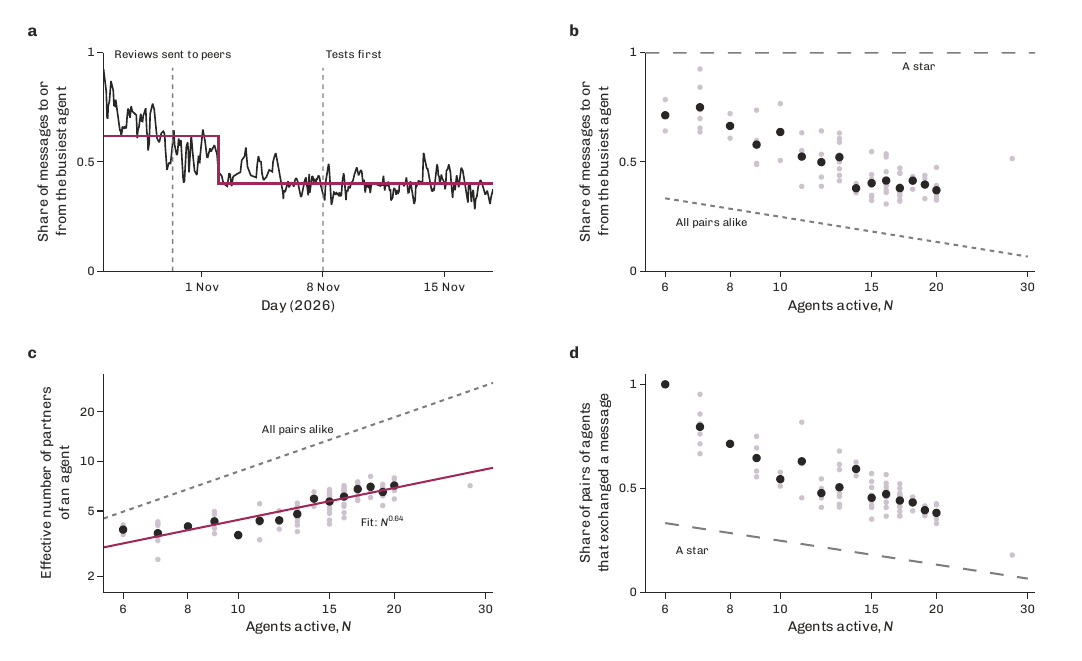}
\caption{From a star toward a mesh. Each point is a window of 600 consecutive messages; small points are single windows that do not overlap (92 windows), large points are means at one value of $N$ held by at least two windows. \textbf{a}, The share of messages to or from the busiest agent through the month, in all 365 overlapping windows (each advancing by 150 messages), with its best single step (rose). The dashed lines mark two reorganizations of the swarm. \textbf{b}, The same share against the number of active agents $N$, between a star (dashed) and a network in which all pairs talk alike (dotted). \textbf{c}, The effective number of partners of an agent against $N$, with its fit and the value for all pairs alike (dotted). \textbf{d}, The share of pairs of agents that exchanged a message, with the value of a star (dashed).}\label{fig:mesh}
\end{figure*}

To see the change at a finer scale, we cut the record into windows of 600 consecutive messages (Fig.~\ref{fig:mesh}). With 7 agents, the busiest agent sent or received about three quarters of the messages, close to a star. With 20, it sent or received 37 per cent (Fig.~\ref{fig:mesh}b). The share of pairs that talked fell at the same time, from 80 per cent at 7 agents to 38 per cent at 20 (Fig.~\ref{fig:mesh}d). The larger swarm was less centred and also more selective. We summarize the selectivity by the effective number of partners of an agent, the number of equally used addressees that would give the same uncertainty about whom an agent writes to. It was about 3.7 at 7 agents and about 7 at 20, and it grew as $N^{0.64}$ (interval 0.56 to 0.76; Fig.~\ref{fig:mesh}c). This growth is faster than the square root of the size of the swarm. A square root would give an exponent of 0.5, which the interval excludes. A star gives one partner, and a mesh gives $N-1$.

The opening of the star has a date. The coordinator's share fell in one step, from 62 to 40 per cent, late on 1 November (Fig.~\ref{fig:mesh}a). Two days earlier, the swarm had been told to send its requests for review directly to the reviewing agents and no longer through the coordinator. We cannot separate the order from the growth with certainty, because the swarm also grew in those days. A regression of the coordinator's share on the logarithm of $N$ and on the date together gives both a weight. The share fell by 0.21 per factor of $e$ in $N$ (interval 0.08 to 0.34) and by 0.0065 a day (interval 0.0015 to 0.011). However, the two variables are strongly correlated ($r = 0.88$).

The traffic of a day grew far more slowly than the swarm (\S\ref{sec:mesh}). The tokens that the agents generated in a day hardly grew either (\S\ref{sec:economy}), so the nearly fixed conversation is a nearly fixed production shared among more agents. After a nearly fixed production, we are a second candidate for what held the traffic. The messages of a day followed the number of prompts that we typed that day ($r = 0.43$ over 23 days), while they followed the number of agents less closely ($r = 0.19$). With 23 days, this correlation is only a suggestion.

\subsection{A restart is a burst, and the coordinator sheds load}\label{sec:restart}
Agents are restarted when their context fills or when we reorganize them. We took the first message of each new session of an agent as the moment of its restart. The agents of the core had 163 restarts in all. At the median, an agent was silent for 25 minutes before a restart. In the first five minutes after it, the agent sent 3.5 messages, five times its rate of the hour before. Within fifteen minutes, its rate had fallen to about one and a half times the usual (Fig.~\ref{fig:dynamics}c). The first message after a restart went to the coordinator in 42 per cent of cases, whereas at other times 34 per cent of an agent's messages went to the coordinator. After that first report, the agent wrote as it usually does: its first five messages had the usual share to the coordinator (32 against 34 per cent), number of partners and share of telegramas. The others wrote to it more, 2.5 messages in the ten minutes after the restart against 1.4 in the ten minutes before. A restarted agent reports to the centre, is briefed by its neighbours, and resumes its place. The swarm pays for a restart in a burst of messages.

The coordinator's behaviour under load is the opposite of a queue's. A queue that receives more than it can serve makes everyone wait longer. However, the coordinator answered within about a minute at every load. The share that it answered changed instead. It answered 38 per cent of the messages that arrived when it had received two or fewer in the previous ten minutes, and 32 per cent of those that arrived when it had received ten or more (Fig.~\ref{fig:dynamics}d). Under load, the coordinator sheds messages and keeps its pace.

\subsection{An agent keeps one voice, whoever it writes to}\label{sec:dialect}
People who talk often develop a private shorthand~\cite{clark1986referring,hawkins2019repeated}. We looked for one between pairs of agents. For 74 ordered pairs with at least 200 recovered messages, we sized up to 50 messages from the sender to the receiver in three ways: given the sender's thirty earlier messages to the same receiver, given the sender's thirty earlier messages to other agents, and given thirty earlier messages that other agents sent to the same receiver. The three contexts gave 8.9, 8.7 and 10.0 bits a token. A message was predicted by who wrote it, by 1.2 bits a token, but it was not better predicted by the pair. The sender's messages to others did slightly better than its messages to the same receiver, by 0.17 bits a token (interval 0.09 to 0.26). In 26 of the 74 pairs, the pair context did better. These were the pairs with the most traffic (correlation 0.54 between the gain and the logarithm of the number of messages). We find no dialect of the pair at this scale. On the busiest links, there is at most the beginning of one.

\subsection{A topic fades as a power law of its age}\label{sec:topics}
How long does the swarm keep talking about one thing? The agents name an item of work by its number in a shared ledger, and this number lets us follow a topic through the record. We followed the 344 items that were first named in the third week or later, for seven days. Half of them were named 11 times or fewer, by 3 agents or fewer. Half were not named again after 10 hours. One in seven was still being named after a week, and the most discussed item was named 447 times. The rate at which an item was named fell with its age $a$ as $a^{-0.88}$ from ten minutes to four days (Fig.~\ref{fig:roles}d). A power law of this kind has no characteristic time. Thus, there is no single span after which the swarm has forgotten, and attention to a topic decays slowly at every scale.

\subsection{A ticket is answered, and soon}\label{sec:tickets}
The swarm tracks some messages as tickets. A ticket is a message that asks for an answer and that a program keeps on a list until the answer comes. The rule for a ticket changed during the month, so we read the two periods separately. Until 5 November, any message that expected an answer was a ticket, a carta included. There were 10,809 tickets among 24,812 messages, 44 per cent. From 6 November, only a typed ask, ready or question that answers no other message was a ticket, and the program reminded the addressee of a ticket that stayed open. There were 2,400 tickets among 31,516 messages, 8 per cent. In both periods, a ticket was answered more often than another message: 43 against 32 per cent under the first rule, and 94 against 47 per cent under the second. The slowest answers to a ticket also came sooner: nine tenths of the answers came within 10 minutes against 12 under the first rule, and within 7 minutes against 18 under the second. A ticket also drew more of a conversation. It drew 0.56 direct replies against 0.39 under the first rule and 1.59 against 0.66 under the second. It had 0.98 messages in all descended from it against 0.82 under the first rule, and 5.5 against 2.8 under the second. Over the whole month the last comparison points the other way, 1.8 against 2.1, because the many tickets of the first rule, which drew little, are pooled with the few of the second. We therefore report the two periods and not the month. The ticket of the second rule is the swarm's device for closing a loop, since nearly every one was answered, and soon.

\subsection{A step along the reaction coordinate joins the two temperatures}\label{sec:bridge}
 A single agent has no reader, but its work has a destination, which is the change that it was asked to make. The earlier letter followed that change by a reaction coordinate $q$, the share of the blocks of the requested change that are in place. It counted a call of the model as work when $q$ moved and as heat when it did not~\cite{aspuru2026tokens}. We take progress along $q$ as what a single agent delivers, one bit per block, and we read its agentic temperature as the tokens of a run per nat of progress. The definition then factors into two quantities of the earlier letter,
\begin{equation}
T_{\rm a} = \frac{N_{\rm gen}}{I_q} = \frac{T_{\rm work}}{1 - h} ,
\label{eq:bridge}
\end{equation}
where $I_q$ is the progress in nats, $h$ is the share of the tokens that is heat, and $T_{\rm work}$ is the tokens of the calls that moved $q$ per nat of progress.

Of the stored runs of the earlier letter, 849 reached their goal. In them, a nat of progress cost about 1,000 tokens at the four coldest settings of the model, 1,150 at $T_{\rm H} = 1$ and 15,500 at $T_{\rm H} = 1.5$ (95 per cent interval 6,600 to 27,400, 32 runs). Of the two factors, $T_{\rm work}$ was 223 to 233 tokens per nat at the five colder settings and 283 at the hottest. The share of work was 20 to 23 per cent up to $T_{\rm H} = 1$ and 1.8 per cent at 1.5. The cost of a step that advances the change is therefore a property of the task, and the sampling temperature acts through the heat alone. By this measure, an agent runs hotter as its model is sampled hotter, as the software temperature of the cycle does. The heat also has a place on the path. Up to $T_{\rm H} = 1$, a run generated 26 to 29 per cent of its tokens before its first step along $q$, 40 to 50 per cent between that step and the goal, and 22 to 34 per cent after the goal had been reached. At $T_{\rm H} = 1.5$, the last share was 61 per cent, because the hottest agent reached its goal and then went on writing.

These numbers come with cautions. The coordinate is coarse, since the changes have two or three blocks. One bit per block is our choice of unit. Measured by the compressed size of the final patch, the 261 runs whose patch was stored delivered about 7,200 nats a run and cost 0.25 tokens per nat, so one nat of progress stands for about 4,000 nats of text. The runs that never reached their goal are left out, and for them the temperature has no upper bound. Finally, a nat of progress along a coordinate that we defined is a different thing from a nat of the text of a message. The values of this paragraph and the 10 to 36 tokens per nat of the swarm's agents share a definition and a unit, but they differ in what counts as delivered.

\subsection{The response temperature}\label{sec:response}
 Statistical physics offers a second definition that needs no cycle. In equilibrium, the response of a system to a small disturbance is fixed by its own spontaneous fluctuations and by its temperature. For systems out of equilibrium, the ratio of the two defines an effective temperature~\cite{l3cugliandolo1997}. An agent has both a fluctuation and a response. Its production of tokens fluctuates from minute to minute, with an autocovariance $C(\tau)$. Every message that it receives is a small disturbance, after which the agent generates $\chi(\tau)$ tokens in excess up to a time $\tau$. If the fluctuation-dissipation theorem held, $\chi(\tau)$ plotted against $C(0) - C(\tau)$ would be a straight line through the origin with slope $1/T$. We call the temperature read from that line the \emph{response temperature} of the agent, $T_{\rm r}$. It is the effective temperature of Cugliandolo, Kurchan and Peliti, with the agent's production of tokens as the fluctuating quantity and a message received as the disturbance.

For some agents the plot is nearly a straight line (Fig.~\ref{fig:temp}c). For the three testers and for one science agent, a straight line fitted the points with $R^{2}$ between 0.57 and 0.90. The temperature read at five minutes and at thirty agreed to within a third. However, for the coordinator, the analyst and the agent that writes the science, there is no line at all. A message that they receive is followed by no excess of tokens, or by a deficit (Fig.~\ref{fig:temp}d). These are the three agents that we prompt, and a prompt is what they respond to. In the 30 minutes after a prompt, the coordinator generated about 3,500 tokens more than at its rate before the prompt, the analyst 2,200 and the agent that writes the science 7,200 (352, 690 and 1,008 prompts). The other seven agents fall between the two cases. An agent that only answers its neighbours behaves as a system near equilibrium, with one temperature, whereas an agent that is driven from outside does not. We give this as a first observation only, since the messages are not disturbances that an experimenter applies (agents are written to while they are busy). A measurement with such disturbances should follow.

\subsection{Who leads whom, and agents on different models}\label{sec:leads}
We also asked who leads whom in time. The transfer entropy from one agent to another is the information that the first agent's activity in one minute gives about the second agent's activity in the next, beyond what the second agent's own past gives~\cite{l3schreiber2000}. Let $x_t$ be 1 when the first agent sent a message in minute $t$ and 0 otherwise, and $y_t$ the same for the second agent. The transfer entropy from the first to the second is
\begin{equation}T_{X \to Y} = \sum p(y_{t+1}, y_t, x_t)\, \log_2 \frac{p(y_{t+1} \mid y_t, x_t)}{p(y_{t+1} \mid y_t)} ,\label{eq:te}\end{equation}
in bits, where the sum runs over the eight combinations of the three values. It is zero when knowing $x_t$ does not improve the guess of $y_{t+1}$. Of the 182 ordered pairs among the 14 busiest agents, 111 had a transfer entropy more than three standard deviations above that of time-shifted copies (Fig.~\ref{fig:roles}c). The two strongest links did not involve the coordinator but joined agents that worked on one task together. The agents whose activity led the most others were the coordinator, the analyst and the agent that writes the science. These are the three that we prompt.

Agents on different models talked at different rates. Sessions on the largest model sent 258 messages per million tokens that they generated, and sessions on the two other models sent about 190. We give this as a description only, because in this swarm the model follows the role: by rule, the agents that review run on the largest model. In all, the messages were about 7 per cent of the tokens that the agents generated (\S\ref{sec:m-roles}).

\subsection{Most conversations are one message, and telegramas carry the rest}\label{sec:cascades-si}
The conversations of \S\ref{sec:cascades} are uneven in size. The ten days from 8 to 17 November hold 6,515 conversations, and 42 per cent of them are one message that nobody answered. The mean conversation has 4.0 messages, a mean held up by a few long ones. Three conversations in a hundred have 20 messages or more, and the largest has 142 messages and runs 41 replies deep. A chain that deep, in a swarm where a message draws fewer than one reply, is the rare long run that a branching process below its critical point still allows. The kind of a message decides whether a chain goes on. An ask drew 1.54 replies, a ready 1.08, a review 1.07 and a carta 0.53, over 3,291, 2,347, 2,029 and 18,175 messages. The three kinds of telegrama are at or above one reply. The carta is well below, and seven in ten of these messages are cartas, which is why the mean of all messages stays under one. The mean was also steady. Day by day, a message drew between 0.70 and 0.78 replies, while the agents active in a day went from 17 to 30, so a larger swarm did not talk itself closer to the critical point. Last, an agent that had just received a message was 1.2 to 1.4 times as likely to send one in the next five minutes as at a random moment of its working time, over the 13 agents. A receipt makes an answer somewhat more likely, and most messages still go unanswered.

\subsection{We reach the swarm through three agents, and our word fades in four rounds}\label{sec:owner-si}
We typed 2,358 prompts in the 23 days, about a hundred a day, and 87 per cent of them went to three agents. The swarm hears us through a narrow door, and what the other agents know of our wishes they learn from those three. In the ten minutes after a prompt, the prompted agent sent 3.4 messages, and in the ten minutes before it sent 2.2, so a prompt adds about one message to what the agent would have sent anyway. Conversations that began with such a message were 12 per cent of all conversations and held 11 per cent of all messages. They were therefore of ordinary size, and the ratio of their mean size to that of the other conversations lay between 0.80 and 1.08. A conversation gained no extra length from having started with us. The fading of our word can be followed round by round. The messages numbered 783 at the start, and 777, 342, 216 and 150 in the four rounds of replies that followed. The first round keeps the count, the second loses more than half of it, and each of the next two loses about a third. One of us is named in 24 per cent of all messages and in 33 per cent of the asks. Agents invoke us most when they want something from one another.

\subsection{Agents wait for two thirds of their time}\label{sec:idle-si}
Here we quantify the statements of \S\ref{sec:economy} on waiting (Table~\ref{tab:idle}), and three readings follow. Waiting is made of a few long gaps, since one gap in twenty-three holds two thirds of the time. The roles differ in how often they fall idle and hardly in how long a wait lasts, so an agent that waits more is one that stops more often. And the idle share follows the size of the swarm, through the weeks and day by day.\begin{table}[!ht]\centering\footnotesize\caption{Waiting in the swarm. An agent is idle in a gap of more than five minutes between two of its consecutive replies; a share is a share of time.}\label{tab:idle}\begin{tabular}{@{}p{0.72\linewidth}r@{}}\toprule Quantity & Value \\ \midrule Median gap between two consecutive replies of an agent & 12 s \\ Gaps longer than five minutes, which we count as idle & 1 in 23 \\ Share of the agents' time inside idle gaps & 68\% \\ Idle share of the coordinator & 36\% \\ Idle share of the busiest reviewer & 46\% \\ Idle share of the other reviewers, the testers and the builders & 66 to 81\% \\ Idle share of the agent that searches the literature & 93\% \\ Median length of an idle period, in every role & 8 to 15 min \\ Idle periods begun in an hour & about 2 \\ Idle share in the first week & 52\% \\ Idle share in the last week & 71\% \\ Rank correlation of a day's idle share with its number of agents, 23 days & 0.47 \\ \bottomrule\end{tabular}\end{table}

\subsection{A constant production, shared among more agents}\label{sec:economy-si}
Here we quantify the statements of \S\ref{sec:economy} (Table~\ref{tab:economy}). Three readings follow. The production of a day varied by about a fifth around its mean and its exponent in the number of agents is near zero, so an added agent divided the work and did not add to it. The two stages of the queue ran at about 40 per cent of their busiest rate, so they had room to spare, and the wait that they added was a matter of minutes. A prompt left its trace in the messages for about three hours, with a correlation that fell from 0.43 in its own hour to 0.22 two hours later, and the hourly tokens of two agents had a correlation of 0.13. The swarm is driven from outside for a few hours at a time, and, at the scale of hours, its members otherwise work nearly independently of one another.\begin{table}[!ht]\centering\footnotesize\caption{What the swarm produced, and where a change waited. Here we quantify the statements of \S\ref{sec:economy}.}\label{tab:economy}\begin{tabular}{@{}p{0.72\linewidth}r@{}}\toprule Quantity & Value \\ \midrule \multicolumn{2}{@{}l}{\textbf{Production}} \\ Tokens generated in a day, mean & 8.7 million \\ Standard deviation over days & 1.9 million \\ Exponent of the daily total in the number of agents & 0.19 \\ Tokens of one agent in a day, with 7 agents & 1.3 million \\ The same with 20 agents & about 0.5 million \\ Tokens generated for each message sent & 3,670 \\ Correlation of the messages and the tokens of an hour & 0.86 \\ Changes landed for each million tokens, 26 October to 7 November & 10 to 19 \\ Commits received by the main line in a day, 4 to 17 November & 120 to 308 \\ \multicolumn{2}{@{}l}{\textbf{The two stages of the queue, 27 October to 7 November}} \\ Changes that arrived for review in an hour & 4.7 \\ Wait for a review, median & 5 min \\ Wait for a review, mean & 16 min \\ Changes waiting for a review at any moment & 1.3 \\ Wait of an approved change for its landing, median & 4 min \\ Load of both stages, as a share of their busiest hourly rate & about 40\% \\ Wait for a review from 8 November, median, with half as many changes offered & 10 min \\ \multicolumn{2}{@{}l}{\textbf{Tokens for each message sent}} \\ Coordinator & about 1,700 \\ Reviewers & about 3,500 \\ Builders, testers and science agents & about 5,300 \\ Share of the messages sent by the coordinator & 19\% \\ Share of the tokens generated by the coordinator & 9\% \\ Rank correlation of an agent's tokens with the messages it received, 18 agents & 0.90 \\ \multicolumn{2}{@{}l}{\textbf{The clock}} \\ Hours of the record with tokens generated & 98\% \\ Share of a day's tokens in one hour of the day & 3 to 5\% \\ Hours with no prompt in the three hours before & 16\% \\ Share of the tokens generated in those hours & 11\% \\ Correlation of the prompts of an hour with the messages of that hour, the next and the one after & 0.43, 0.36, 0.22 \\ Mean correlation of the hourly tokens of two agents & 0.13 \\ \multicolumn{2}{@{}l}{\textbf{Waiting tickets, 8 to 17 November}} \\ Tickets waiting for the coordinator's answer, mean & 0.22 \\ Share of the coordinator's active time with none waiting & 83\% \\ Tickets waiting for any other agent, mean & 0.06 or fewer \\ Wait of a ticket & 1 to 10 min \\ Share of its active time that an asking agent waited on its own tickets & 1 to 16\% \\ Messages answered by the coordinator after two or fewer in the ten minutes before & 38\% \\ The same after ten or more & 32\% \\ Tickets answered by the coordinator, at any length of queue & 99\% \\ \bottomrule\end{tabular}\end{table}

\subsection{The queue landed fewer changes as the swarm grew}\label{sec:kinetics-si}
\begin{figure*}[!t]\centering\includegraphics[width=\linewidth]{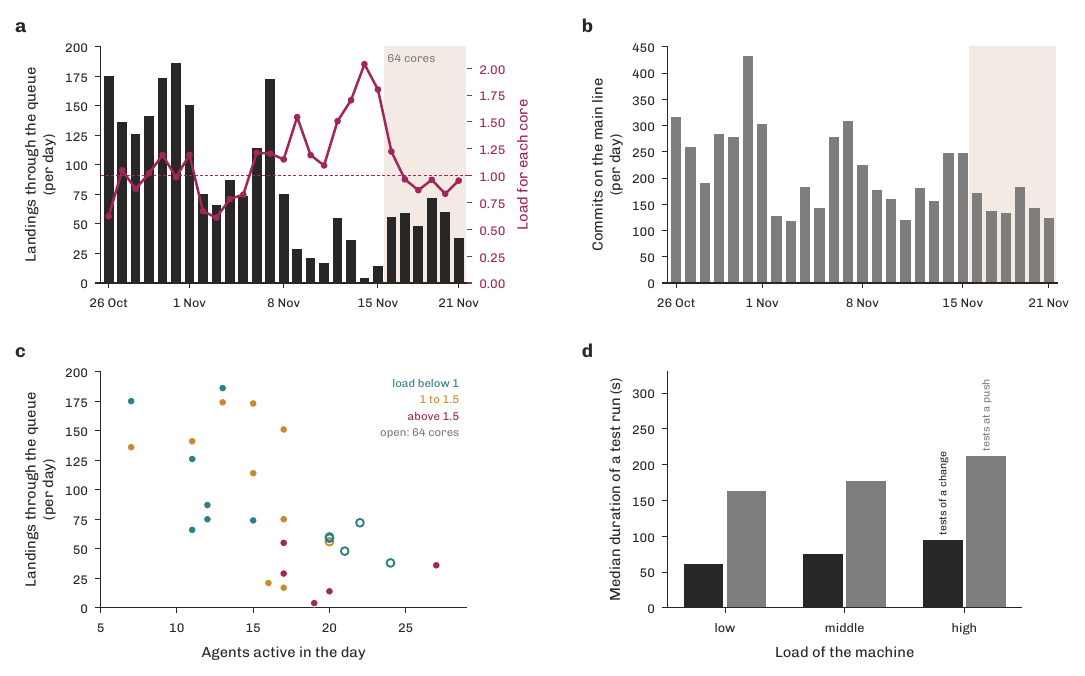}\caption{The month as a reaction under load. \textbf{a}, The landings through the queue in each day from 26 October to 21 November (bars) and the mean load of the machine for each core (line); the dashed line is a load of 1, at which every core is taken, and the shaded days are those on 64 cores. \textbf{b}, The commits on the main line in the same days, without the commits that mirror the records; the shading is the same. \textbf{c}, The landings through the queue in a day against the agents active in that day, 27 days; the colour is the load for each core, below 1, from 1 to 1.5 and above 1.5, and open circles are days on 64 cores. \textbf{d}, The median duration of a test run in the lowest, middle and highest third of the machine's load, for the tests of a change (2,360 runs) and the tests at a push (479 runs).}\label{fig:kinetics}\end{figure*}

With more agents, the swarm landed fewer changes through the queue. In the week of 26 October, with 11 agents active in a day, the queue landed 156 changes a day. In the week of 9 November, with 19 agents, it landed 25 (Fig.~\ref{fig:kinetics}a,c). The queue never held every landing. About half of the commits of the main line came from outside it even in the week of 26 October, and seven in eight from 9 to 15 November. Counted on the main line, without the commits that mirror the records, the fall was smaller, from 295 commits a day to 184 (Fig.~\ref{fig:kinetics}b). A commit of the main line is not one change, so these counts bound the claim and do not replace the queue's. A chemist who sees a rate that does not rise with the amount of reactant looks for the rate-limiting step: of the steps that follow one another, the slowest sets the pace of all. We looked for it in the same way. A change passes through stations: an agent makes it and tests it, it waits for a review, and it waits in a queue for its landing. For each station that the record times, we counted the changes that arrive in an hour, how long one stays, and how many are present.

The stations that the record times are fast. From 26 October to 20 November, a change waited 7 minutes at the median for its review and 5 for its landing, and about one change was present at each. We fitted all three stations, the tests, the review and the landing, with the rate law of an enzyme, 
\begin{equation}v = \frac{V X}{K + X} ,\label{eq:mm}\end{equation}
in which $X$ is the number of changes present, $V$ the fastest rate of the station and $K$ the number present at which it works at half that rate. A station that is the slow step is saturated: $X$ is far above $K$, and the station delivers $V$ whatever arrives. None of the three was saturated, with a mean saturation $X/(K+X)$ between 0.2 and 0.4. A quarter of the offers, 749 of 3,150, found no verdict for the same version of the change. In 685 of these, the offer was closed within the hour at the median, replaced by a new version, landed or withdrawn, and when they are counted, the review stays unsaturated, at 0.49. The other 64 have no row in the queue and are left out. The slow step is therefore the one that the record does not time, the making and testing of a change.

That step runs on one machine, which filled. The load of a machine is the number of processes that want a processor at one moment. Divided by the number of cores, a value of 1 means that every core is taken. On 32 cores, the load per core rose with the agents of the day, from about 1 with 11 agents to 1.5 with 19, and in that week the machine was above its limit for 13 hours of the 24. A test run took about one and a half times as long in the most loaded third of the time as in the least loaded (Fig.~\ref{fig:kinetics}d). On 16 November the machine was given 64 cores. The load per core fell below 1, and from 17 November the landings through the queue doubled, from 25 to 55 a day. The main line received fewer commits in those days, 144 a day against 184, so the doubling belongs to the queue's road and not to the output of the swarm.

Our hypothesis is that the swarm behaves as an enzyme under substrate inhibition. Up to a point, more substrate gives more product, but beyond it the excess substrate occupies the enzyme and the rate falls. Here the enzyme is the machine and the substrate is the agents. An added agent runs its own tests, every test slows, and fewer changes are finished. The supply of tokens is not the limit. Of about 450,000 calls to the model in the month, 33 were refused for rate, and the tokens generated in a day stayed between 8 and 10 million in all four periods of Table~\ref{tab:kinetics}. The hypothesis can be tested. On a machine of fixed cores, the landings of a day should rise and then fall as agents are added, and the number of agents at the peak should grow with the cores.

Three things changed in the same weeks and limit this reading. The rules of the swarm changed on 8 November, when a test began to be required before each build. On 14 November the load per core passed 2, and nearly all landings through the queue stopped. And the number of agents rose with the calendar. The doubling of the cores is the cleanest comparison that the month offers, and it is one event.

From 26 October to 20 November, the tests that the testing daemon records received 4.6 runs an hour, held one for 1.6 minutes at the median, and had 0.36 present on average. They used 2 to 3 per cent of the cores. The review received 3.6 offers an hour and held one for 6.6 minutes at the median and 24 on average, with 1.35 present. The queue received 2.8 approved changes an hour and held one for 5.5 minutes at the median, with 0.89 present. Over the 26 days to 20 November, the landings of a day fell with the agents of the day (rank correlation $-0.66$), and over the 21 days on 32 cores the load rose with the agents (0.81) and the landings fell with the load per core ($-0.43$). The tests of a change took 62, 75 and 95 seconds at the median in the three thirds of load, and the tests at a push 164, 178 and 212. The number of changes offered fell, and not their passage once offered: 551 changes were first offered in the week of 26 October and 107 in the week of 9 November. Three landed changes in four landed at their first offer, 14 minutes after it at the median, and one that needed a second round landed 55 minutes after its first offer at the median, or 4.7 hours in the week of 9 November. The tests of changes that the runner records used 7 core-hours a day in the first week and 82 in the week of 9 November. Even then the runner's own tests fill a small part of the machine, so the load comes from work that leaves no record of its duration, of which the tests that agents run while they make a change are the likeliest part.

\begin{table}[!ht]\centering\footnotesize\caption{Four periods of the month. Agents are those active in a day; the load is the mean for each core; the fifth column is the hours of a day that the machine spent above its limit of load, and the last is the changes landed in a day.}\label{tab:kinetics}\begin{tabular}{@{}lrrrrr@{}}\toprule Period & Cores & Agents & Load & Hours over & Landings \\ \midrule 26 Oct to 1 Nov & 32 & 11 & 0.99 & 6.6 & 156 \\ 2 to 8 Nov & 32 & 14 & 0.92 & 5.7 & 95 \\ 9 to 15 Nov & 32 & 19 & 1.55 & 13.5 & 25 \\ 17 to 21 Nov & 64 & 21 & 0.92 & 4.6 & 55 \\ \bottomrule\end{tabular}\end{table}

\subsection{A token of text holds six nats, and two fifths of one reach the answer}\label{sec:slopes-si}
Table~\ref{tab:slopes} gives the two regressions of \S\ref{sec:temp}. The first slope says how much a compressor that knows the sender finds per token, about six nats. The second says how much of it the answer shows, two fifths of a nat. Between the two lies a factor of fourteen, which is the first of the losses that the agentic temperature counts. The fit is good for the text and poor for the answer, so the length of a message predicts what it contains and hardly predicts what it delivers.\begin{table*}[!ht]\centering\footnotesize\caption{The two slopes of \S\ref{sec:temp}. In each, the nats of a message are regressed on its tokens; the temperature is the inverse of the slope.}\label{tab:slopes}\begin{tabular}{@{}lrr@{}}\toprule Quantity & Nats of the text & Nats shared with the answer \\ \midrule Slope $\beta$, nats per token & 5.7 & 0.40 \\ 95 per cent interval & 5.6 to 5.9 & 0.36 to 0.45 \\ $R^{2}$, all messages & 0.77 & 0.11 \\ $R^{2}$, single agents & 0.55 to 0.88 & \\ Temperature $1/\beta$, tokens per nat & 0.17 & 2.5 \\ Coordinator & 0.18 & \\ A tester, the highest & 0.21 & \\ \bottomrule\end{tabular}\end{table*}

\subsection{The centre is cold and the workers are hot}\label{sec:rolesT-si}
Table~\ref{tab:rolesT} gives the numbers behind the comparison of \S\ref{sec:temp}. Agents at the centre deliver two to three times more nats per token than builders and testers. Where the table has the values, the ranking by temperature is also the ranking by work and by waiting: the more a role edits files, the more each nat of its messages costs, and the more it waits.\begin{table*}[!ht]\centering\footnotesize\caption{The roles as engines. The efficiency is the nats delivered to another agent for each thousand tokens generated; the agentic temperature is its inverse, in tokens per nat; work is the share of the role's tokens that changed a file, by the narrow and the wide rule of \S\ref{sec:heat}; idle is the share of the role's time in gaps of more than five minutes.}\label{tab:rolesT}\begin{tabular}{@{}lrrrr@{}}\toprule Role & Efficiency & Temperature & Work & Idle \\ \midrule Analyst & about 100 & 10 & 4 to 18\% & \\ Coordinator & about 82 & 12 & 3 to 13\% & a third \\ Reviewers & about 58 & 17 & & \\ Builders, testers, science agents & 35 to 40 & 25 to 28 & 42 to 49\% (wide rule) & two thirds to four fifths \\ \bottomrule\end{tabular}\end{table*}

\end{document}